%% file: neogfm.tex
\documentclass{article}

\usepackage{microtype}
\usepackage{graphicx}
\usepackage{subcaption}
\usepackage{booktabs} 

\usepackage{hyperref}

\usepackage[preprint]{icml2026}

\makeatletter
\ifdefined\ispreprint
  \renewcommand{\printAffiliationsAndNotice}[1]{%
    \global\icml@noticeprintedtrue
    \begingroup
      \let\thefootnote\relax
      \long\def\@makefntext##1{\noindent##1}%
      \footnotetext{Correspondence to: \icmlcorrespondingauthor@text.}%
    \endgroup
  }
\fi
\makeatother

\usepackage{amsmath}
\usepackage{amssymb}
\usepackage{mathtools}
\usepackage{amsthm}

\usepackage[capitalize,noabbrev]{cleveref}

\theoremstyle{plain}

\theoremstyle{definition}

\theoremstyle{remark}

\usepackage[textsize=tiny]{todonotes}

\usepackage{wrapfig}

\icmltitlerunning{NeoGFM}

\input{macro}

\begin{document}

\twocolumn[
\icmltitle{NeoGFM: A Prior-Fitted Graph Foundation Model for Node and Link Tasks}

{\centering\normalsize
  \textbf{Borun Shi}\qquad\textbf{Alfred Clemedtson}\\[10pt]
  \textbf{Neo4j}\par
}

\icmlcorrespondingauthor{Borun Shi}{brian.shi@neo4j.com}
\icmlcorrespondingauthor{Alfred Clemedtson}{alfred.clemedtson@neo4j.com}

\par\medskip
{\centering\normalfont
  \urlstyle{same}
  \textbf{Code:} \url{https://github.com/neo4j/graph-foundation-models}\par
  \textbf{Model weights:} \url{https://huggingface.co/neo4j/NeoGFM}\par
}

  \vskip 0.3in
]
\newcommand{\ipcomment}[1]{{\color{blue}{\textbf IP}:#1}}



\printAffiliationsAndNotice{}  

\begin{abstract}
  Graphs naturally represent a variety of real-world connected data. Many graph problems map to predictive tasks on nodes and edges. Classical algorithmic methods and supervised machine learning models such as graph neural networks have been used to solve such problems. However, they often underperform, are bottlenecked by expressiveness, or require significant end-user expertise. 
  Recent advances in prior-data fitted networks on tabular data have revolutionized classification and regression on this similar modality.
  In this paper, we introduce NeoGFM. It is a transformer-based model with neighbour attention trained on synthetic graph prior that support node and link tasks. We introduce a general graph prior generating scheme that creates diverse graphs with complex interactions between node features, targets and topology. We benchmark on 41 real-world datasets using comprehensive evaluation protocols, against classical methods, graph neural networks and other graph foundation models. NeoGFM consistently ranks among the top, while having faster inference and lower memory overhead. We provide detailed analysis of our prior, architecture and training process. All code and weights are open-sourced.
\end{abstract}

\section{Introduction}
Graphs naturally represent many real-world domains such as social networks, financial transactions, roads and traffic, customer co-purchasing and more. Many problems such as finding fraudulent accounts and recommending new friends naturally map to prediction tasks on graphs, such as node classification (NC), node regression (NR) and link prediction (LP). Classical approaches include label propagation for node classification and common-neighbour scores for link prediction. Supervised approaches include training graph neural networks (GNNs)~\cite{kipf2017semisupervised} with strong inductive bias on the graph structures. These methods typically require feature engineering, model selection, setting up training and evaluation pipelines with appropriate splits. Tabular and relational learning use similar workflows.

Inspired by the success of pretrained Large Language Models (LLMs), the tabular community pioneered~\cite{tabpfnv1, qu2025tabicl} ways of providing pretrained foundation models, albeit for classification instead of generation. One approach is to train a transformer-based prior-data fitted network (PFN) on synthetically generated data under some distribution. At inference time, in-context learning (ICL) is leveraged where the new labelled data are fed into the model as the context together with the query data for prediction. The field has quickly converged on this approach, which now dominates the performance-efficient Pareto-frontier across a variety of tabular benchmarks~\cite{limixv2,kong2026tabfmzeroshotfoundationmodel, ma2026tabdptscalingtabularfoundation, grinsztajn2026tabpfn, qu2026nvidiakumotabularpushing,cho2026causilotechnicalreport, hudovernik2026kumorfm2scalingfoundationmodels} .

Recent work extends the PFN approach to graphs. GraphPFN~\cite{eremeev2026graphpfn} extends tabular model LimiX~\cite{limix} in architecture and uses it to initialize model weights, continues the pretraining of LimiX on tables to new graph priors with added model components. This allows GraphPFN to perform in-context learning for node classification. NodePFN~\cite{choi2026learning} trains on graph priors, without relying on any tabular backbone. Their initial success suggests that this is a promising direction for foundation models on graphs.

In this paper, we introduce NeoGFM. This is a prior-data fitted network trained on synthetically generated graphs. We extend previous work on tabular and graph priors, and design a prior generation scheme that can generate diverse graphs which capture complex interactions between node features, targets and graph topology. Our single model supports NC, NR, LR tasks natively. We evaluate NeoGFM on 41 real-world datasets across three tasks using different context sizes, split protocols and evaluation metrics. We compare against classical baselines, popular GNNs and existing graph foundation models (GFMs) that support each task. NeoGFM consistently ranks top. Our performance remains strong even when graphs are more than 10x out-of-distribution in graph and feature dimensions. Our inference speed is more than 2x faster than the previous state-of-the-art model, while being 3x more memory efficient. We release the model weights together with source code for prior generation, model training and inference.

\input{prior}
\input{architecture}

\section{Training \& Inference}
\subsection{Training Process}
We train the model for a fixed number of steps with equal-sized batches. We deploy a two stage curriculum where the first stage is intended to let the model learn the complex interactions between the node features, graph topology and prediction targets. The second stage helps the model generalize to previously out-of-distribution graphs. The learning rate follows a linear warmup and cosine decay. Muon is used for the linear weight matrices and AdamW is used for all other parameters. We use a single cross-entropy loss for all tasks, where the targets are class labels (NC), target bin indices(NR) or binary node pair labels (LP).
Detailed training configuration is in Appendix~\ref{ap:train-config}.

Multiple GPUs are used. For each step, the node count and feature count are fixed, which allows us to parallelize the generation of graph samples and micro-batch them for gradient computation. The graph generation is saturated so that no GPU is left waiting for its workload. We also experimented with sharing the configuration for task and context share for any given step, which reduces the variety and hence makes the gradient at each step slightly worse. Results of the ablation study are in Appendix~\ref{ap:train-config-ablation}.

\subsection{Inference}
\textbf{Ensemble.} We run an ensemble of forward passes and average the output logits. In each pass, we draw fresh random feature ids. Features are standardized and clipped. Half of the passes apply a power transformation that reduces skewness and variance, followed by a soft clipping. We also enhance the approximate invariances of the ensemble offers. Each column is negated with probability 0.5. For node classification, the class codes are shifted (and mapped back correspondingly in the output logits). For regression, targets are negated and bin logits reversed with probability 0.5. Details of the ensembling implementation, including soft clipping, are provided in Appendix~\ref{ap:inference-ensembling}.

\textbf{Many classes and features.} Our node classification prior graphs have at most 10 classes. However, at inference time, we can extend the model to an arbitrary number of classes using an error-correcting output code (ECOC) scheme~\cite{grinsztajn2026tabpfn,eremeev2026graphpfn}. 
Our model can handle arbitrary number of features but out-of-distribution generalization for extremely high feature dimension is not guaranteed. We optionally apply PCA for high-dimensional features. 
When $d \leq 200$, the raw features are always used. When $d \in (200, 500]$, we apply PCA to half of the forward passes in the ensemble, reducing the dimension to 64, while keeping the raw features for the other half. When $d > 500$, we always apply PCA. Note that applying PCA also has the side benefit of reducing inference time.

\input{experiments}

\section{Conclusion}
We present NeoGFM, a prior-fitted graph foundation model trained on synthetic graphs that is capable of node classificaiton, regression and link prediction in a single forward-pass on any real-world graph. We design a prior generation scheme that is conceptually simple at a high level and complex in its details. Our prior generation is based on structural causal models. Root causes can not only affect node features and targets, but also the graph topology (through covariates) and the topology in turn affects the features and targets through neighbour aggregation in the latent variables.

Our single, scalable transformer-based architecture with neighbour attention blocks allows the model to learn across nodes and features and leverage the inductive bias provided by the topology. 

We benchmark NeoGFM on 41 real-world datasets across all three tasks. Our evaluation covers homophilic and heterophilic datasets, graphs with and without node features, splits with low and high proportions of labelled context and multiple metrics. 
Many of the graphs are significantly out-of-distribution to our prior data. We compare against strong classical baselines, message-passing and transformer-based graph neural networks, and graph foundation models for specific tasks. NeoGFM consistently ranks among the top. Moreover, our inference and memory usage are efficient in both comparative and absolute terms. Our model also produces high quality embeddings that can be used by various downstream tasks.

We open source the model weights, source code for the synthetic priors and code for training and inference. 

\textbf{Limitations and future work.} Our prior generation does not produce temporal and directed graphs. Our architecture can practically handle graphs up to a few million nodes or edges with around 100K context items, but we do not expect performance to hold at larger scales. Future work includes expanding the prior and training curriculum to even larger graphs, as well as architecture changes that allows further scaling. How to evaluate larger models reliably with a limited supply of unseen real-world graphs remains an challenging open question.

\bibliography{neogfm}
\bibliographystyle{icml2026}

\newpage
\input{appendix}


\end{document}

%% file: macro.tex
\usepackage{xcolor}

%% file: prior.tex
\section{Synthetic Graph Priors} \label{sec:prior}
A prior-data fitted network for graphs learns to approximate the posterior predictive distribution induced by the prior data, over graph tasks. It is therefore crucial to design realistic and diverse graphs that capture intricate interactions between node features, targets and topology. We follow the design philosophy of \cite{tabpfnv1,qu2025tabicl} and define prior generation scheme that is simple and intuitive at a high-level but complex in detail. For clarify, throughout the section, we will use standard graph terminologies such as nodes $V$, edges $E$ for the actual data graphs, and special terminologies such as variables and units for structural causal models (SCMs)~\cite{Pearl_2009}, which are also graph-structured.

\subsection{Node features and targets} \label{sec:node-features-and-target}
\textbf{SCM and DAG structures.}
We first sample some statistics for a graph, including the number of nodes $|V|$ and node features $|F|$, and one of NC/NR/LP tasks. For NC/NR, we also sample the number of context nodes $|V_{context}|$.

Next, we sample hyperparameters for an SCM, which is a disjoint union of one or more directed acyclic graphs (DAGs). Each DAG has root variables $\mathcal{R}$ (causes) and non-root variables $\mathcal{V}$ (effects). We refer to $\mathcal{R} \cup \mathcal{V}$ as the variables. Each variable contains one or more units. Each unit has a function type, such as multi-layered perceptron (MLP), tree, Gaussian process. The units process values of their parents according to their function types.

\textbf{Categorical features and class targets.}
We also add converter units which are used to produce categorical features and class targets (when the graph is used for NC). We first sample the number of categorical features. For clarity, we treat class targets as categorical features here.
A converter reads $w$ units of one variable. Let $u_s \in \mathbb{R}^w$ be their values for node $s \in V$ of the data graph. The converter has $\mathcal{G}$ groups and a surjective map $c : \{1, \dots, \mathcal{G}\} \to \{1, \dots, K\}$
from groups to $K$ classes. It assigns each node to a group $g(s)$, and the category of the node is $y_s = c(g(s))$. 
Each group $k$ has a center $\mu_k \in \mathbb{R}^w$. The three converter types differ in how they compute $g$ and $\mu$.
With some probability, the $w$ units will output the group centroids for their downstream variables.

Appendix~\ref{ap:prior-node-features-and-targets} describes how we generate node features and targets in detail.

\subsection{Graph topology} \label{sec:prio-topology}
So far we have the skeleton of our SCM that includes the connections of variables and types of the units, as well as categorical converters. Next, we also need to sample the graph topology. 
We will also define the three main mechanisms of how node features and graph topology interact.

\textbf{Covariate graphs}
A covariate is a matrix $C \in \mathbb{R}^{|V| \times m}$ where row $C[s,:]$ is some latent position of node $s$. Nodes that are close in Euclidean distance are more likely to be grouped together. We use four different graph generators that accept covariates: stochastic block models, geometric graphs, scale-free growth graphs and affiliation graphs. All generators accept degree-corrected variants, which encourages denser hubs that commonly appear in real-world graphs.

Details of the covariate graph generators are described in Appendix~\ref{ap:prior-topology}.

\textbf{Common causes affecting features and topology}
We let causes to affect features and targets through the SCM and also the topology, when the causes are covariates.
For each node $s$, we sample a vector of cause values $\epsilon_s$. They are standardised across nodes and rescaled to avoid bias introduced by the absolute values in certain causes. The form the covariates that generates the graph topology.

As causes propagate through the SCM, variables are sampled for neighbour aggregation with probability $p_v$. 
We select the target variable for aggregation with its own probability. This allows the target and the features to differ in how they are affected by neighbours.
For each selected variable $v$, we draw a number of rounds $r_v$ from $\{1, \dots, R\}$, where $R$ is the maximum number of rounds for this graph. Each unit $i$ of $v$ has an aggregation operator $A_{v,i}$ (for example, mean aggregation).

Let $h^{(r)}_{s,v,i}$ denote the value of unit $i$ of variable $v$
at node $s$ after $r < r_v$ rounds. The unit value is updated by:
\begin{equation}
h^{(r+1)}_{s,v,i}
= (1-w_s)h^{(r)}_{s,v,i}
+ w_s A_{v,i}\!\left(
    \{h^{(r)}_{t,v,i}: t\in\mathcal{N}(s)\}
  \right).
\end{equation}
where $w_s$ is a neighbour influence weight. We randomly assign nodes to groups and draw one neighbour influence weight per group.

The process allows us to generate graphs where individual node features and the topology interact in an intricate and complex way. For example, nodes are affected by neighbours to different extent ($w_s$), and different features aggregate those of their neighbours differently ($A_{v,i}$).

\textbf{Topology affecting features}
We sometimes sample a topology directly without causes as covariates. We then sample the cause values per node and propagate through the SCM. Variables are optionally selected for neighbour aggregation as before. As a result, the graph topology can affect features and target.

\textbf{Features affecting topology}
We also use the SCM to generate final node features and targets as described in Section~\ref{subsection:generate-graphs}.
For each node, we retain the raw SCM unit values $x', y'$ underlying its features, targets and the remaining unused SCM unit values $z$. For numerical features (or regression target), $x'$ ($y'$) may be used directly. For categorical features (or classification target), we optionally take the categorical values ($x_i$ or $y$) and map it to a random two-dimensional embedding. This breaks the natural ordering of the categorical values.

For each graph, we choose a random subset of the sources $x', y', z$ and assign random weights. We rescale each source according to the weights and concatenate them into one covariate vector per node. The covariates are then used to produce the graph topology. As a result, some graph topology depend on a few node features, while other may depend mainly on the target.

Appendix~\ref{ap:prior-coupling} describes the configurations for neighbour aggregation, coupling of causes, node features, targets and topology in detail.

\subsection{Graph generation} \label{subsection:generate-graphs}
We described how to sample SCMs that are structures that allow us to produce node features and targets in Section~\ref{sec:node-features-and-target}. We described our graph generators and covariates, and how SCM causes can be used as covariates to influence graph topology, as well as how node features and topology interact in Section~\ref{sec:prio-topology}. We now combine them and describe remaining steps to sample a complete data graph.

\textbf{Propagating causes and producing features and targets.}
Let $d$ be the number of cause units. We sample a cause matrix of $\mathbb{R}^{|V|\times d}$ for the graph.
With some probability, we create correlations between the nodes, by picking $A < N$ anchors nodes, and set other nodes' cause vectors to be perturbations of one of the anchors.

Causes propagate through the SCM.
We read numerical features from sampled units and categorical features and targets from their converters. We may favour feature units whose variables are direct parents of other feature variables.
The topology is generated under one of the three mechanisms described in Section~\ref{sec:prio-topology}. Alternatively, we generate node features (and targets) and graph topology independently. This represents graphs where the topology is uninformative for NC/NR and the features are noise for LP.

\textbf{Link prediction.}
For link prediction, the node features and graph topology are generated in the same way. However, the prediction target is now node pairs.
We remove a hold-out share of edges as positive edges and sample an equal number of negative pairs. Each negative pair is sampled uniformly or from hard negatives. For hard negative pairs, for each $(s, t)$ in positive pairs, we sample $(s, p)\notin E$ or $(p, t) \notin E$. The hold-out positive and sampled negatives are further partitioned into the context set and the test set.

\textbf{Post-processing.} 
For each feature $x_i$, we clip outliers and standardize. We optionally remove duplicate features, transform features under fixed functions (e.g applying exponential). We also optionally create some missing values, introduce label noise, and permute node ids. We discard invalid graphs and splits, for example when the train split does not contain the same classes as the test split. Finally, we may perturb the graph topology to capture the real-world scenario of noisy measures where false edges are recorded and true edges (that may have affected node features through neighbour influence) are lost.

Additional details about graph generation are listed in Appendix~\ref{ap:prior-generation}.

\subsection{Summary of graph priors}
To sum up, we sample SCMs that define how causes propagate through the variables and units. A subset of those are chosen to become node features and target. Graph topology is produced by one of the graph generators, optionally taking SCM causes or node features as covariates. As randomly initialized causes propagate through the SCM, variables and units for each node optionally aggregate the values of their neighbour. This allows complex interactions between node features, targets and graph topology. Additional transformations such as adding post-processing of features and edges make the graphs more realistic. 

\begin{figure*}[h]
    \centering
    \includegraphics[width=\textwidth]{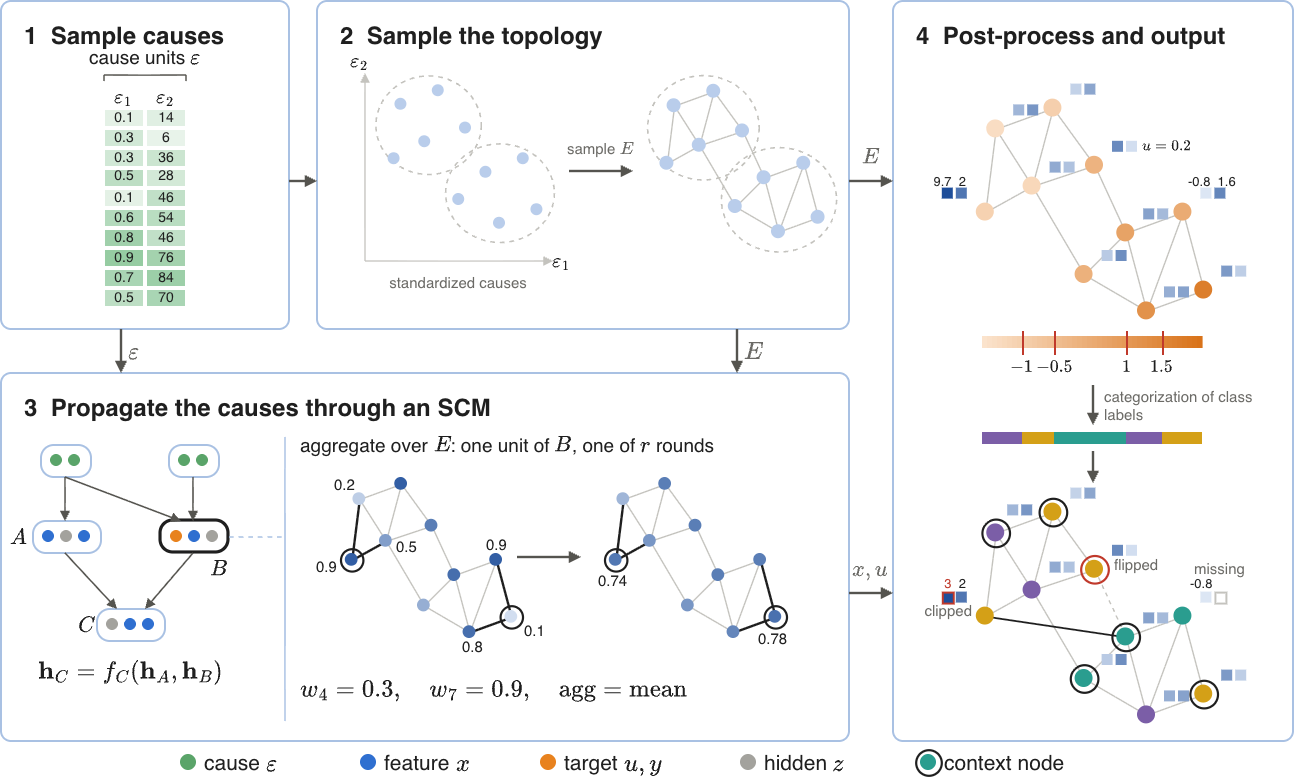}
    \caption{An example synthetic graph generation. Panel 1: two cause units $\epsilon_1, \epsilon_2$ are sampled for a graph of 10 nodes. Panel 2: the causes are standardized and used as covariates to sample a DC-SBM graph with 16 edges. Panel 3: An SCM is sampled with root variables. The causes in Panel 1 corresponds to one of the root variables. Units are sampled to become features (x) and targets (y). Variable B is sampled for neighbourhood aggregation. The aggregation graph is for unit 2 in variable B, with the neighbour influence weight of node 4 (0.3) and node 7 (0.9). Some example values are shown. Panel 4: The sampled graph contains two node features and a class target for node classification. Class target is converted into 3 classes using 5 groups. Node features are clipped. One node features is marked as missing. One class target (circled in red) is corrupted. One edge is added and removed respectively. The final graph is created where the circled nodes are used as labels during training and the rest of the nodes are used as test.}
    \label{fig:prior_example}
\end{figure*}

Figure~\ref{fig:prior_example} illustrates the graph generation procedure.
A list of example graphs sampled from our prior is given in Appendix~\ref{ap:prior_graphs_examples} Figure~\ref{fig:prior_graphs_examples}.

\subsection{Statistics of graph priors}
\begin{figure*}
  \centering
  \begin{subfigure}[t]{0.32\textwidth}
    \centering
    \includegraphics[width=\linewidth]{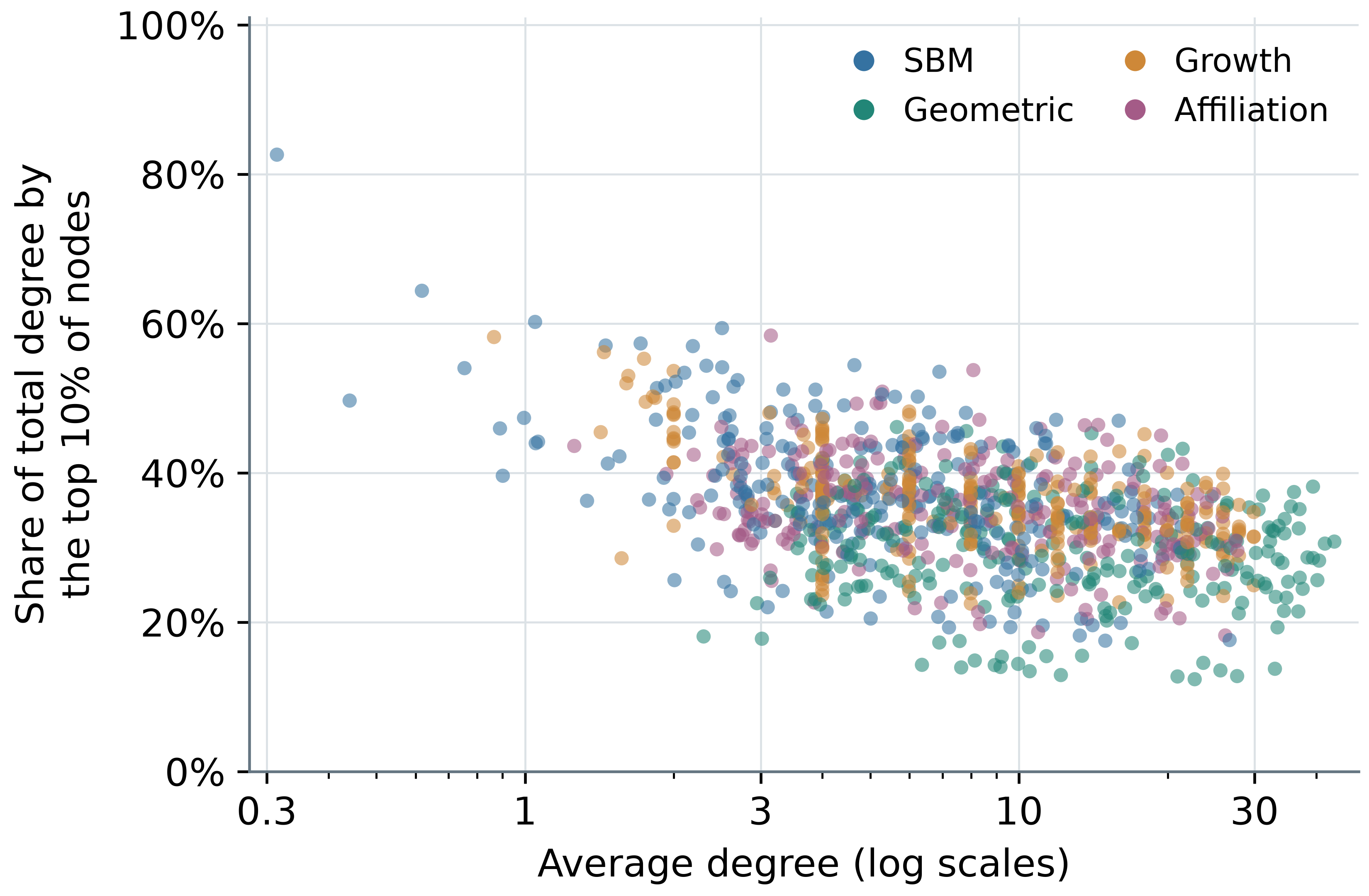}
    \caption{Share of total degree by the top 10\% of nodes plotted again the average degree, which shows how clustered graphs are at different density.}
    \label{fig:prior_stats_share_of_top10}
  \end{subfigure}\hfill
  \begin{subfigure}[t]{0.32\textwidth}
    \centering
    \includegraphics[width=\linewidth]{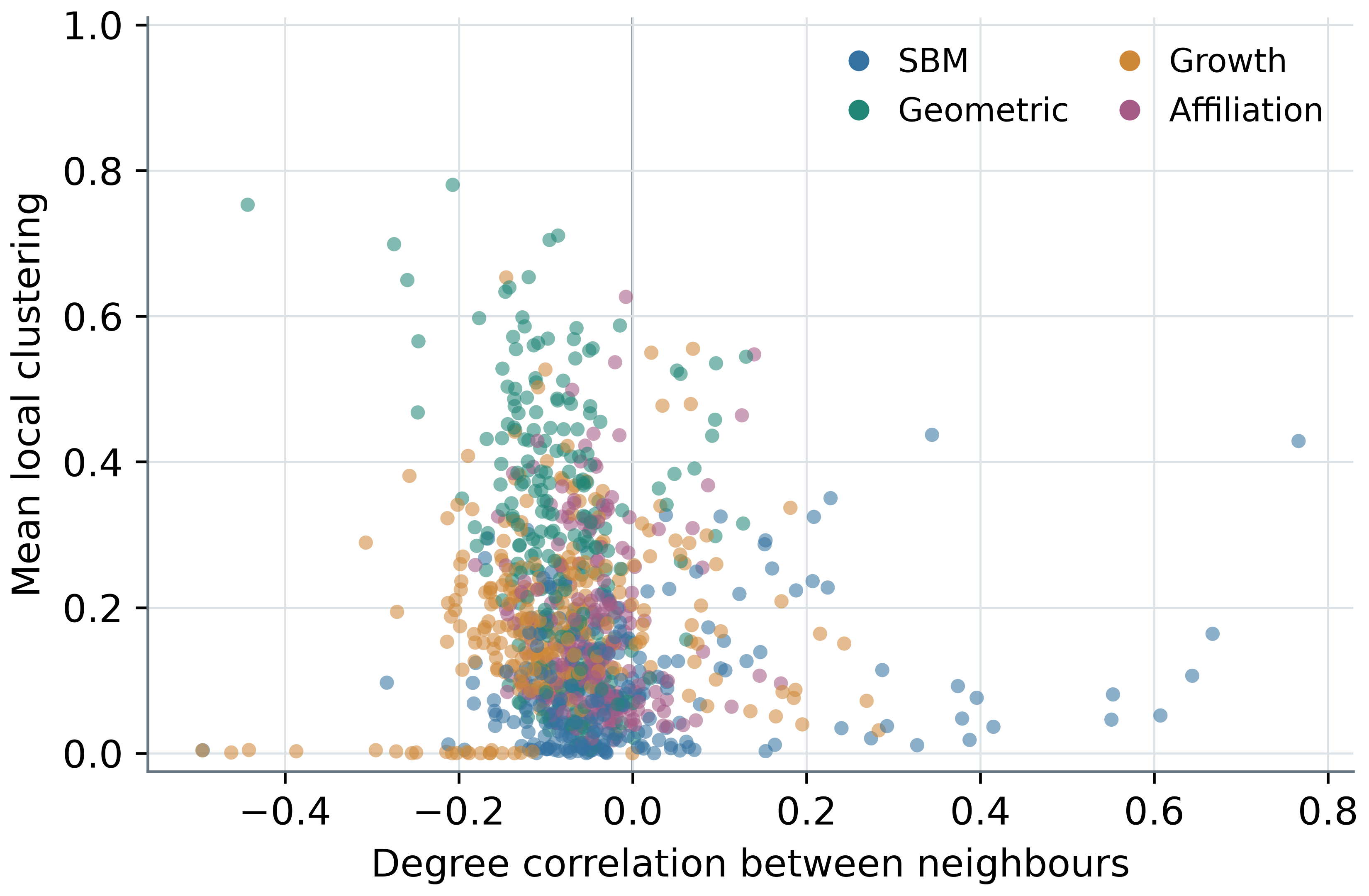}
    \caption{The mean clustering coefficient plotted against degree correlation between neighbours (assortativity).}
    \label{fig:prior_stats_assortativity_clusering}
  \end{subfigure}\hfill
    \begin{subfigure}[t]{0.32\textwidth}
    \centering
    \includegraphics[width=\linewidth]{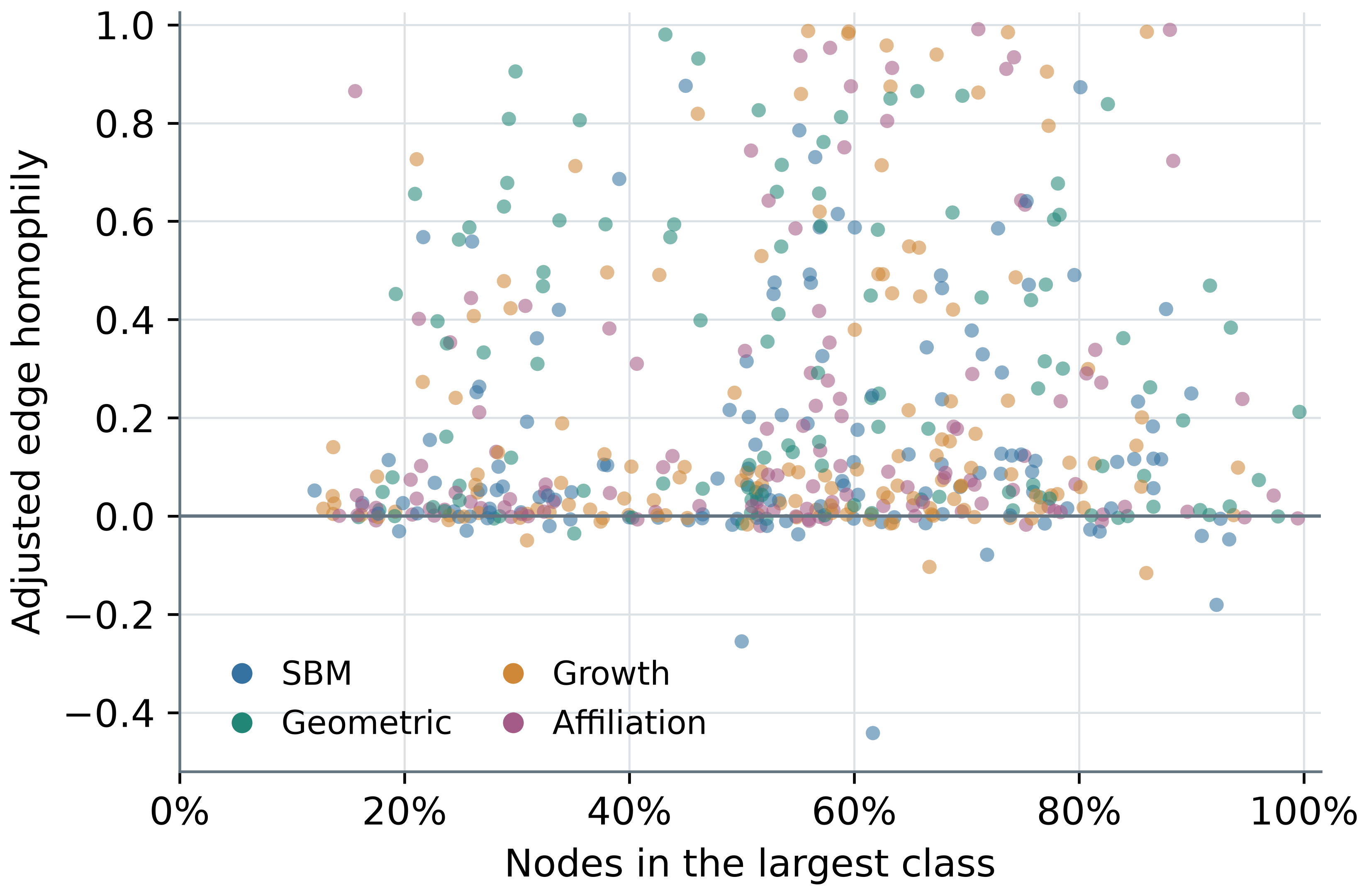}
    \caption{The adjusted edge homophily against the percentage of nodes in the largest class.}
    \label{fig:prior_stats_imbalance_homophily}
  \end{subfigure}
  \caption{Statistics of our graph priors generated at 2048 nodes. Plot (a) and (b) are calculated with 1024 graphs. Plot (c) is calculated with the 499 node classification graphs among them.}
  \label{fig:prior-statistics}
\end{figure*}

We statistically analyze our graph priors.
Figure~\ref{fig:prior_stats_share_of_top10} shows that our priors exhibit different levels of clustering in a wide range of average degrees. The four types of graph generators each contribute to the diversity differently. 
Figure~\ref{fig:prior_stats_assortativity_clusering} shows that we have graphs where high degree nodes commonly have high degree neighbours ($x>0$) or low degree neighbours ($x<0$). For graphs with similar level of degree correlation, there is a wide spread of the amount of triangles that exists in the graphs.
Figure~\ref{fig:prior_stats_imbalance_homophily} (x-axis) shows that we have highly balanced and imbalanced graphs. For every level of class imbalance, there is a wide variety of homophily and heterophily.
Definitions and 
additional statistics that reflect more fine-grained information about our prior are provided in Appendix~\ref{ap:prior_statistics}.

%% file: architecture.tex
\section{Architecture}
We use a transformer-based architecture~\cite{vaswani2023attentionneed} which has proven success in learning on tabular and graph data~\cite{qu2026nvidiakumotabularpushing, qu2026tabiclv, tabpfnv2, eremeev2026graphpfn}. Our architecture has two stages. A graph encoder that creates embeddings for each feature (and target), with attention across features and nodes, producing fixed-dimensional node embeddings. An in-context learning module takes node embeddings, or encoded node pairs (for LP), and compute attentions on node embeddings. Inductive bias of the graph topology are used in multiple attention layers.

\subsection{Graph encoder}
Let $G=(V,E)$ be the graph with $x_{ij}$ representing the feature $j$ of node $i$ and $y_i$ representing the node classification or regression target when applicable. Let $d$ be the feature embedding dimension.

\textbf{Feature embedding.} We pass each feature through a linear layer $l$ and add the target embedding whenever available via a learnable lookup $t_{\text{cell}}$. Random feature identifiers are added per feature to separate indistinguishable columns. Each node feature is now represented as $e_{ij} \in \mathbb{R}^{d}$, calculated as
\begin{equation}
 e_{ij}=l(x_{ij})+ (W_fz_j+b_f)+
 \begin{cases}
 t_{\rm cell}(y_i) & i\in V_{\rm train},\\
 0 & \text{otherwise}.
 \end{cases}
\end{equation}

\textbf{Node and feature encoder.} The node feature tensor of $|V| \times |F| \times d$ is passed through an inter-node featurewise attention block using induced self-attention (ISAB)~\cite{lee2019set}. For each feature separately, the training distribution $|V_{train}| \times 1 \times d$ is aggregated into a $d_s \times 1 \times d$ summary embedding that is broadcasted to all nodes.

This is followed by an intra-node multihead self attention, where all feature embeddings attend to each other, together with 4 prepended [CLS] tokens that acts as aggregated features.

\textbf{Neighbour attention.} Neighbour attention layer over the graph topology is used, only on the CLS tokens. Let $c_{ia}$ be the CLS token $a$ of a node $i$ and $\bar{c}_{ia}$ be its RMS-normalized value. For each attention head $h$, we project the concatenated normalized CLS tokens $u_s = [\bar{c}_{i1}, \bar{c}_{i2}, \bar{c}_{i3}, \bar{c}_{i4}] \in \mathbb{R}^{4d}$ to a query and key, where:
\begin{equation}
    q^h_i = W^h_Qu_i + b^h_Q, \quad k^h_s = W^h_Ku_i + b^h_K.
\end{equation}
For $j \in \mathcal{N}(i)$, the attention weight and message for the CLS token $a$ position are:
\begin{equation}
\label{eq:neighbour-attention}
\begin{gathered}
\alpha^h_{ij}
  = \operatorname{softmax}_{j\in\mathcal{N}(i)}\!
    \left(
      \frac{\gamma_h \log(\max\{1,|\mathcal{N}(i)|\})}{\sqrt{d_h}}
      (q_i^h)^\top k_j^h
    \right), \\[2pt]
m^h_{i,a}
  = \sum_{j\in\mathcal{N}(i)}
    \alpha^h_{ij}\,v_h(\bar{c}_{j,a}).
\end{gathered}
\end{equation}
$v_h$ determines what information head $h$ sends from a neighbour's token. $\gamma_h$ affects how strongly node degree scales the attention logits. The degree-scaling term before $q^h_i, k^h_j$ controls how sharply a node attends to its neighbours.

Such a block of inter-node, intra-node and neighbour attentions are interleaved and repeated three times. Our choice of neighbour attention interleaving with the components is motivated by the fact that interleaving row and column attention seems to provide significant improvement for tabular models~\cite{grinsztajn2026tabpfn,qu2026nvidiakumotabularpushing}. Intuitively, interleaving allows the model to capture more complex interactions between features, nodes and the topology. Note tha the neighbour attention block scales linearly with the number of nodes and edges in $O(4|V|+|E|)$
The output node embedding tensor of $|V| \times 4 \times d$ is normalized and flattened to a matrix $H$ of $|V| \times 4d$.

\subsection{In-context learning.}
The ICL stage differs between node and link level tasks because they are over different inputs. However, we train a single model with shared components in both ICL stages.

\textbf{Node classification and regression.}
Learnable target embeddings $y_i, i \in V_{\text{train}}$ are added to train nodes embeddings $H[V_{\text{train}}, :]$. This is passed through four ICL blocks which are multihead-attention followed by feed-forward networks repeated three times. This is interleaved with neighbour attention blocks, to allow additional inductive bias that the graph topology may introduce. Suppose there are $T$ test nodes to predict over, we extract the test node embeddings $H[|V|-T:|V|,:]$, which are normalized and passed through an MLP. Class logits of $T \times C$ are produced for $C \leq 10$ classes. For regression, logits of $T \times 1000$ binned values are produced.

\textbf{Link prediction.} We introduce a simple pair encoder. Any context and test positive and negative node pair $(i,j)$ is encoded by a learnable linear layer $h_{ij} = W_{lp}[i \odot j \Vert i + j] + b_{lp}$. This introduces invariance in the ordering of $i, j$ since $\odot,+$ are symmetric.

The node matrix $H$ produced by the graph encoding stage is passed through the same neighbour attention blocks, followed by the pair encoder. Suppose there are in total $P = P^+_{\text{context}} + P^-_{\text{context}} + P_{\text{test}}$ node pairs, we obtain a $P \times 4d$ matrix. Binary target label embeddings are added to the context pair embeddings, which are passed through the same ICL blocks. We extract $P_{\text{test}} \times 4d$ test pair embeddings and use the same classification heads for binary classification.

\begin{figure*}[h]
    \centering
    \includegraphics[width=\textwidth]{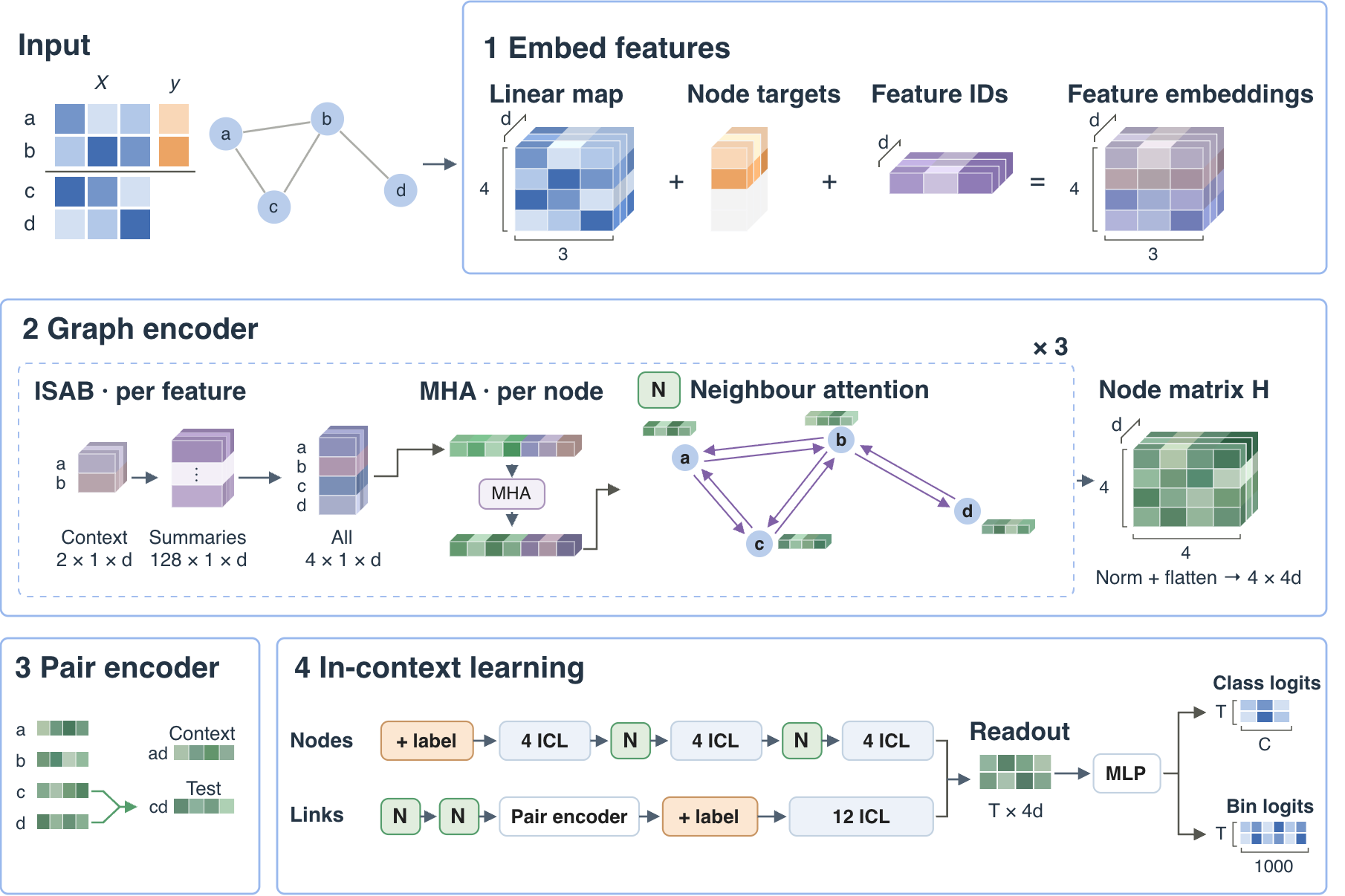}
    \caption{Architecture of NeoGFM. Given an example input graph (4 nodes, 3 features, 2 nodes are unlabelled). Step 1 embeds each node feature to a $\mathbb{R}^d$ embedding. The node feature tensor is passed through node encoders 3 times in Step 2. Each node encoder consists of three blocks. An inter-node feature-wise attention (ISAB), where embeddings of the context node features are summarised and broadcasted to all node features. An intra-node multihead attention (MHA) where features of a node attend to each other, together with the added [CLS] tokens. Finally a neighbourhood attention over [CLS] tokens following the graph tolopogy. The output node feature tensor is normalized and flattened into a $4 \times 4d$ matrix H. In Step 4, the node matrix H passes through an ICL stage with alternating ICL blocks and neighbour attention blocks. The embeddings of the test nodes are extracted and passed through a classification or regression head. If the task is link prediction, a pair encoder in Step 3 is applied, after two round of neighbourhood attention. Embeddings for all positive and negative edges in context and test are produced. The edge embeddings are passed through the common ICL blocks. The test edge embeddings are extracted and passed through the classification head.}
    \label{fig:architecture}
\end{figure*}

An illustration of the architecture is in Figure~\ref{fig:architecture}. The asymptotic complexity of our model is around $O(NF^2 + E) + O_{\text{ICL}}$. The ICL module takes $O(NC_{|V|})$ where $C_{|V|}$ is the number of context nodes for node tasks and $O(PC_{P})$ where $C_{P}$ is the number of context pairs for link prediction, which is upper bounded by $|V|^2$. 

\subsection{Analysis of the Architecture}
An important decision we made is to use a single architecture weights for all three node and link level tasks. In particular, using CLS tokens in all neighbour attention blocks and after the graph encoder stage is sufficient, and parameter-sharing of the ICL module across tasks, when the ICL and neighbour attention blocks receive embeddings potentially from a different latent space (for NC/NR, single node embeddings and for LP, a pair embedding of the same dimension).

We compare training 10K steps of our model with the prior and compute validation scores of separately generated graphs. Our validation graphs have node counts in $[128,512,1024,2048,8192,20480]$ and two feature count regimes $[2,10], [30,100]$.

We compare the performance of using CLS-only tokens in neighbour attention to using all feature tokens. We observe $+0.01, -0.01$ AUC on binary and multiclass node classification, $+0.05$ $R^2$ on node regression and $-0.02$ AUC on link prediction. Given at this early stage there is already no significant gap between the validation scores, we conclude using CLS-only will not introduce learnability bottlenecks at the full scale. Reducing the feature tokens used from $F$ to $4$ roughly brings 6x speed up at 20 features and as much as 26x at 100 features.

We also train 4 other different models up to 10K steps. A NC foundation model that only sees the node classification priors with classifier head and no pair encoder, a NR foundation model, and a LP foundation model, defined correspondingly. We also train a model where the graph encoder is shared but the ICL module is separate for node and link tasks. 

\begin{figure}[h]
  \centering
  \begin{subfigure}[t]{0.485\linewidth}
    \centering
    \includegraphics[width=\linewidth]{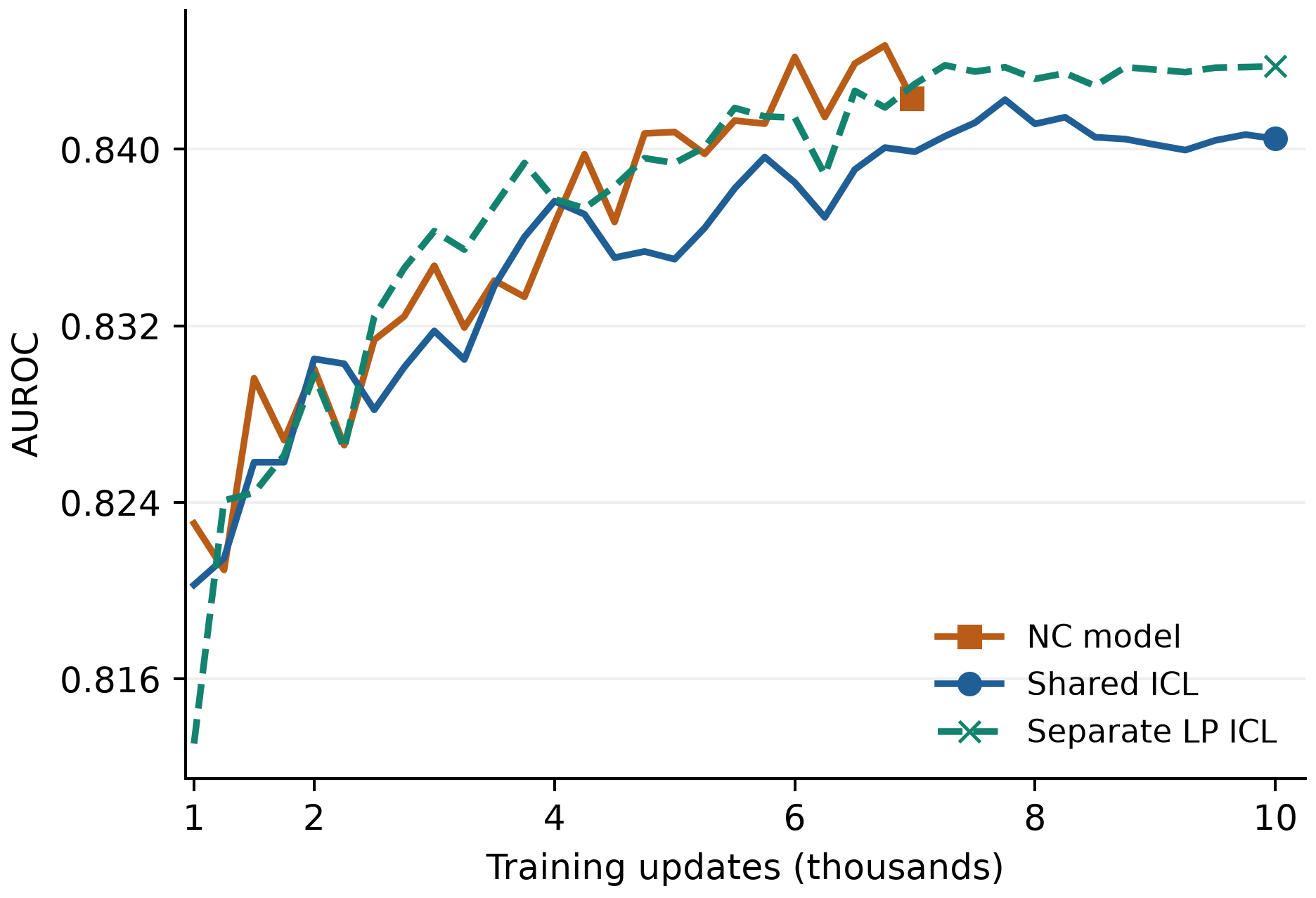}
    \caption{Binary classification.}
    \label{fig:arch-ablation-binary}
  \end{subfigure}\hfill
  \begin{subfigure}[t]{0.485\linewidth}
    \centering
    \includegraphics[width=\linewidth]{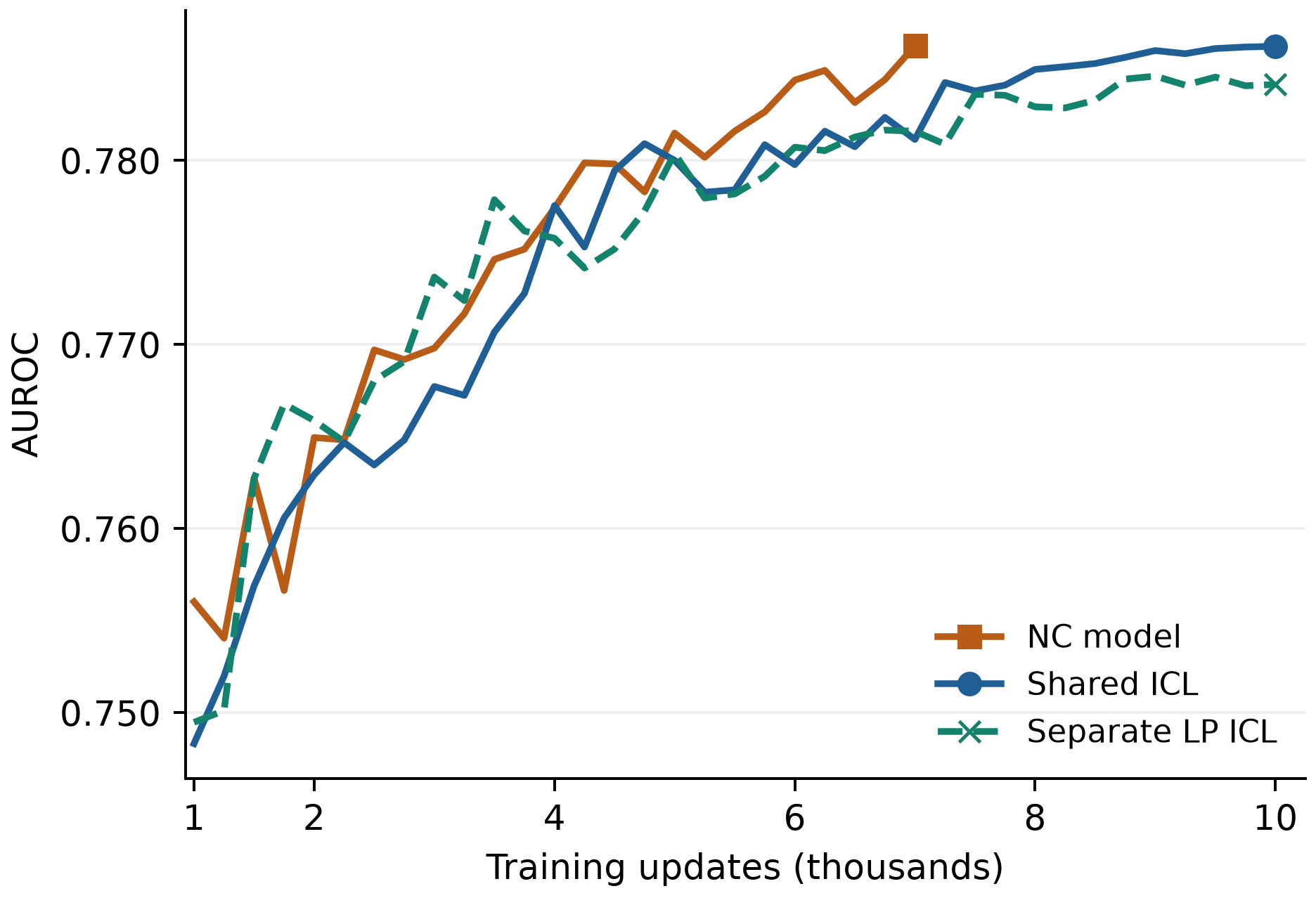}
    \caption{Multiclass classification.}
    \label{fig:arch-ablation-multiclass}
  \end{subfigure}

  \par\smallskip
  \begin{subfigure}[t]{0.485\linewidth}
    \centering
    \includegraphics[width=\linewidth]{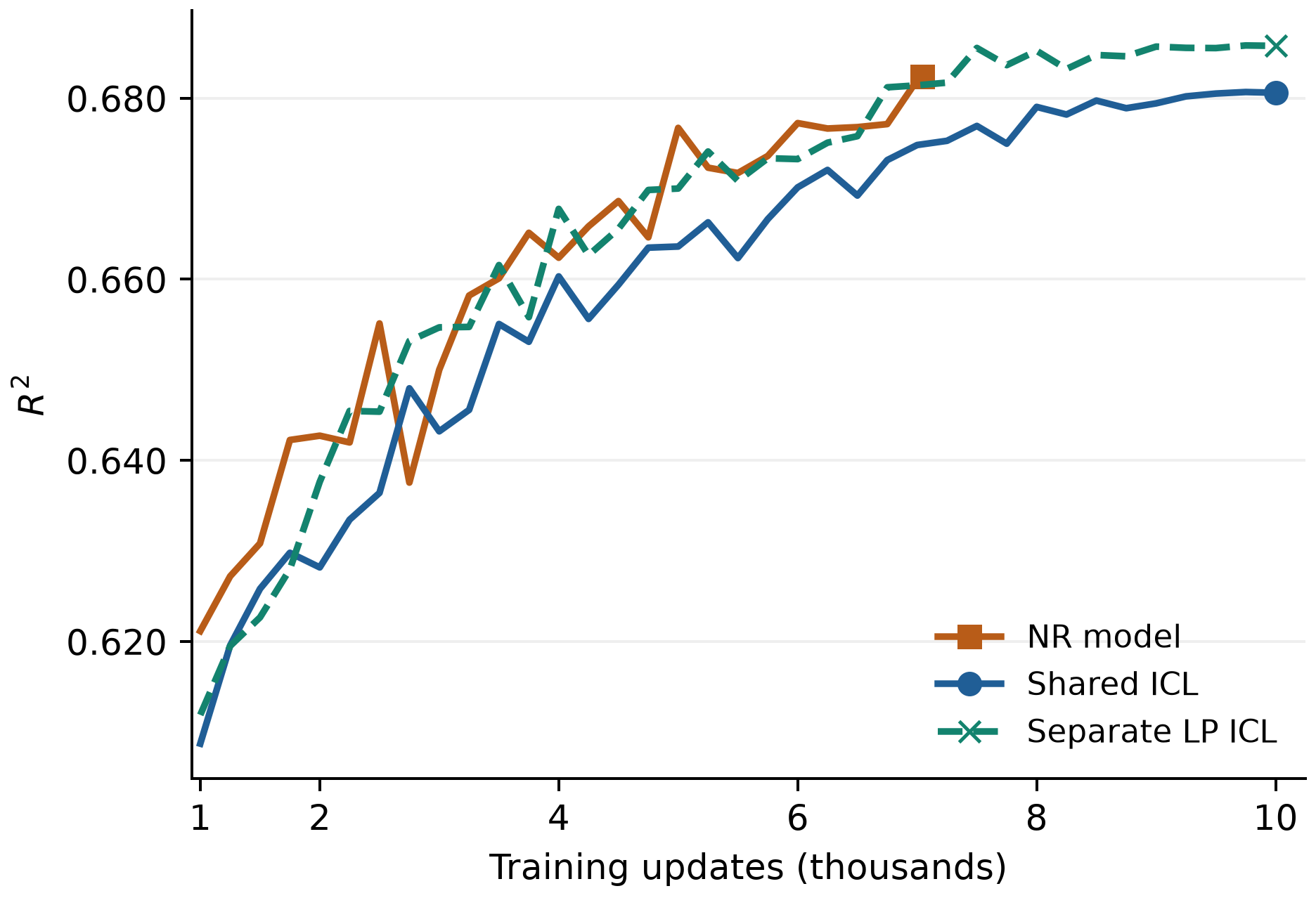}
    \caption{Node regression.}
    \label{fig:arch-ablation-regression}
  \end{subfigure}\hfill
  \begin{subfigure}[t]{0.485\linewidth}
    \centering
    \includegraphics[width=\linewidth]{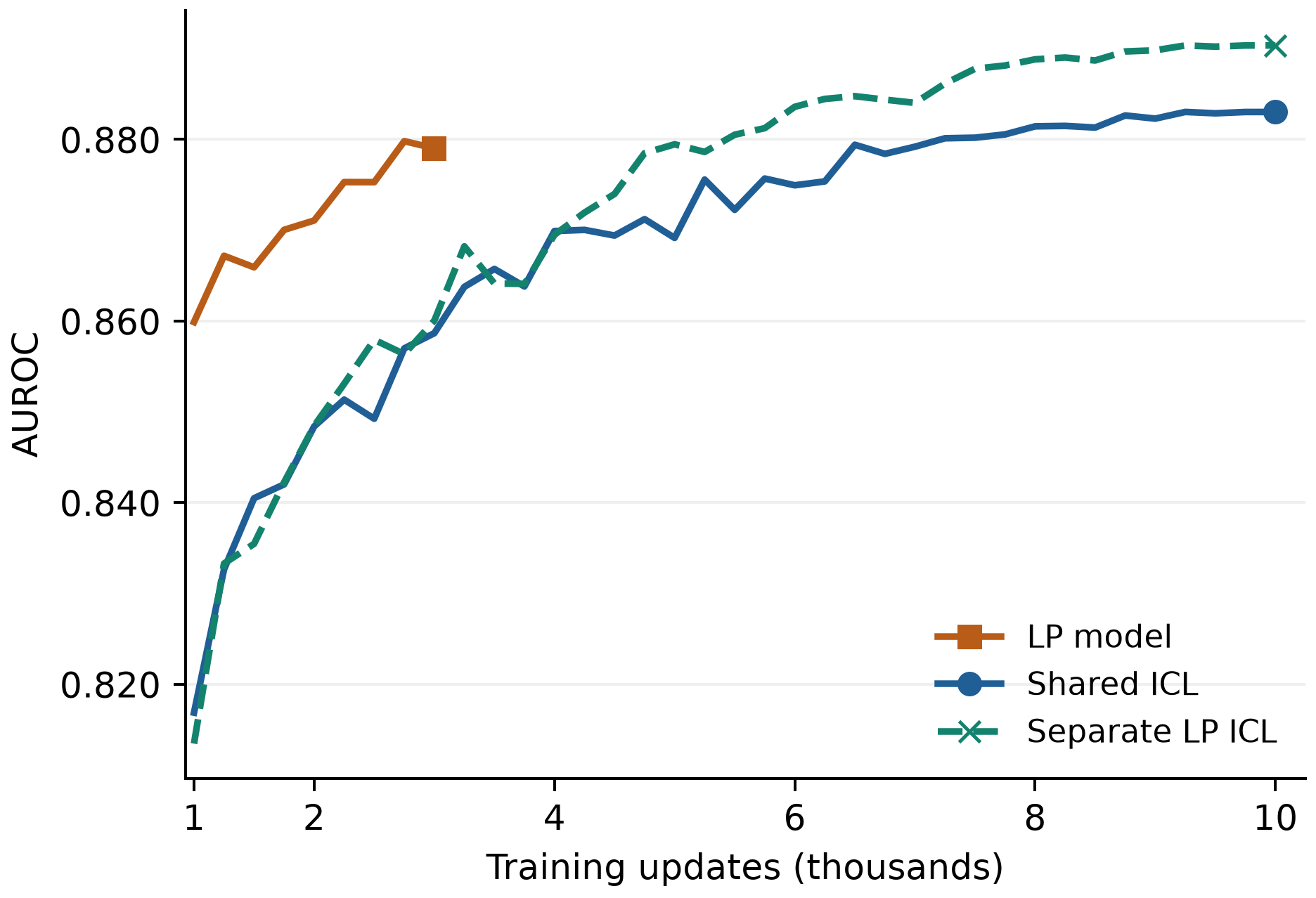}
    \caption{Link prediction.}
    \label{fig:arch-ablation-links}
  \end{subfigure}

  \caption{Effect of parameter sharing on synthetic validation graphs.
    Each curve starts at 1,000 training updates and averages 60 fixed
    validation graphs per checkpoint. Within each panel, endpoint markers
    indicate equal numbers of training graphs seem, for that task.}
  \label{fig:arch-ablation}
\end{figure}

Figure~\ref{fig:arch-ablation} shows that all models follow the same learning behaviour. At equal number of graphs, the shared ICL model performs the same as the task specialists. While the model with separate ICL weights performs marginally better than our architecture, it has almost double the number of parameters, which we attribute the performance gains to. We hypothesize that increasing the number of parameters of our shared architecture together with larger priors should achieve the same effect.

Additional details about the architecture is described in Appendix~\ref{ap:architecture}.

%% file: experiments.tex
\section{Evaluations}
We run our evaluation on a diverse set of graphs for node classification, regression and link prediction. All inference and evaluation are run on a single A100 80GB machine. For any dataset and baseline model where the published results use the same evaluation protocol, we cite them directly.

We used 6 datasets: minesweeper, tolokers-2, artnet-views, cora, amazon-photos~\cite{yang2016revisiting,platonov2023a,bazhenov2026graphland, shchur2018pitfalls} during development and earlier iterations of the models, as randomly picked representative real-world datasets. Results on them are only used directionally, for example by observing whether validation scores increase and converge. We only expand to the full suite of datasets, splits and metrics in our final benchmark run.

\subsection{Main results}
\subsubsection{Node classification}
We benchmark on 4 node classification datasets~\cite{bazhenov2026graphland} and 7 additional datasets~\cite{platonov2023a, eremeev2026graphpfn} including homophilic and heterophilic datasets. For each dataset, two types of splits are used. A low (L or RL) split has 10/10/80 and a high (H or RH) split has 50/25/25. The train/val/test splits are used by classical and GNN baselines as usual. 
Our model uses the train set as labelled context and scores on the test set. We do not use the validation set. The same benchmark metrics are used, with average precision (AP) for binary classification and accuracy for multiclass classification.

For the 4 NC datasets from \cite{eremeev2026graphpfn}, we reference benchmark baseline models, including classical methods such as LightGBM~\cite{NIPS2017_6449f44a} on raw node features and pre-aggregated neighbour features (LightGBM-NFA). We also include popular GNNs such as GCN~\cite{kipf2017semisupervised}, GraphSAGE~\cite{hamilton2017inductive}, GAT~\cite{veličković2018graph} and Graph Transformer (GT)~\cite{ijcai2021p214}. Finally, we include recent graph foundation models including OpenGraph~\cite{xia2024opengraphopengraphfoundation}, AnyGraph~\cite{xia2024anygraphgraphfoundationmodel}, TS-GNN~\cite{finkelshtein2026equivariance}, GCOPE~\cite{Zhao_2024} and GraphPFN~\cite{eremeev2026graphpfn}. 

Our model ranks first on every dataset for both splits as shown in Table~\ref{tab:graphland-nc-result}.

\begin{table}[h]
\centering\footnotesize\setlength{\tabcolsep}{2pt}
\caption{Top three models per GraphLand dataset and split. Our GFM ranks first on all four datasets. The Second and Third columns give the runner-up models and their score minus ours. LGB-NFA is LightGBM-NFA.}
\label{tab:graphland-nc-result}
\begin{tabular}{@{}llrll@{}}\toprule
Dataset & Split & NeoGFM & Second & Third \\
\midrule
hm-cat. & \scriptsize RL & $78.56$ & GT $-9.33$ & GAT $-10.60$ \\
 & \scriptsize RH & $86.50$ & GT $-7.22$ & GAT $-7.31$ \\[2pt]
tolokers-2 & \scriptsize RL & $63.34$ & GraphPFN $-2.05$ & LGB-NFA $-7.18$ \\
 & \scriptsize RH & $68.57$ & GraphPFN $-0.70$ & GAT $-4.81$ \\[2pt]
city-reviews & \scriptsize RL & $80.78$ & GraphPFN $-0.53$ & LGB-NFA $-2.45$ \\
 & \scriptsize RH & $83.13$ & GraphPFN $-0.93$ & LGB-NFA $-1.50$ \\[2pt]
artnet-exp & \scriptsize RL & $55.57$ & GraphPFN $-3.78$ & GAT $-8.95$ \\
 & \scriptsize RH & $59.14$ & GraphPFN $-2.34$ & GAT $-8.52$ \\
\bottomrule
\end{tabular}
\end{table}

For the 7 additional datasets, we also include GAT-sep~\cite{zhu2020beyond, platonov2023a} and FSGNN~\cite{maurya2021simplifyingapproachnodeclassification} that are strong baselines on heterophilic graphs. Tables~\ref{tab:nc-result-l} and ~\ref{tab:nc-result-h} show that NeoGFM continue to rank top among all models with at least 5-2 head-to-head winrate. This is in fact surprising since our prior analysis (Figure~\ref{fig:prior_stats_imbalance_homophily}) shows that our graph prior contains far fewer heterophilic graphs than homophilic graphs. We hypothesize that the powerful prior-fitting pretraining only requires a small number of heterophilic datasets for the model to learn to adapt.

\begin{table}[h]
\centering\footnotesize\setlength{\tabcolsep}{4pt}
\caption{Mean rank over the seven datasets using the L split. NeoGFM ranks the highest among all. \% score of best is the mean score as a percentage of the best score of each dataset; the last column is the win-loss record of NeoGFM against the model. The ``Other models'' row aggregate the results of three models. W-L represents head-to-head win-loss comparison.}
\label{tab:nc-result-l}
\begin{tabular}{@{}lrrc@{}}\toprule
Model & Mean rank & \% score of best & W-L \\
\midrule
NeoGFM & 2.14 & 99.1 & \\
GraphPFN & 4.00 & 94.5 & 7--0 \\
GAT-sep & 4.57 & 95.6 & 5--2 \\
GAT & 5.00 & 94.5 & 6--1 \\
FSGNN & 5.00 & 95.4 & 6--1 \\
GCN & 5.14 & 94.5 & 6--1 \\
GT & 5.29 & 94.7 & 6--1 \\
GraphSAGE & 5.71 & 94.2 & 5--2 \\
Other models & \~ 9.71 & \~ 64.5 & 7--0 \\
\bottomrule
\end{tabular}
\end{table}

\begin{table}[h]
\centering\footnotesize\setlength{\tabcolsep}{4pt}
\caption{Mean rank over the seven datasets using the H split. NeoGFM ranks the highest among all. W-L represents head-to-head win-loss comparison.}
\label{tab:nc-result-h}
\begin{tabular}{@{}lrrc@{}}\toprule
Model & Mean rank & \% score of best & W-L \\
\midrule
NeoGFM & 2.14 & 98.1 & \\
GAT-sep & 3.00 & 96.8 & 5--2 \\
GraphSAGE & 4.57 & 96.1 & 5--2 \\
FSGNN & 4.57 & 95.0 & 6--1 \\
GT & 4.86 & 95.6 & 6--1 \\
GraphPFN & 4.86 & 92.9 & 7--0 \\
GAT & 5.14 & 94.1 & 5--2 \\
GCN & 6.86 & 92.3 & 7--0 \\
Other models & \~ 10.00 & \~ 61.3 & 7--0 \\
\bottomrule
\end{tabular}
\end{table}

Detailed results for node classification, including the raw scores, are provided in Appendix~\ref{ap:result-node-classification}.

\subsubsection{Node Regression}
We use the 6 datasets (hm-prices, avazu-ctr, city-roads-M, city-roads-L, twitch-views, artnet-views) from GraphLand, the provided RL and RH split masks, and report test $R^2$. We use the same baselines models when they support node regression.

Our model continue to achieve the highest mean rank. We tie with GraphPFN in mean rank for the low context split, with a higher mean score as a percentage of the best model and lead on head-to-head win rate. We remain particularly strong on the high context split.

\begin{table}[h]
\centering\footnotesize\setlength{\tabcolsep}{3pt}
\caption{Node regression results on 6 datasets. Rank is the mean rank over the six datasets, \% best the mean score as a percentage of the best score of each dataset, and vs.\ the win--loss record of NeoGFM against the model.}
\label{graphland-nc-result}
\begin{tabular}{@{}lrrcrrc@{}}\toprule
 & \multicolumn{3}{c}{RL} & \multicolumn{3}{c}{RH} \\
\cmidrule(lr){2-4}\cmidrule(l){5-7}
Model & Rank & \% best & vs. & Rank & \% best & vs. \\
\midrule
NeoGFM & 2.33 & 98.5 & & 2.67 & 96.5 & \\
GraphPFN & 2.33 & 97.5 & 4--2 & 3.50 & 81.0 & 5--1 \\
GAT & 4.00 & 91.9 & 5--1 & 3.67 & 92.5 & 5--1 \\
LightGBM-NFA & 4.17 & 89.6 & 5--1 & 4.17 & 89.7 & 5--1 \\
GCN & 5.50 & 91.0 & 5--1 & 5.17 & 92.1 & 5--1 \\
GT & 5.50 & 90.3 & 5--1 & 6.50 & 90.6 & 5--1 \\
GraphSAGE & 6.83 & 87.7 & 5--1 & 5.33 & 90.4 & 5--1 \\
XGBoost & 7.67 & 68.8 & 6--0 & 8.17 & 69.2 & 5--1 \\
ResMLP-NFA & 7.83 & 83.2 & 5--1 & 8.50 & 83.1 & 5--1 \\
LightGBM & 10.00 & 67.6 & 6--0 & 9.33 & 68.6 & 5--1 \\
CatBoost & 10.00 & 67.7 & 6--0 & 9.50 & 68.4 & 5--1 \\
ResMLP & 11.83 & 63.1 & 6--0 & 11.50 & 63.2 & 6--0 \\
\bottomrule
\end{tabular}
\end{table}

We compile 9 more real-world node regression datasets with reported benchmarks~\cite{Jia_2020, ivanov2021boost}. In addition to the four main GNNs, we also include C-GNN~\cite{Jia_2020} and BGNN~\cite{ivanov2021boost} that were the baseline state-of-the-art. We use the provided 60/20/20 split for each dataset. Test $R^2$ and root mean squared error (RMSE) are used.

\begin{table}[h]
\centering\footnotesize\setlength{\tabcolsep}{4pt}
\caption{Additional node regression results on 9 datasets. Against C-GNN, we tie on the Income and Education datasets, therefor the 8-3 head-to-head record sums to more than 9.}
\label{tab:additional-node-regression-result}
\begin{tabular}{@{}lrrc@{}}\toprule
Model & Mean rank & \% score of best & W-L \\
\midrule
GraphPFN & 1.61 & 98.6 & 5--4 \\
NeoGFM & 1.67 & 99.0 & \\
C-GNN & 2.83 & 94.8 & 8--3 \\
BGNN & 5.61 & 82.7 & 9--0 \\
GraphSAGE & 5.67 & 84.0 & 9--0 \\
CatBoost & 6.39 & 78.3 & 9--0 \\
GT & 7.00 & 81.5 & 9--0 \\
GAT & 7.22 & 76.3 & 9--0 \\
MLP & 8.00 & 76.3 & 9--0 \\
GCN & 9.00 & 72.2 & 9--0 \\
\bottomrule
\end{tabular}
\end{table}

We effectively tie with GraphPFN on the 9 datasets. Our model trails in mean rank by 0.06, and leads in head-to-head by 5-4 and mean \% score of the best model by $0.4\%$.

Detailed results for node regression, including the raw scores, are provided in Appendix~\ref{ap:result-node-regression}.

\subsubsection{Link Prediction}

We compile 9 link prediction datasets that have been widely benchmarked by the literature from various sources: Cora, CiteSeer, PubMed~\cite{yang2016revisiting}, Amazon Photo, Coauthor CS~\cite{shchur2018pitfalls}, Wiki-CS~\cite{mernyei2020wiki}, Facebook~\cite{rozemberczki2021multi}, city-roads-M~\cite{eremeev2026graphpfn}, ogbl-collab~\cite{hu2020open}. For each dataset (except ogbl-collab), we use 10 splits. We hold out $15\%$ of the edges uniformly at random. We use 5\% of the edges as labelled positive context, capped to 2048 edges, and $10\%$ as test positive edges. 
An equal number of negative edges are uniformly randomly sampled, and context and test negatives are disjoint. Baseline supervised GNN models are trained on the observed edges in the computation graph and use the context edges for hyperparameter selection. For ogbl-collab, we use the official temporal split.

We use AUC, mean reciprocal rank (MRR), Hits\@10 and Recall\@20 to measure our link prediction performance, since each metric captures a different aspect of link prediction performance. 
AUC is computed on the balanced test set with equal number of positive and negative pairs. For the ranking metrics, there are again at most 1024 test positive edges. For each such edge $(u,v)$, we draw $K=\text{min}(1000, |\mathcal{N}(u)|)$ negative edges uniformly at random. The interpretations of the metrics are intuitive, for example, Hits\@10 asks whether the true neighbour is within top 1\% of 1000 random candidates.

We compare NeoGFM with classical heuristic methods such as Personalized PageRank (PPR), Common Neighbour, and Resource Allocation~\cite{Zhou_2009} and GNNs including GCN, GraphSAGE and GAT. We also include SEAL~\cite{zhang2018link} and NBFNet~\cite{zhu2021neural} specifically defined for link prediction, and graph foundation models that support link prediction.

Table~\ref{tab:lp-results} shows our model is consistently the top ranked model across all datasets. The same results are also observed for Hits\@10 and Recall\@20. 

\begin{table}
\centering\footnotesize\setlength{\tabcolsep}{3pt}
\caption{Mean rank over the 9 attributed datasets.}
\label{tab:lp-results}
\begin{tabular}{@{}lrrcrrc@{}}\toprule
 & \multicolumn{3}{c}{AUC} & \multicolumn{3}{c}{MRR} \\
\cmidrule(lr){2-4}\cmidrule(l){5-7}
Model & Rank & \% best & W-L & Rank & \% best & W-L \\
\midrule
NeoGFM & 1.00 & 100.0 & & 1.11 & 99.9 & \\
NBFNet & 4.22 & 98.2 & 9--0 & 4.67 & 84.2 & 8--1 \\
GCN & 3.67 & 97.8 & 9--0 & 5.89 & 77.2 & 9--0 \\
GS & 4.44 & 97.2 & 9--0 & 5.44 & 79.6 & 9--0 \\
GAT & 4.00 & 97.6 & 9--0 & 7.00 & 77.2 & 9--0 \\
PPR & 7.11 & 92.3 & 9--0 & 4.11 & 82.7 & 9--0 \\
SEAL & 4.33 & 97.7 & 9--0 & 8.11 & 73.4 & 9--0 \\
AnyGraph & 8.33 & 92.9 & 9--0 & 6.67 & 78.7 & 9--0 \\
RA & 10.22 & 79.7 & 9--0 & 6.33 & 65.9 & 9--0 \\
OpenGraph & 8.33 & 91.7 & 9--0 & 8.33 & 71.1 & 9--0 \\
CN & 10.33 & 79.6 & 9--0 & 8.33 & 61.7 & 9--0 \\
\bottomrule
\end{tabular}
\end{table}

In addition, we benchmark our model on 4 purely structural graphs  without node features: C. elegans~\cite{wattsstrogatz}, US Air, Political Blogs~\cite{Ackland2005MappingTU}, NetScience~\cite{Newman_2006}. Note that this is strictly out-of-distribution for our prior since all prior graphs have at least 2 node features. These datasets have also been used by baseline methods such as SEAL.

Table~\ref{tab:additional-lp-results} shows that we continue to achieve the top mean rank. This shows our model can generalize out-of-distribution not only in high node, edge and feature count, but also on graphs without node features. We hypothesize that this is due to the existence of graphs where node features carry weak or no signal for the topology in the prior.

\begin{table}[h]
\centering\footnotesize\setlength{\tabcolsep}{3pt}
\caption{Additional link prediction results on 4 structural graphs with no node features.}
\label{tab:additional-lp-results}
\begin{tabular}{@{}lrrcrrc@{}}\toprule
 & \multicolumn{3}{c}{AUC} & \multicolumn{3}{c}{MRR} \\
\cmidrule(lr){2-4}\cmidrule(l){5-7}
Model & Rank & \% best & W-L & Rank & \% best & W-L \\
\midrule
NeoGFM & 1.50 & 99.9 & & 1.75 & 93.3 & \\
NBFNet & 2.00 & 99.9 & 3--1 & 2.00 & 97.8 & 2--2 \\
PPR & 5.25 & 97.0 & 4--0 & 5.00 & 76.2 & 4--0 \\
SEAL & 3.00 & 98.8 & 3--1 & 8.25 & 73.8 & 4--0 \\
GCN & 8.00 & 94.9 & 4--0 & 3.50 & 89.0 & 3--1 \\
GS & 5.25 & 97.0 & 4--0 & 6.75 & 78.2 & 4--0 \\
RA & 6.50 & 96.1 & 4--0 & 6.00 & 77.8 & 4--0 \\
GAT & 6.25 & 96.5 & 4--0 & 6.75 & 76.5 & 4--0 \\
CN & 8.50 & 94.8 & 4--0 & 7.75 & 73.1 & 4--0 \\
OpenGraph & 9.25 & 93.2 & 4--0 & 8.50 & 68.6 & 4--0 \\
AnyGraph & 10.50 & 92.7 & 4--0 & 9.75 & 68.1 & 4--0 \\
\bottomrule
\end{tabular}
\end{table}

Detailed results for link prediction, including the raw scores, and budgets for supervised baseline methods, are provided in Appendix~\ref{ap:result-link-prediction}.

\subsection{Inference time and memory}
\begin{figure}[h]
  \centering
  \includegraphics[width=\linewidth]{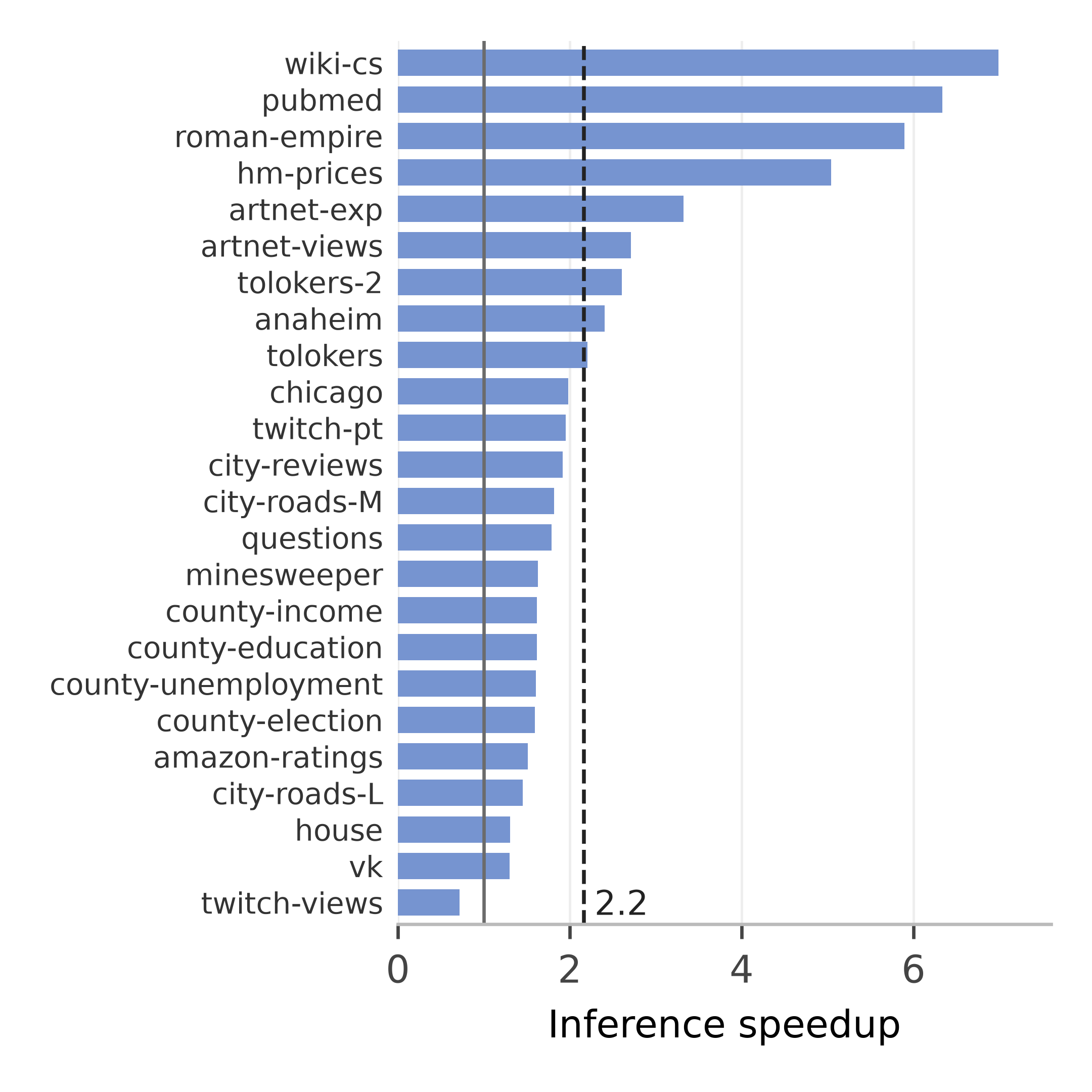}
  \caption{Inference speedup of NeoGFM relative to the baseline. We achieve a geometric mean of 2.2$\times$.} \label{fig:inference-speedup}
\end{figure}

We measure NeoGFM's wall-clock inference time on a single A100 80GB machine during evaluation, and compare that with the state-of-the-art prior-fitted graph foundation model GraphPFN on the node level tasks. As shown in Figure~\ref{fig:inference-speedup}, we obtain a 2.2$\times$ speedup in geometric mean.

In absolute terms, on one of the largest benchmarked graphs (city-reviews: 149K nodes, 1.16M edges and 35 raw features), using 70K context nodes for 35K test nodes, we generate class predictions in aroudn 120 seconds on average. On smaller graphs such as anaheim (1K nodes, 3.8K edges), we predict regression in around 0.3 seconds. Similar wall-clock times apply for link prediction.

Our peak memory usage on city-reviews is approximately 11GB that is still far below saturation of many commodity GPUs. We use on average a third of the memory relative to GraphPFN.

%% file: appendix.tex
\appendix
\onecolumn
\section{Related Work}
Even though prior-data fitted networks have recently emerged as the dominant approach for tabular data and a likely promising direction for graph foundation models, the idea of training a single model for unseens graphs have already been previously explored. To the best of our knowledge, earlier approaches include NBFNet~\cite{zhu2021neural} and ULTRA~\cite{galkin2024towards}. For example, ULTRA focuses on learning latent representations of how nodes and edges interact, with a graph neural network backbone with strong inductive bias.
More recent models take the approach of prior fitting, moving the inductive bias largely from architecture to the prior, for example \citet{eremeev2026turningtabularfoundationmodels, choi2025tabpfncompetegnnsnode}.

\section{Prior configurations.}
In this section we describe in detail how our graphs are generated. The ordering of the sections follows that of the Section~\ref{sec:prior}.

\subsection{Details of node features and targets} \label{ap:prior-node-features-and-targets}
\subsubsection{SCM and DAGs}
The SCM consists of one or more DAGs. We sample the number of DAGs. For each DAG, we pick its type, which is one of layered, Cauchy (as in TabICLv2~\cite{qu2026tabiclv}) and growing networks (as in TabPFNv1~\cite{tabpfnv1}), and its corresponding hyperparameters.

A layered SCM has variables $v_0, \dots, v_L$ forming a chain with root $v_0$. The parents of $v_i$ are all of $v_0, \dots, v_{i-1}$ with skip connections. Without skip connections, a layered SCM is an MLP SCM. 
For a Cauchy DAG, each variable $v_i$ has an in-importance $a_i$ and out-importance $b_i$ drawn from $\mathrm{Cauchy}(0,1)$. For each $j < i$, the edge $v_j \rightarrow v_i$ is added with probability $\sigma(c + b_j + a_i)$ ($c$ is a random offset that controls the density of the DAG). 
The heavy-tailed structure implies a few variables are either parents or children of almost all other variables. For a growing network with redirection (GNR), the DAG is constructed iteratively. For variable $v_i, i \geq1$, pick a target $v_j, j \in [0, i-1]$. With probability $1-r$, we add edge $v_i \rightarrow v_j$. With probability $r$, we add an edge from $v_i$ to the target of $v_j$. The redirection allows larger hubs to form. The DAG is therefore a tree where every variable (except $v_0$) has one child. With some probability, we reverse all edges. The specific parameters and sampling ranges are listed in Table~\ref{tab:prior-dag}.

\begin{table}
\centering
\small
\renewcommand{\arraystretch}{1.08}
\caption{DAG settings. $\mathrm{TNLU}(a,b;c)$: $c$ plus a normal truncated at 0, with mean
$\mu \sim \text{log-uniform}[a,b]$ and std $\mu s$, $s \sim \text{log-uniform}[0.01,1]$. Each
DAG of a union samples its own settings.}
\label{tab:prior-dag}
\begin{tabular}{@{}lll@{}}
\toprule
\textbf{Hyperparameter} & \textbf{Distribution} & \textbf{Value} \\
\midrule
Union of DAGs & Bernoulli & $0.1$ \\
Number of DAGs in a union & uniform integer & $[2, 4]$ \\
DAG type & set uniform & \{Layered, Cauchy, GNR\} \\
\midrule
Layered: number of layers $L$ & rounded TNLU & $(0.5, 2; 1)$ \\
Layered: skip edges & Bernoulli & $0.5$ \\
Number of variables $n$ (Cauchy, GNR) & log-uniform integer & $[2, 32]$ \\
Cauchy: offset $c$ & Cauchy & $(0, 1)$ \\
GNR: redirection probability $r$ & $\min(1, \mathrm{Gamma})$ & shape $2$, rate $4$ \\
GNR: reversed edges & Bernoulli & $0.5$ \\
\bottomrule
\end{tabular}
\end{table}

\subsubsection{Variable, units, function types}
Each variable $v \in \mathcal{R} \cup \mathcal{V}$ has $d_v$ units, which we represent as $v = (u_1, \dots, u_{d_v})$. Each non-root unit is of a function type, $T[u_j]$. Let $x \in \mathbb{R}^p$ be the concatenation of the parent units of $v$, and $\tilde{x}$ standardized unitwise. 
The variable $v$ has one weight matrix $W \in \mathbb{R}^{d_v \times p}$ and one bias $b \in \mathbb{R}^{d_v}$.
Unit $j$ receives linear value $h_j = w_j^\top x + b_j$ and a noise
$\varepsilon_j \sim \mathcal{N}(0, \sigma_j^2)$.
The output value for each unit is $T[u_j](h_j)$. $T[u_j]$ is one of linear, quadratic, product, MLP, Tree ensemble, discretize, Gaussian process, or soft centers (EM) as in TabICLv2~\cite{qu2026tabiclv}.

The SCM always has the MLP function type and includes other types $T$ with probability $q_T$. The shares of the included types are drawn from $\mathrm{Dirichlet}(\mathbf{1})$, and the type of each unit is drawn independently from the shares. With probability $p_{one}$, all units of a variable share a single type.

A variable $v$ either concatenates the units of its parents into $x$ as above, or processes the units of each parent separately, and combines the result elementwise as $u_j = \bigoplus_{a \in \mathrm{pa}(v)} u_j^{(a)}$, with $\bigoplus \in \{\text{sum}, \text{product}, \max, \text{logsumexp}\}$.

$W_{ij} \sim \mathcal{N}(0, s_w^2)$, with one $s_w$ per SCM. The weights are sparsified. With probability $p_{\text{block}}$, $W$ keeps a random number of equal diagonal blocks. With $1 - p_{\text{block}}$, each weight is set to 0 with probability $\rho$. The non-zero weights are scaled. The noise scale $\sigma$ is drawn once per SCM. Either all units use $\sigma_j = \sigma$, or each unit
uses $\sigma_j = \sigma |z_j|$ with $z_j \sim \mathcal{N}(0, 1)$. The specific parameters and sampling ranges for weights and function types are listed in Table~\ref{tab:prior-units}.

\begin{table}
\centering
\small
\renewcommand{\arraystretch}{1.08}
\caption{Unit settings. All settings are sampled once per SCM, except where marked
as per variable. $q_T$ is the probability that the SCM includes unit type $T$.}
\label{tab:prior-units}
\begin{tabular}{@{}lll@{}}
\toprule
\textbf{Hyperparameter} & \textbf{Distribution} & \textbf{Value} \\
\midrule
Units per non-root variable & rounded TNLU & $(5, 130; 4)$ \\
\midrule
Include MLP & fixed & $1$ \\
Include linear, tree, quadratic, GP, discretize, EM & Bernoulli & $q_T = 0.3$ \\
Include product & Bernoulli & $q_T = 0.2$ \\
Type shares & Dirichlet & $\mathbf{1}$ \\
One type per variable (per variable) & Bernoulli & $0.5$ \\
\midrule
Combine parents (per variable) & Bernoulli & $0.5$ \\
Combine operator & set uniform & \{sum, product, max, logsumexp\} \\
Activation $\phi$ & set uniform & \{LeakyReLU, ELU, Identity, Tanh, Sigmoid, \\
 & & \ Softplus, sin, abs, square, step, RBF\} \\
\midrule
Weight std $s_w$ & TNLU & $(0.1, 3; 0)$ \\
Block-diagonal weights & Bernoulli & $0.25$ \\
Weight dropout $\rho$ & $0.5 \cdot \mathrm{Beta}(a, b)$ & $a, b \sim \mathcal{U}[0.1, 5]$ \\
Noise std $\sigma$ & TNLU & $(10^{-4}, 0.1; 0)$ \\
Same noise std for all units & Bernoulli & $0.5$ \\
\midrule
Tree: number of trees $K$ & rounded log-uniform & $[1, 32]$ \\
Tree: depth $D$ & uniform integer & $[1, 6]$ \\
Discretize, EM: number of centers $|C|$ & log-uniform integer & $[2, 64]$ \\
GP: lengthscale $\lambda$ & log-uniform & $[0.2, 3]$ \\
GP: Fourier features $M$; quadratic: max inputs & fixed & $256$; $20$ \\
\bottomrule
\end{tabular}
\end{table}

\subsubsection{Categorical features and class targets.}
For \textit{threshold} converters, $w = 1$. 
The groups are bands of the unit value. Let $q(\cdot)$ be the
empirical quantile of $\{u_s\}_{s \in V}$, and $\Pi_k = \sum_{i \leq k} \pi_i$. The thresholds
are $t_k = q(\Pi_k)$ for $k = 1, \dots, G-1$, and
\[
  g(r) = 1 + \sum_{k=1}^{G-1} \mathbf{1}[u_r > t_k].
\]
Group $k$ therefore contains approximately a fraction $\pi_k$ of the nodes, and the groups are ordered by value.
The center of a band is its median, $\mu_k = q(\Pi_k - \pi_k / 2)$.

For the \textit{nearest neighbour} group, $w \sim \mathcal{U}\{1, \dots, G\}$. The groups are the Voronoi cells
of $G$ random nodes. Let $n_1, \dots, n_G$ be distinct nodes drawn uniformly at random and
$\mu_k = u_{n_k}$. Then
\[
  g(r) = \arg\min_{k} \lVert u_r - \mu_k \rVert_2 .
\]

For the \textit{softmax} group, $w = G$. Each unit is the logit of one group. Let $z_{rk}$ be unit $k$
standardized over the nodes. Each node draws its group independently:
\[
  g(r) \sim \mathrm{Categorical}\big(\operatorname{softmax}_k(s\, z_{rk} + \log \pi_k)\big),
\]
where the scale $s$ sets how random the assignment is. A large $s$ approximates
argmax. The centers are the units of $G$ random nodes, $\mu_k = u_{n_k}$.

For NC class targets, the classes are finally relabelled by a uniform random permutation. With probability $p_{\text{noise}}$, a share $\eta \sim \mathcal{U}[0, 0.2]$ of the
nodes get a random class. The specific parameters and sampling ranges for categorical features, class targets and converters
 are listed in Table~\ref{tab:prior-converters}.
 
\begin{table}
\centering
\small
\renewcommand{\arraystretch}{1.08}
\caption{Categorical features and class targets. The number of classes is at most $|V|/2$.}
\label{tab:prior-converters}
\begin{tabular}{@{}lll@{}}
\toprule
\textbf{Hyperparameter} & \textbf{Distribution} & \textbf{Value} \\
\midrule
Graph has categorical features & Bernoulli & $0.5$ \\
Feature is categorical & Bernoulli$(\rho)$ & $\rho \sim \mathrm{Beta}(0.5, 0.5)$ \\
Categories $K$ (feature) & $\max(2, \operatorname{round}(X))$, $X \sim \mathrm{Exp}$ & mean $10$ \\
Classes $K$ (target) & $2$, else uniform integer & $0.5$; $[2, 10]$ \\
Ordered codes (feature, $G = K$) & Bernoulli & $0.3$ \\
\midrule
Extra groups & Bernoulli & $0.5$ \\
Number of extra groups $G - K$ & uniform integer & $[1, K]$ \\
Group share concentration $\alpha$ & log-uniform & $[0.3, 30]$ \\
\midrule
Converter type & set uniform & \{threshold, nearest, softmax\} \\
Converter on a root variable & Bernoulli & $0.2$ \\
Write-back $p_{\text{wb}}$ & Bernoulli & $0.7$ \\
Softmax scale $s$ & log-uniform & $[1, 10]$ \\
\midrule
Label noise $p_{\text{noise}}$ (target) & Bernoulli & $0.1$ \\
Noisy share $\eta$ (target) & uniform & $[0, 0.2]$ \\
\bottomrule
\end{tabular}
\end{table}

\subsection{Details of graph topology} \label{ap:prior-topology}
\subsubsection{Covariates} \label{ap:prior-topology-covariates}
Let $C \in \mathbb{R}^{N \times m}$ be the covariate matrix of $N$ nodes and row $i$ is abbreviated as $c_i$. Let $\bar{d}$ be a sampled average degree of a graph to be generated.

A graph is degree-corrected with probability $p_{\text{dc}}$. Each node
gets a weight $\theta_i = \tilde{\theta}_i / \frac{1}{N}\sum_j \tilde{\theta}_j$, where the
$\tilde{\theta}_i \sim \mathrm{Pareto}(1, \alpha)$ with density $\alpha\, \tilde{\theta}^{-(\alpha+1)}$ on $\tilde{\theta} \geq 1$. A small $\alpha$ gives a few nodes with very large weights, forming hubs. 

In the DC-SBM and geometric graphs, the expected degree of a node is proportional to $\theta_i$, so the degrees follow a power law with exponent about $\alpha + 1$. The growth and affiliation graphs measure the similarity of two
covariate vectors with the Gaussian kernel
$\kappa(c, c') = \exp\!\big(-\lVert c - c' \rVert^2 / (2\ell^2)\big)$, where $\ell$ is the
lengthscale.

\paragraph{Degree-corrected stochastic block model (DC-SBM).}
The nodes are split into $B = \max(2, \operatorname{round}(N / b))$ blocks, where $b$
is the mean block size. With covariates, $B$ distinct anchor nodes are drawn at random, and every node
gets assigned to the nearest anchor's block: $\beta(i) = \arg\min_k \lVert c_i - c_{o_k} \rVert$. So a
block is a region of the covariate space. Without covariates, the block shares are drawn from
$\mathrm{Dirichlet}(\nu \mathbf{1})$, and each node draws its block from these shares.

Each block $k$ has one dense partner block. By default, the partner is $k$
itself, so the blocks form communities. With probability $p_{\text{partner}}$, the partner is
$\sigma(k)$ for a random permutation $\sigma$, so some blocks link mainly to another block. We
write $A_{kl} = 1$ if $l$ is the partner of $k$ or $k$ is the partner of $l$, and $A_{kl} = 0$
otherwise.

Let $\Theta_k = \sum_{i : \beta(i) = k} \theta_i$, and let
$W_{kl} = \sum_{i \in k,\, j \in l,\, i \neq j} \theta_i \theta_j$ be the total weight of the
node pairs between blocks $k$ and $l$. 
We assign a fraction $1 - \mu$ of the edges to the dense block pairs and $\mu$ edges to the sparse block pairs.

The expected number of edges $\Lambda_{kl}$ between blocks $k$ and $l$ is:
\[
  \Lambda_{kl} = N \bar{d} \left( (1 - \mu) \frac{W_{kl} A_{kl}}{\sum_{k'l'} W_{k'l'} A_{k'l'}}
  + \mu \frac{W_{kl} (1 - A_{kl})}{\sum_{k'l'} W_{k'l'} (1 - A_{k'l'})} \right)
\]
which is proportional to $W_{kl}$. 
For $k < l$, the number of edges between blocks $k$ and $l$ is $\mathrm{Poisson}(\Lambda_{kl})$.
Within block $k$, it is $\mathrm{Poisson}(\Lambda_{kk}/2)$. Each end of an edge between $k$ and
$l$ is drawn independently.
For each endpoint in block $k$, we choose node $i$ with probability $\theta_i / \Theta_k$.
The expected number of edges is $N \bar{d} / 2$, and the probability of the edge $\{i, j\}$ is
about $\theta_i \theta_j$ times a factor that depends only on the two blocks.

\paragraph{Geometric graph.}
The nodes are points in a Euclidean space. Node $i$ is represented by the covariate vector $c_i$. Without covariates, they are randomly drawn from $[0, 1]^D$.

Node $i$ links to its $k_i$ nearest nodes (rare ties do occur, and are broken randomly), with
$k_i = \operatorname{round}(\theta_i \bar{d} / 1.2)$ but clipped to within $[1, N-1]$.
The factor $1.2$ corrects for the fact that our edges are undirected: node $i$ also gains neighbour when other nodes choose it, so its degree would have become larger than $k_i$. This factor is picked with preliminary analysis and largely by intuition. We aim to more accurately estimate this correction factor in future work. 
Each edge $i \to j$ is rewired with probability $p_{\text{rw}}$:
$j$ is replaced by a uniform random node. 
A small $p_{\text{rw}}$ adds a few long-range shortcuts. $p_{\text{rw}} = 1$ will give a completely random graph.

\paragraph{Growth graph.}
The graph grows by preferential attachment with triad formation~\cite{Holme_2002}. Let
$h = \max(1, \operatorname{round}(\bar{d}/2))$. The nodes arrive in a uniform random order, and
the first $h + 1$ form a clique. Each new node $v$ then adds $h$ edges to earlier nodes:
\begin{enumerate}
\item At the arrival of $v$, every earlier node $u$ gets the score
  $s_u = (k_u + a)\, \kappa(c_u, c_v)$, where $k_u$ is the current degree of $u$ and
  $a = (\alpha - 2) h$. Without degree correction, $s_u = \kappa(c_u, c_v)$, so the choice ignores
  the degrees. From these scores, $v$ draws $2h$ distinct candidates, each with probability
  proportional to $s_u$.
\item For each of its $h$ edges: with probability $q$, if $v$ has already linked to a node $t$,
  it links to a uniform random neighbor of $t$ that is not yet a neighbor of $v$. This closes a
  triangle. If no eligible neighbour exists, or if the triangle-closing step is skipped, it links to its next unused candidate.
\end{enumerate}
High degree nodes at any stage of the generation tends to gain more edges. Every node has degree at least $h$,
and the average degree is about $2h \approx \bar{d}$.

\paragraph{Affiliation graph.}
Let $\bar{n} = \min(n, \bar{d})$ be the average number of groups per node, where $n$
is the sampled membership rate. The average group size is $\bar{s} = \bar{d} / \bar{n} + 1$, and the
number of groups is $H = \max(1, \operatorname{round}(N \bar{n} / \bar{s}))$. Each group $g$ has a
popularity weight $\eta_g$, drawn like the degree weights, and a center node $o_g$, chosen uniformly at random.

Node $i$ joins $n_i = \min\!\big(H,\, 1 + \mathrm{Poisson}((\bar{n} - 1)\theta_i)\big)$
distinct groups. It draws them without replacement, each with probability proportional to
$\eta_g\, \kappa(c_i, c_{o_g})$. So popular groups grow larger, and with covariates each group
gathers nodes that are close to its center.

Within a group $g$ of size $S_g$, each pair of members is linked independently
with probability $\rho_g = \lambda \min\!\big(1, \bar{d} / (S_g - 1)\big)$. The minimum term caps
the expected number of links of a member within one group at $\bar{d}$. The global factor
$\lambda \leq 1$ caps the expected total number of linked pairs at $N \bar{d} / 2$.

Parameters for each of the graph topology generator is specified in Table~\ref{tab:prior-topology}.

\begin{table}
\centering
\small
\renewcommand{\arraystretch}{1.08}
\caption{Hyperparameters and configurations for graph topology in prior generation.}
\label{tab:prior-topology}
\begin{tabular}{@{}lll@{}}
\toprule
\textbf{Hyperparameter} & \textbf{Distribution} & \textbf{Value} \\
\midrule
Graph type & set uniform & \{DC-SBM, geometric, growth, affiliation\} \\
Average degree $\bar{d}$ & log-uniform & $[2.5, 30]$ \\
Degree-corrected $p_{\text{dc}}$ & Bernoulli & $0.9$ \\
Pareto shape $\alpha$ & log-uniform & $[1.1, 2]$ \\
\midrule
DC-SBM: mean block size $b$ & log-uniform & $[8, 256]$ \\
DC-SBM: block share concentration $\nu$ & log-uniform & $[1, 10]$ \\
DC-SBM: mixing share $\mu$ & log-uniform & $[0.02, 0.5]$ \\
DC-SBM: partner blocks $p_{\text{partner}}$ & Bernoulli & $0.3$ \\
\midrule
Geometric: dimensions $D$ (no covariates) & uniform integer & $[1, 3]$ \\
Geometric: rewiring $p_{\text{rw}}$ & log-uniform & $[0.002, 1]$ \\
\midrule
Growth: triad probability $q$ & log-uniform & $[0.1, 1]$ \\
Affiliation: membership rate $n$ & log-uniform & $[2, 10]$ \\
Growth, affiliation: lengthscale $\ell$ & log-uniform & $[0.1, 1]$ \\
\bottomrule
\end{tabular}
\end{table}

\subsection{Coupling of causes, features, target and graph Topology}
\label{ap:prior-coupling}
We sample one coupling mode per graph. With common causes, the SCM receives the cause matrix $\epsilon$, and the topology generator receives a standardised copy of $\epsilon$. With topology affecting features, we draw the topology without node covariates and use its edges during the SCM forward pass. With features affecting topology, we first run the SCM and then construct topology covariates from its values. In the remaining mode, we sample the topology independently of the node values. Table~\ref{tab:prior-coupling} gives the probabilities and settings.

\paragraph{Neighbour aggregation.}
The common-cause and topology-first modes use the same aggregation rule. Each SCM variable is selected independently conditional on the graph's two probabilities: $p_t$ for the variable supplying the target and $p_v$ for every other variable. For each graph, we draw operator shares uniformly. For each selected variable $v$, we draw $r_v$ uniformly from $\{1,\ldots,R\}$. Each unit $i$ draws its operator $A_{v,i}$ independently from $\pi$ and uses it at every node for all $r_v$ rounds.
The aggregation functions are mean, max and degree-scaled sum.

Let $b_t=h^{(r)}_{t,v,i}$ and let $d_G=2|E|/N$ be the mean degree of the sampled graph before any edge holdout or perturbation. The degree-scaled sum is $A_{\rm sum}(s) = \frac{1}{d_G}\sum_{t\in\mathcal{N}(s)} b_t$. Therefore the scaled sum (for node $s$) is $|\mathcal{N}(s)|/d_G$ times the neighbour mean and retains information about the node's degree.

\begin{table*}[t]
\centering\small
\renewcommand{\arraystretch}{1.08}
\caption{Configurations for how causes, node features and graph topology affect each other.}
\label{tab:prior-coupling}
\begin{tabular}{@{}lll@{}}
\toprule
\textbf{Hyperparameter} & \textbf{Distribution} & \textbf{Value} \\
\midrule
Common causes / topology first / features first / independent & categorical & $0.40,\ 0.15,\ 0.40,\ 0.05$ \\
\midrule
Variable selection probabilities $p_v,p_t$ & independent log-uniform & $[0.2,1]$ each \\
Maximum rounds $R$ / rounds $r_v$ & uniform integer & $[1,8]$ / $[1,R]$ \\
Operator shares $\pi$ (mean, max, scaled sum) & Dirichlet & $(1,1,1)$ \\
Number of weight groups & log-uniform integer & $[1,32]$ \\
Group weight $\omega_g$ (node weight $w_s=\omega_{g(s)}$) & Beta & $(0.5,0.5)$ \\
\midrule
Number of topology sources & uniform integer & $[1,3]$ \\
Relative source shares & flat Dirichlet & over selected sources \\
Within-source feature weight $a$ & log-uniform & $[0.1,10]$ \\
Use category embedding (per categorical feature or class target) & Bernoulli & $0.5$ \\
Embedding per category & Gaussian & $\mathcal{N}(0,I_2)$ \\
Maximum covariate dimension & fixed & $64$ \\
\bottomrule
\end{tabular}
\end{table*}

\subsection{Generating the training graphs}
\label{ap:prior-generation}

\paragraph{Causes.}
Each graph draws a cause mode following TabICL: all Gaussian, all uniform on $[0,1)$, or mixed. In mixed mode, we draw flat Dirichlet shares over Gaussian, uniform, categorical, clipped Zipf, Beta, and log-normal causes, then independently draw a type for each cause coordinate.

\paragraph{Observed features and targets.}
We clip outliers columnwise and standardise features across nodes. Clipping uses a four-standard-deviation cutoff, with the centre and scale re-estimated after excluding values beyond the first cutoff. Feature duplication and transformation are applied independently.
We require at least two classes and the same class set in context and query nodes. If the initial classification split fails this check, we may retry with a random node order when the SCM used no neighbour aggregation. With graph-based aggregation we preserve the node order and reject an invalid draw.

\paragraph{Link prediction sampling.}
During batched training, all graphs in a single step have the same number of nodes $N$ and features $F$. 
Each microbatch draws its task, context share $q$, and target average degree $\bar d$. A link microbatch also shares its positive holdout count. Let $\widehat M=\mathrm{round}(N\bar d/2)$ be its estimated number of undirected edges and $h$ the sampled holdout share. We use
\[
 \begin{aligned}
H &= \min\!\left(2048,\max(2,(h\widehat M))\right),\\
 H_{\rm ctx} &= \min\!\left(H-1,\max(1,(qH))\right).
\end{aligned}
\]
Each graph holds out $H$ uniformly chosen edges. It has $H_{\rm ctx}$ positive context pairs and $H-H_{\rm ctx}$ positive test pairs, and an equal number of negative pairs. In a link microbatch the SCM still generates an ``internal class target'', which can contribute to the topology through $y'$. 

Each graph draws a hard-negative share $\gamma$ and selects $(\gamma H)$ held-out positives at random for hard-negative sampling. For each selected positive, we draw one of its endpoints $s$ with equal probability, switching endpoints if $s$ is adjacent to every other node. We then draw uniformly from nodes at distance exactly two from $s$ in the original graph: they share a neighbour with $s$ and have no edge to $s$. If there is no such node, we use a random non-neighbour when available. The remaining negatives are sampled uniformly from non-edges. Finally, we perturb the observed adjacency: we remove a random share of its edges and draw replacements from non-edges of the original graph. Thus held-out positives cannot be added back, and the labels still refer to the graph before perturbation.

\begin{table*}[t]
\centering\small
\renewcommand{\arraystretch}{1.08}
\caption{Configuration for causes, post-processing and link prediction sampling.}
\label{tab:prior-generation}
\begin{tabular}{@{}lll@{}}
\toprule
\textbf{Hyperparameter} & \textbf{Distribution} & \textbf{Value} \\
\midrule
Base units per root (before converter allocation) & rounded TNLU & $(1,6;1)$ \\
Cause mode & set uniform & \{Gaussian, uniform, mixed\} \\
Random Gaussian statistics & Bernoulli & $0.5$ \\
Use anchors & Bernoulli & $0.1$ \\
Anchor count $A$ / noise multiplier $\tau$ & log-uniform integer / log-uniform & $[4,512]$ (capped at $N$) / $[0.01,0.3]$ \\
\midrule
Allow roots in initial numerical feature selection & Bernoulli & $0.1$ \\
Choose a contiguous run / sort initial units & independent Bernoulli & $0.5$ each \\
Enable parent-unit replacement & Bernoulli & $0.3$ \\
Enable feature duplication / transformation & independent Bernoulli & $0.1$ / $0.3$ \\
Transform family (per selected column) & set uniform & \{exp, log, power, sigmoid, count\} \\
Transform regression target & Bernoulli & $0.3$ \\
Enable missing entries / per-entry rate if enabled & Bernoulli / uniform & $0.2$ / $[0,0.3]$ \\
\midrule
Positive holdout share $h$ & log-uniform & $[0.05,0.5]$ \\
Maximum total labelled pairs & fixed & $4096$ \\
Hard-negative share $\gamma$ & triangular (min, mode, max) & $(0,0.5,1)$ \\
Edge-noise rate, node tasks / link tasks & log-uniform & $[0.005,0.2]$ / $[0.005,0.1]$ \\
\bottomrule
\end{tabular}
\end{table*}

\section{Details about graph priors}
\subsection{Samples of graph priors}
\label{ap:prior_graphs_examples}
\begin{figure}
    \centering
    \includegraphics[width=\textwidth]{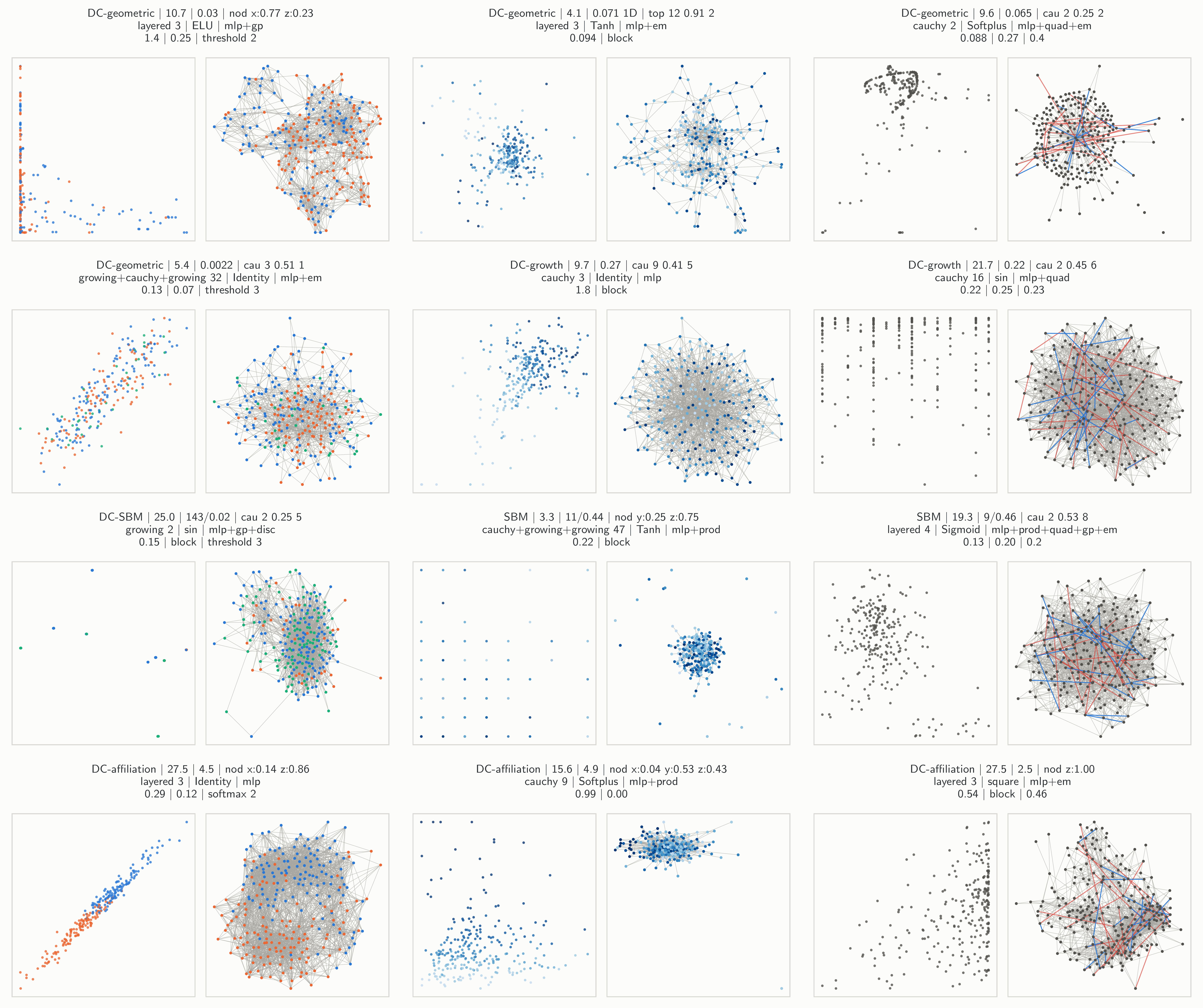}
    \caption{Example NC, NR, LP graphs that can be generated, in the first, second and third column respectively. Each column consists of two panels. The left panel shows node features. NC and NR graphs are colored by targets. The right panel is the graph topology. The LP graphs have hold-out positive edges in blue and sampled negative edges in red. The specification above each graph defines how that graph is generated. All specifications have three rows. The first row defines the data graph by \textit{topology family $|$ target average degree $|$ family-specific parameter $|$ coupling}. The second row defines the SCM by \textit{DAG types and total variable count $|$ activation $|$ chosen unit types}. The third row defines task-specific parameters. For NR, it is \textit{initial weight std $|$ weight sparsity}. For NC, it is the same plus \textit{target converter and number of observed classes}. For LP, it is \textit{initial weight std $|$ weight sparsity $|$ edge holdout share}.}
\label{fig:prior_graphs_examples}
\end{figure}

We provide some intuitive visualisation of what graph samples may be generated from our prior in Figure~\ref{fig:prior_graphs_examples}. For illustration, all graphs have 256 nodes and 2 features.

\subsection{Statistics of graph priors} \label{ap:prior_statistics}
\textbf{Definitions of some graph statistics.} Figure~\ref{fig:prior_stats_assortativity_clusering} plots the mean local clustering against the degree correlation between neighbours (also called degree assortativity). Let $t_u$ be the number of edges between nodes in $N(u)$.
The local clustering coefficient is $c_u=2t_u/[d_u(d_u-1)]$ when
$d_u\geq 2$, and $c_u=0$ otherwise. The mean local clustering
coefficient is $C=\frac{1}{|V|}\sum_{u\in V}c_u$. It measures the
fraction of neighbour pairs that are connected, averaged over all nodes. Degree assortativity is calculated as the Pearson correlation coefficient between the degrees $d(s), d(t)$ of all edges $(s,t) \in E$.

Figure~\ref{fig:prior_stats_imbalance_homophily} plots the adjusted edge homophily against the level of class imbalance for node classification graphs. 
Let $y_u$ and $d_u$ denote the class label and degree of node $u$.
The fraction of same-class edges is
$s=\frac{1}{|E|}\sum_{\{u,v\}\in E}\mathbf{1}\{y_u=y_v\}$.
For each class $c$, its share of edge endpoints is
$p_c=\frac{1}{2|E|}\sum_{u\in V}d_u\,\mathbf{1}\{y_u=c\}$.
If two endpoints are drawn independently, the probability that their
labels agree is $q=\sum_c p_c^2$. The adjusted edge homophily
is $h_{\mathrm{adj}}=\frac{s-q}{1-q}$, defined when $q<1$.
Positive values indicate more same-class edges than expected under
this baseline, and negative values indicate fewer.

\begin{figure*}
  \centering
  \begin{subfigure}[t]{0.32\textwidth}
    \centering
    \includegraphics[width=\linewidth]{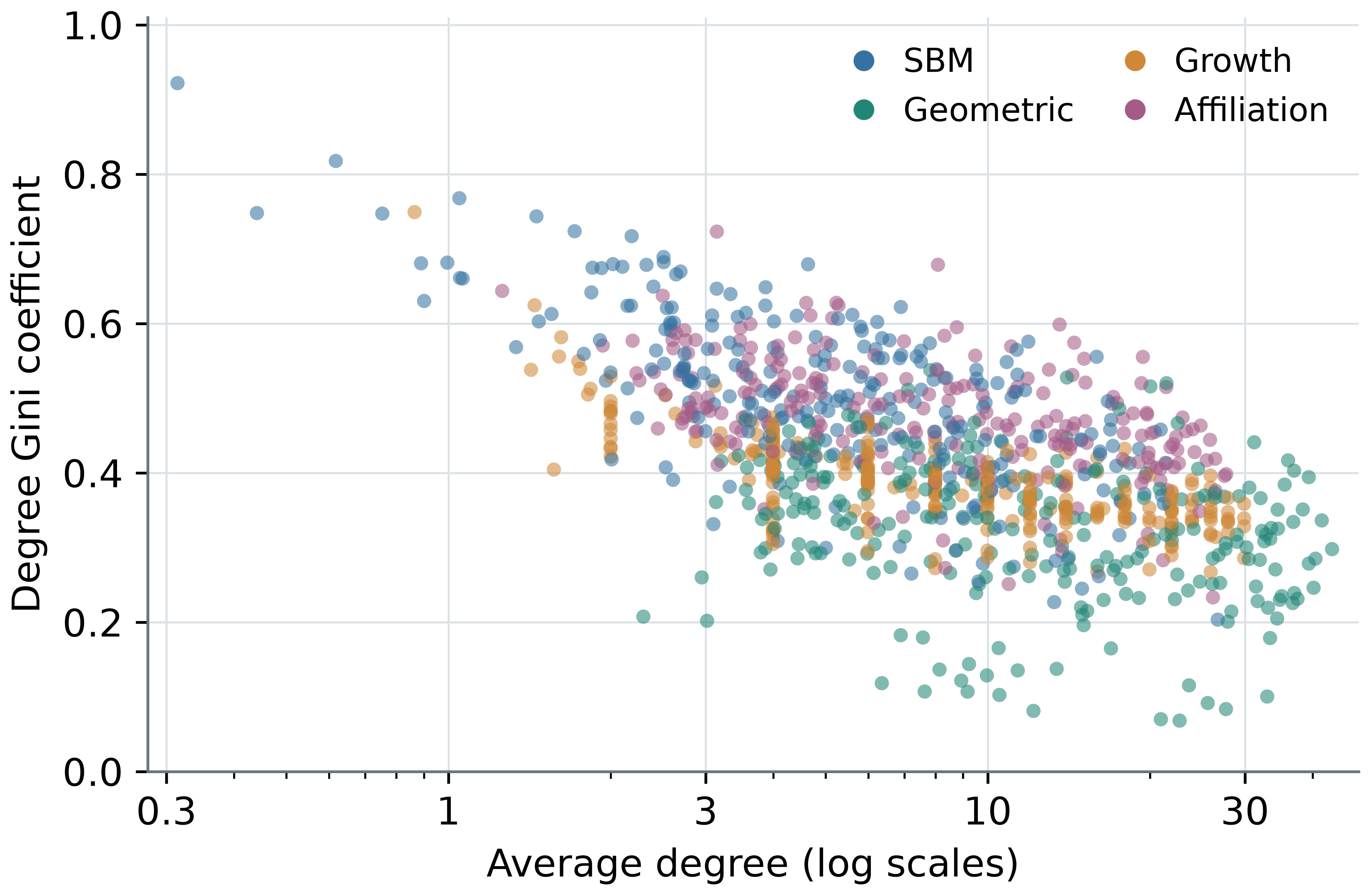}
    \caption{Degree Gini coefficient plotted against the average degree.}
    \label{fig:prior_stats_degree_gini}
  \end{subfigure}\hfill
  \begin{subfigure}[t]{0.32\textwidth}
    \centering
    \includegraphics[width=\linewidth]{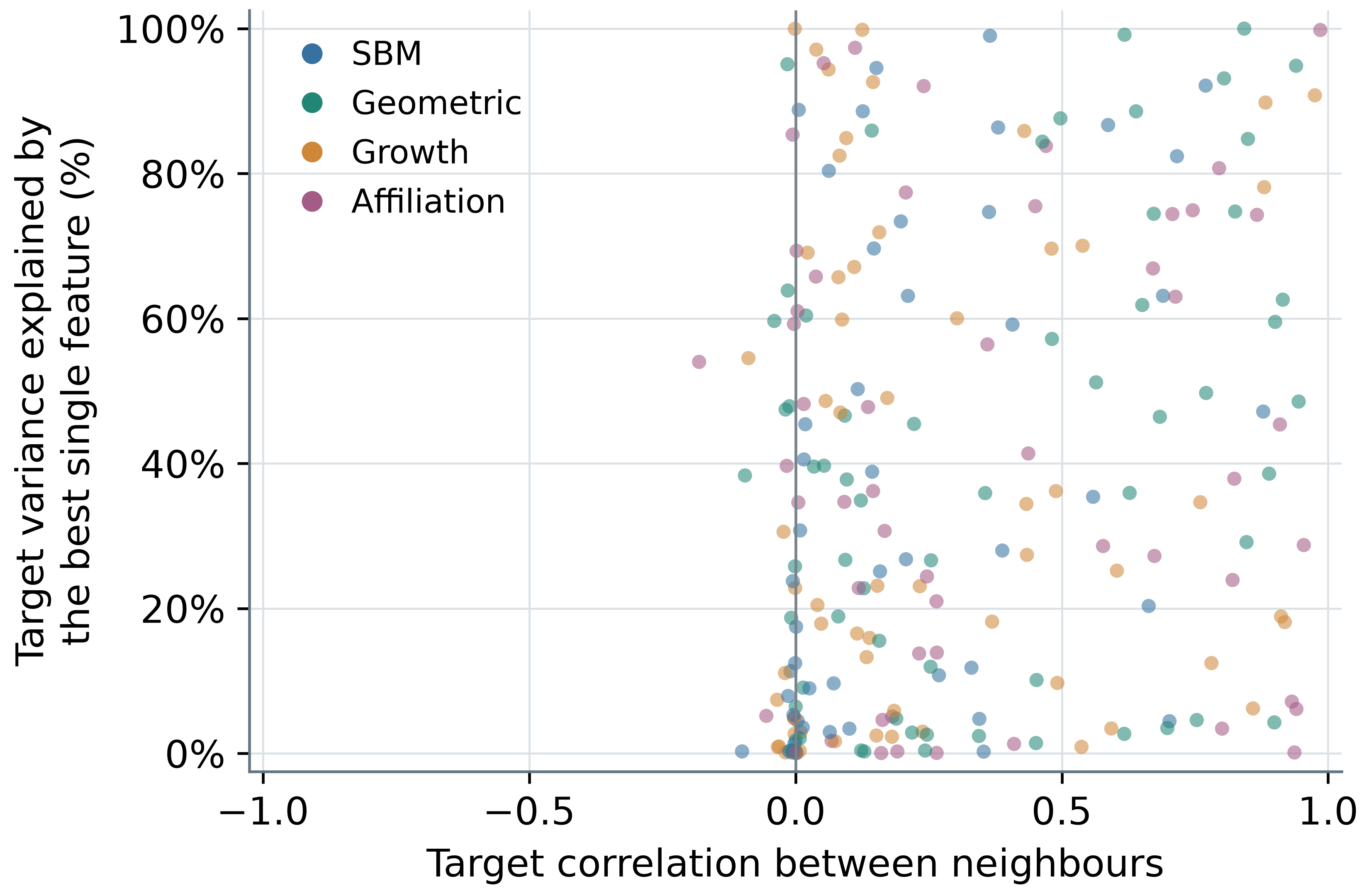}
    \caption{Target variance explained by the best feature plotted against the target correlation between neighbours.}
    \label{fig:prior_stats_target_corr_var}
  \end{subfigure}\hfill
    \begin{subfigure}[t]{0.32\textwidth}
    \centering
    \includegraphics[width=\linewidth]{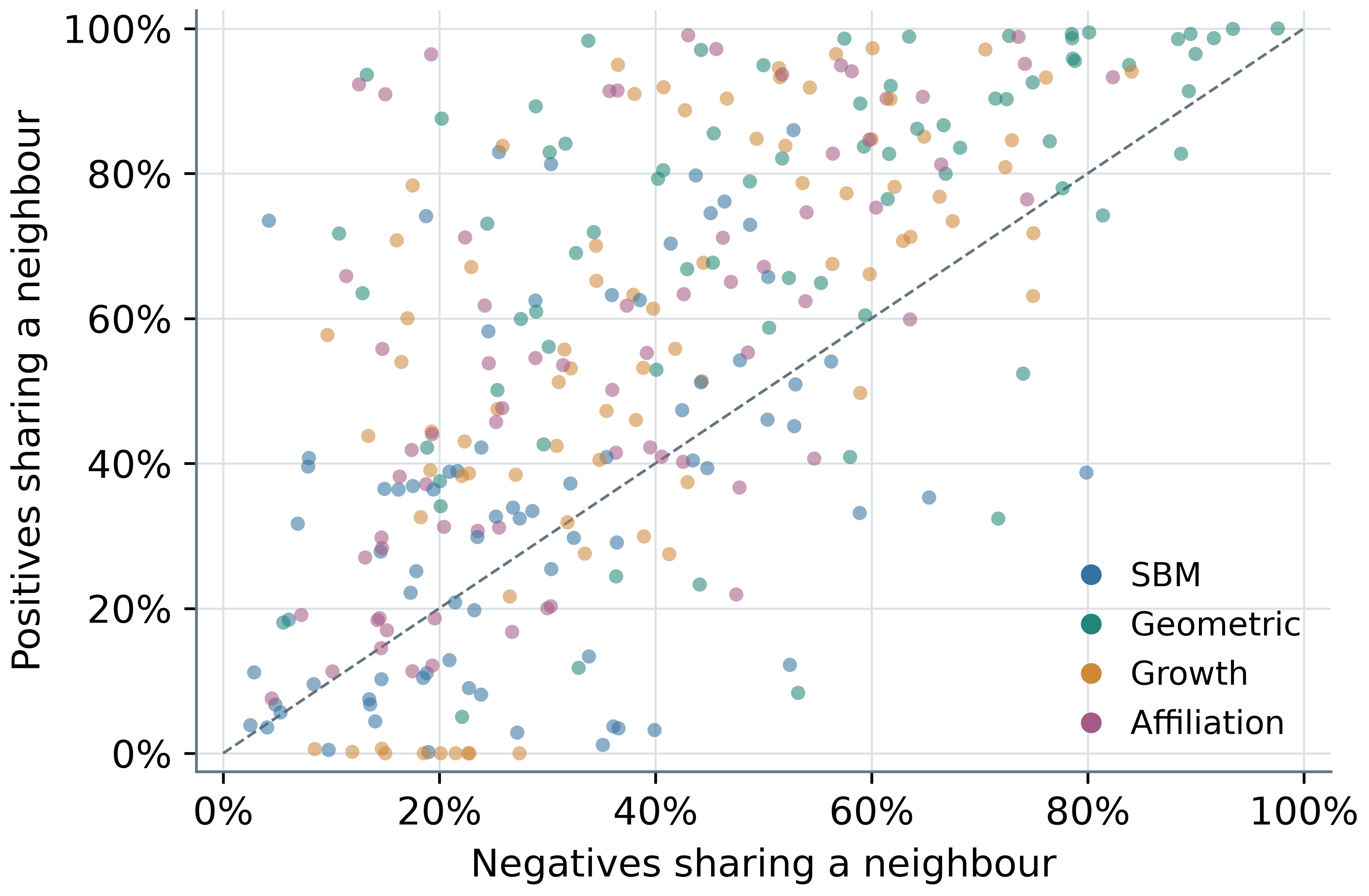}
    \caption{Percentage of hold-out positive edges that neighbours, plotted against sampled negative edges sharing a neighbour.}
    \label{fig:prior_stats_lp_positive_negative}
  \end{subfigure}
  \caption{Each sampled graph has 2048 nodes. Plot (a) uses 1024 graphs. (b) 225 NR graphs. (c) 300 LP graphs.}
  \label{fig:ap-prior-statistics}
\end{figure*}

\textbf{Additional statistics about the priors.} We provide additional statistics about our graph priors in Figure~\ref{fig:ap-prior-statistics}.
Figure~\ref{fig:prior_stats_degree_gini} provides an alternative measure of how concentrated the graphs are at different average degree to Figure~\ref{fig:prior_stats_share_of_top10}. Given graph $G = (V,E)$, order the nodes in ascending degrees. The degress are therefore $d_1 \leq d_2 \dots \leq d_{|V|}$. The degree Gini coefficient of the graph is calculated as
$G_{\mathrm{deg}}=\frac{1}{4|V||E|}\sum_{i=1}^{|V|}\sum_{j=1}^{|V|}|d_i-d_j|$.

Figure~\ref{fig:prior_stats_target_corr_var} shows how correlated the node features and targets are, plotted against how similar the neighbour nodes are in terms of regression targets. Target correlation is computed as the Pearson correlation coefficient between all neighbouring node regression target values. The y-axis is calculated as $max_j \{ \text{corr}(x_{uj}, y_u)^2\}$ for each feature $j$. We observe that most of our graphs have, on average, slightly positive and negative correlations among neighbours (x-axis values clustered around 0.0), with some establishing high homophily. Graphs with extremely informative features (y-axis value close to 100\%) and no informative features (y-axis value close to 0\%, therefore the target is likely to be correlated to the topology), exist across x-axis scales.

Figure~\ref{fig:prior_stats_lp_positive_negative} shows the percentage of holdout positive edges sharing a neighbour (forming a triangle) plotted against the percentage of negative samples sharing a neighbour, calculated with an equal number of positive and negative edges. It can be seem that we have a wide spectrum of "easy" positives (y-axis values close to 100\%) and ones where most do not share a neighbour (therefore, intuitively "hard" positives). We also have the easy negatives (x-axis value close to 0\%, indicate the two nodes are likely far apart) and the hard negatives (x-axis value close to 100\%).

\section{Additional Information about Architecture} \label{ap:architecture}
\textbf{Feature IDs.} Many recent tabular models~\cite{qu2026tabiclv, qu2026nvidiakumotabularpushing, grinsztajn2026tabpfn} borrow RoPE~\cite{su2024roformer} as positional encoding on the columns from the LLM literature. RoPE adds relative distances between sequential tokens was hypothesized to allow LLMs to extrapoloate to out-of-distribution long sequences. The motivation for the tabular models is to avoid representational collapse of similar columns and improve separability. 
Averaging predictions over column permutations at inference can reduce the bias introduced by relative column positions.

However, we do not think the additional relative distance offer any advantage. We hypothesize that simply adding random feature IDs is enough to separate columns without introducing any bias. We hypothesize that the more recent convergence on interleaving attention across dimensions should reduce the chance of representation collapse in columns. However, it is beyond our training budget to carry out a comprehensive ablation study on the RoPE and feature IDs.

\textbf{Model hyperparameters.}
We use initial feature embedding dimension $d=128$, 4 CLS tokens per node. We use 3 graph encoder rounds with 4 attention heads. The inducing vector dimension per feature set in ISAB is 128. We use 8 attention heads in the ICL blocks. Our final model contains 33M parameters.

\textbf{Regression bins.}
Let $z=(y-\mu)/\sigma$, where $\mu, \sigma$ are calculated over the context. The $B$ bins have borders $b_i=\Phi^{-1}(i/B)$ for $i=0,\ldots,B$, where $\Phi$ is the standard normal distribution function. Each bin has equal mass under this reference distribution. Let $p_i$ be its predicted probability and $c_i=\mathbb E[Z\mid b_{i-1}<Z\le b_i]$ for $Z\sim\mathcal N(0,1)$. The final prediction is given by $\sum_{i=1}^B p_i c_i$ on the standardised scale, or $\mu+\sigma\sum_{i=1}^B p_i c_i$ in the original units.

\textbf{ICL blocks.} We use 12 ICL blocks following the standard of many prior-fitted tabular FMs~\cite{qu2025tabicl, tabpfnv1, limix, eremeev2026graphpfn, choi2026learning}. The ICL module dominates model parameter count and inference forward pass time.

\begin{wrapfigure}{r}{0.48\textwidth}
    \centering
    \includegraphics[width=\linewidth]{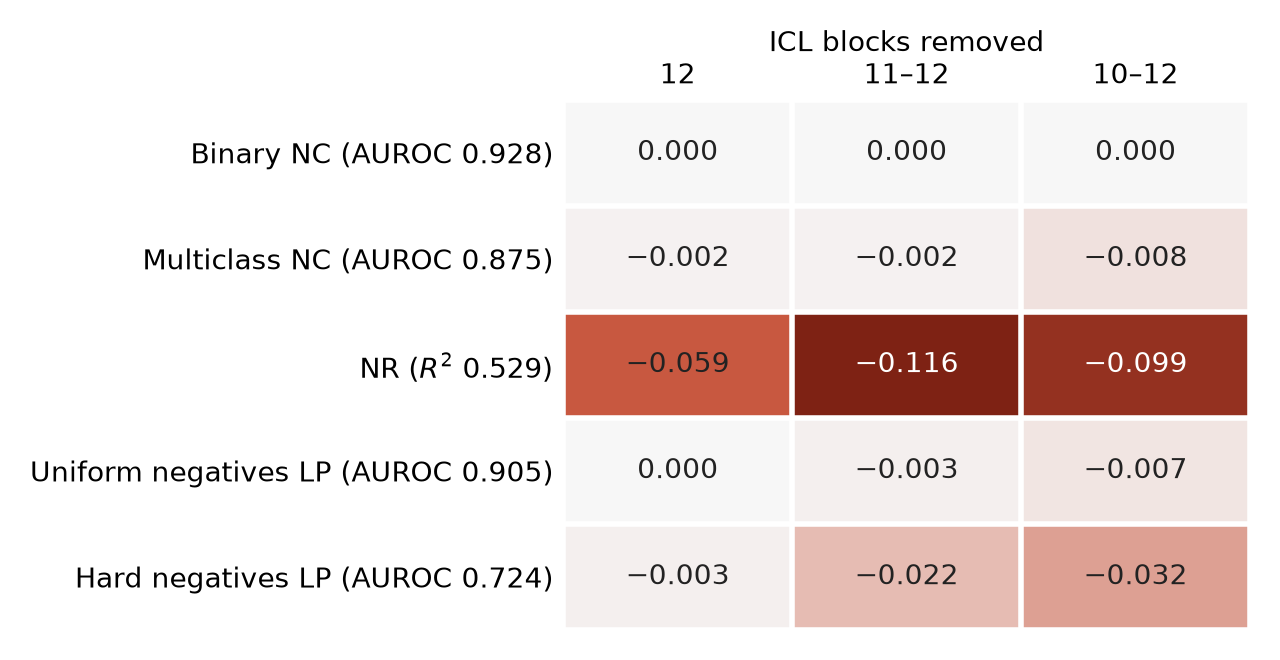}
    \caption{Study of the importance of late ICL blocks. We effectively remove the final blocks by setting them to the identity. We evaluate on separately generated graphs from the prior. We observe that node regression results are heavily, negatively impacted, followed by link prediction especially for hard links.}
    \label{fig:ablation-icl}
\end{wrapfigure}

We conduct a study of the importance of the late ICL blocks in Figure~\ref{fig:ablation-icl}. By setting the the final block (12), the last two and three blocks to the identity, we measure the impact in the validation scores. We use a 100K step stage 1 checkpoint trained during the development process. Binary node classification results are completely unimpacted. Multiclass NC and link prediction (using randomly sampled negatives) are statistically indifferent. This shows that they do not utilize late ICL blocks. However, we find that node regression and link prediction (using hard negatives) deteriorates. We believe further mechanistic analysis of the model internals will lead to further insights and understanding about when and why GFMs work in different scenarios.

\section{Details about training and inference}
\subsection{Training configuration} \label{ap:train-config}
We use a linear warmup of $2\%$ followed by cosine learning-rate decay in both training stages. Stage 1 learning rate peaks at $4\times10^{-4}$. Sage 1 has 500K steps. The optimizer uses decoupled weight decay with a fixed coefficient of 0.01 on weight matrices. A global gradient-norm clip of 10 is applied. Validation scores on synthetically generated graphs unseen during training are calculated every 1000 steps to monitor the training progress.

Training is carried out on 8 A100 80GB GPUs. Stage 1 takes around 6 days.

\subsection{Microbatching ablation} \label{ap:train-config-ablation}
We evolved our training process iteratively. At first (\textit{batched}), we batch the 64 graphs in each step by sampling the feature count, task and context fraction per step. 
We noticed that this reduced the time per step and shifted the bottleneck
from model training to prior generation.
As a result, we increased the workload of pre-generation of graphs priors (\textit{+ prior lookahead}) to let the workers generate graphs for up to 64 steps ahead. We then try to improve the quality of a step by introducing \textit{+ mixed microbatches}. 
Graphs in each microbatch share the task, context fraction and target average degree. For link prediction, they also share the number of context and hold-out positive edges. The intuition is that this provides more diversity of graphs for each step, which makes the gradient more informative, and increases the data efficiency of the training process while retaining the benefit of batching for throughput.
Each of the 8 GPU accepts 8 graphs for per step. The 8 graphs may be from one or more microbatch. The size of the microbatches is determined by the number of features. For $[2,66)$ features, a microbatch contains 8 graphs. For $[66,78)$ features, a microbatch contains $\leq7$ graphs. Hence each GPU will process two microbatches, the first consisting of 7 graphs, the second of 1 graph. For $[78,94)$ features, microbatch has $\leq 6$ graphs. For $[94, 100]$ features, a microbatch has $\leq 5$ graphs.
All preceding experiments use the AdamW optimizer. In the end, we also use the \textit{+ muon} optimizer. We observed expected improvement in our setting.

\begin{figure}
    \centering
    \includegraphics[width=\textwidth]{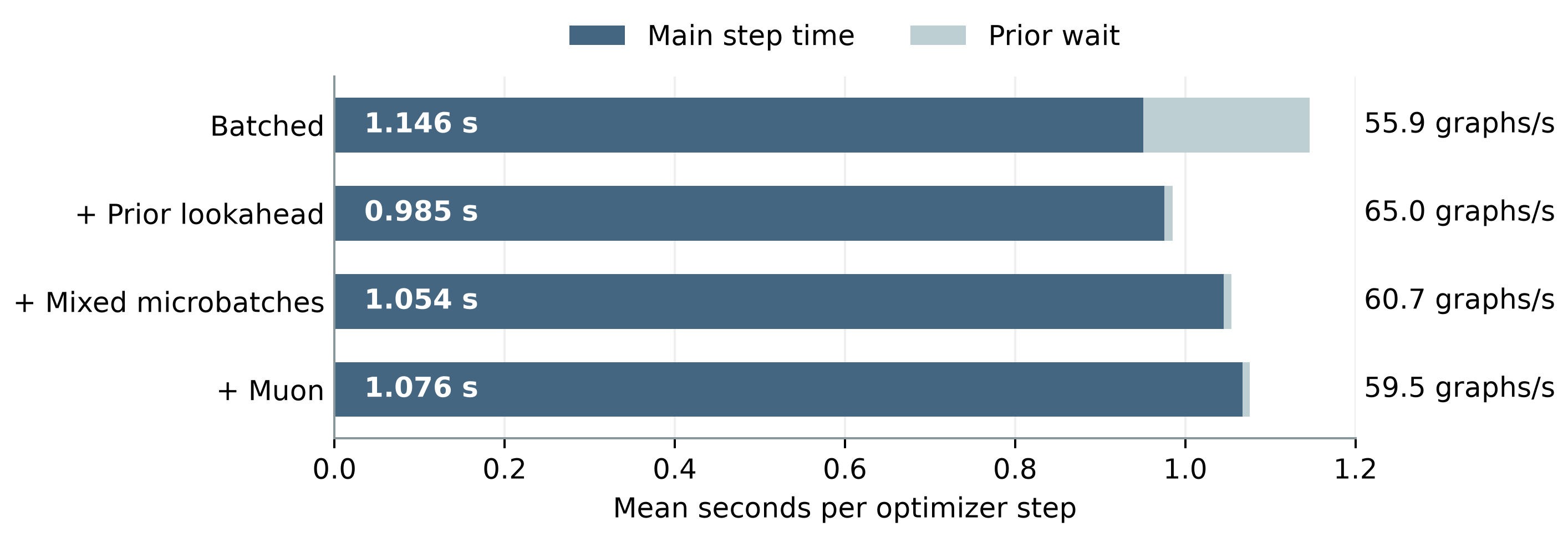}
    \caption{Comparison of training time per step. Under \textit{batched} setting, prior generation becomes the bottleneck, which removed in \textit{+ prior lookahead}. Using mixed microbatches increases step time by about $7\%$. All statistics are calculated averaging 4000 steps.}
    \label{fig:training_throughput}
\end{figure}

\begin{figure}
    \centering
    \includegraphics[width=\textwidth]{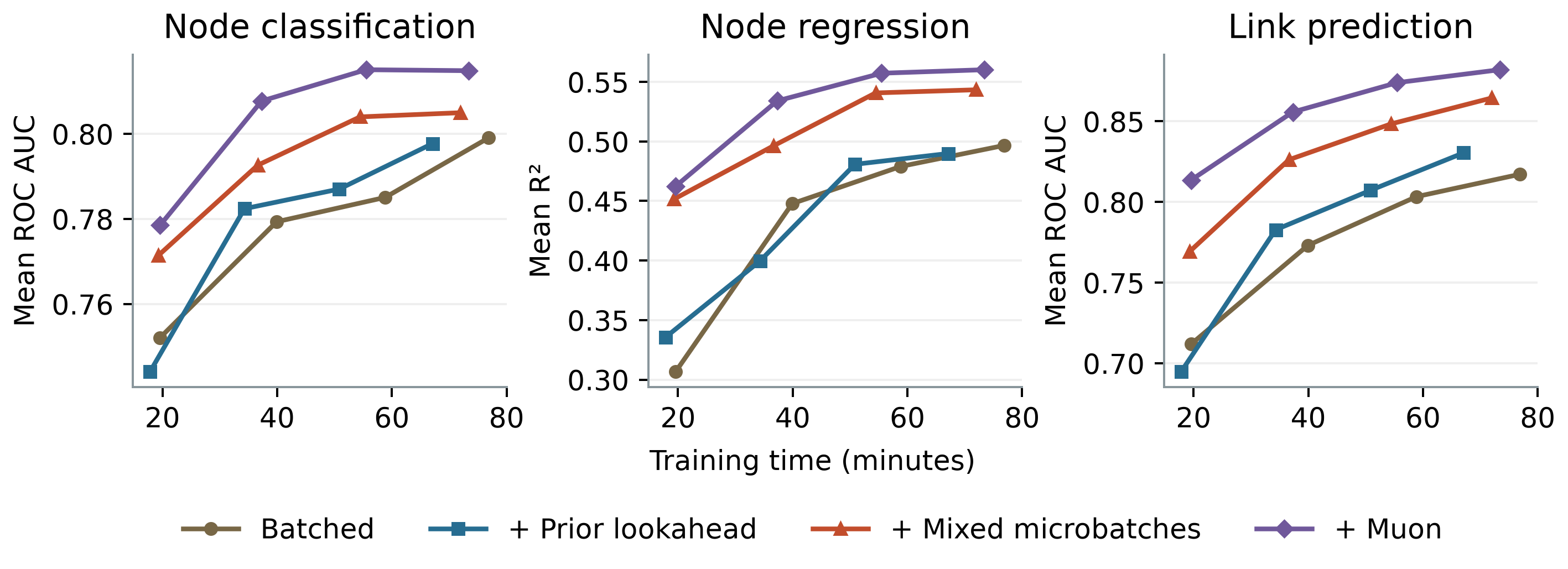}
    \caption{Comparison of the validation scores on all 3 tasks. Each group of 80 graphs consist of 2 feature ranges ($[2,10]$ and $[30,100]$, 8 size and context size combinations (128, 512, 1024, 2048, or 8192 nodes), with $50\%$ context, or possibly $10\%$ context for the two largest sizes. The node classification validation uses one group each for binary and multiclass ($[3,10]$) classification, for a total of 160 graphs. The node regression and link prediction validation uses one group each.}
    \label{fig:training_validation}
\end{figure}

A bar chart of how the step time evolved is shown in Figure~\ref{fig:training_throughput}. The plots of the validation scores on different tasks are shown in Figure~\ref{fig:training_validation}. Each curve ends at 4000 step, hence they have different length. We can see that each change improves the training process for the same time (and compute) budget consistently across all tasks.

\subsection{Inference Ensembling} \label{ap:inference-ensembling}
We optionally apply the Yeo-Johnson power transformation with probability 0.5. Afterwards, we fit the mean $\mu$ and standard deviation $\sigma$ on the train rows, per column, and filter values outside of $\mu \pm 4\sigma$. We recompute $\mu'$ and $\sigma$. Then, each cell $c$ (per column) is clipped again to $min\{\mu' + 4\sigma + log(1 + |c|), max(\mu'-4\sigma' - log(1+|c|), c)\}$. This ``soft clipping" avoid collapsing all values outside of $4\sigma$ to $4\sigma$.

\newpage
\section{Detailed experiment results}
We reported detailed evaluation results on a diverse set of real-world graphs under different split protocols and metrics, against classical baselines (for example, GNNs) and other graph foundation models whenever appropriate.

\subsection{Node classification} \label{ap:result-node-classification}

Table~\ref{tab:graphland-nc} contains detailed results for node classification on 4 GraphLand datasets. All previous results are taken directly from \citet{eremeev2026graphpfn} since we use the exact same setup. We describe necessary details below for completeness.
RL is the provided split of 10/10/80. RH is the provided split of 50/25/25. $\pm$ represent standard deviation taken over 10 runs for small dataset, and 5 runs for larger ones.
The first set of rows are classifical methods that are mostly supervised predictors trained per dataset. The NFA variants add pre-aggregated feature engineering. Training budget is usually 100 Optuna hyperparameter trials whenever applicable. 
The second set consist of widely popular supervised graph neural networks trained on each dataset. 
Each uses 1000 full-batch steps.
We use a grid search over hyperparameters such as learning rate and dropout.
The GNN architectures are fixed.
The third set are other graph foundation models that require no training.

\begin{table*}
\centering\small\setlength{\tabcolsep}{3pt}
\caption{GraphLand node classification results.
NFA denotes neighborhood feature aggregation. $^{\ddagger}$ marks our run of baselines following the evaluation protocol.}
\label{tab:graphland-nc}
\begin{tabular*}{\textwidth}{@{\extracolsep{\fill}}llrrrr@{}}\toprule
Model & Split & \shortstack{hm-categories$^\dagger$\\Acc.} & \shortstack{tolokers-2\\AP} & \shortstack{city-reviews\\AP} & \shortstack{artnet-exp\\AP} \\
\midrule
ResMLP & \scriptsize RL & $37.72\pm0.18$ & $41.16\pm1.13$ & $71.32\pm0.11$ & $35.07\pm2.34$ \\[-1pt]
 & \scriptsize RH & $43.12\pm0.25$ & $45.96\pm0.46$ & $75.21\pm0.08$ & $43.55\pm0.23$ \\[2pt]
XGBoost & \scriptsize RL & $40.04\pm0.09$ & $45.76\pm1.00$ & $74.70\pm0.13$ & $41.92\pm0.82$ \\[-1pt]
 & \scriptsize RH & $46.68\pm0.13$ & $49.31\pm1.05$ & $77.77\pm0.13$ & $45.34\pm0.40$ \\[2pt]
LightGBM & \scriptsize RL & $39.73\pm0.08$ & $44.60\pm0.12$ & $74.51\pm0.04$ & $41.21\pm0.12$ \\[-1pt]
 & \scriptsize RH & $47.28\pm0.14$ & $49.92\pm0.19$ & $77.88\pm0.13$ & $44.98\pm0.80$ \\[2pt]
CatBoost & \scriptsize RL & $40.72\pm0.40$ & $46.10\pm0.35$ & $74.77\pm0.10$ & $42.50\pm0.12$ \\[-1pt]
 & \scriptsize RH & $46.98\pm0.24$ & $50.52\pm0.19$ & $78.00\pm0.05$ & $45.50\pm0.15$ \\[2pt]
ResMLP-NFA & \scriptsize RL & $48.72\pm0.38$ & $48.14\pm1.40$ & $76.02\pm0.14$ & $38.25\pm0.56$ \\[-1pt]
 & \scriptsize RH & $61.34\pm0.34$ & $56.77\pm1.15$ & $79.80\pm0.07$ & $44.52\pm0.44$ \\[2pt]
LightGBM-NFA & \scriptsize RL & $56.55\pm0.15$ & $56.16\pm0.28$ & $78.33\pm0.04$ & $45.40\pm0.13$ \\[-1pt]
 & \scriptsize RH & $67.09\pm0.15$ & $62.19\pm0.35$ & $81.63\pm0.06$ & $49.26\pm0.18$ \\[2pt]
\midrule
GCN & \scriptsize RL & $61.70\pm0.35$ & $51.32\pm0.96$ & $77.15\pm0.28$ & $43.09\pm0.38$ \\[-1pt]
 & \scriptsize RH & $73.38\pm0.42$ & $60.49\pm0.86$ & $81.05\pm0.10$ & $49.80\pm0.35$ \\[2pt]
GraphSAGE & \scriptsize RL & $56.75\pm0.53$ & $53.73\pm0.53$ & $77.82\pm0.13$ & $42.65\pm0.59$ \\[-1pt]
 & \scriptsize RH & $73.34\pm0.68$ & $58.42\pm0.92$ & $80.75\pm0.06$ & $48.49\pm0.37$ \\[2pt]
GAT & \scriptsize RL & $67.96\pm0.33$ & $53.78\pm1.34$ & $77.67\pm0.13$ & $46.62\pm0.32$ \\[-1pt]
 & \scriptsize RH & $79.19\pm0.21$ & $63.76\pm1.30$ & $81.10\pm0.11$ & $50.62\pm0.35$ \\[2pt]
GT & \scriptsize RL & $69.23\pm0.50$ & $54.50\pm1.20$ & $76.97\pm0.21$ & $45.16\pm0.46$ \\[-1pt]
 & \scriptsize RH & $79.28\pm0.31$ & $60.32\pm1.21$ & $80.50\pm0.14$ & $49.32\pm1.00$ \\[2pt]
\midrule
OpenGraph & \scriptsize RL & $9.49\pm0.93$ & $40.49\pm0.31$ & $58.44\pm1.08$ & $15.65\pm1.23$ \\[-1pt]
 & \scriptsize RH & $11.69\pm0.84$ & $44.62\pm1.35$ & $62.96\pm0.84$ & $23.72\pm1.86$ \\[2pt]
AnyGraph & \scriptsize RL & $15.47\pm2.36$ & $31.33\pm2.89$ & $64.37\pm1.29$ & $13.14\pm1.15$ \\[-1pt]
 & \scriptsize RH & $15.65\pm2.82$ & $30.21\pm3.32$ & $65.04\pm1.41$ & $15.80\pm1.90$ \\[2pt]
TS-GNN & \scriptsize RL & $20.09\pm1.29$ & $38.54\pm0.94$ & $43.46\pm5.17$ & $20.44\pm1.05$ \\[-1pt]
 & \scriptsize RH & $15.48\pm1.93$ & $31.83\pm2.55$ & $11.84\pm1.98$ & $13.38\pm2.59$ \\[2pt]
GCOPE & \scriptsize RL & $19.51\pm0.07$ & $28.67\pm1.42$ & $67.38\pm1.23$ & $16.10\pm2.79$ \\[-1pt]
 & \scriptsize RH & $19.99\pm0.12$ & $31.79\pm1.95$ & $69.74\pm0.36$ & $23.86\pm2.33$ \\[2pt]
GraphPFN & \scriptsize RL & $55.25 \pm 0.75$ & $61.29 \pm 0.12$ & $80.25 \pm 0.05$ & $51.79 \pm 0.11$ \\[-1pt]
 & \scriptsize RH & {$71.88 \pm 0.92$$^{\ddagger}$} & {$67.87 \pm 0.13$$^{\ddagger}$} & {$82.20 \pm 0.08$$^{\ddagger}$} & {$56.80 \pm 0.08$$^{\ddagger}$} \\[2pt]
\midrule
NeoGFM & \scriptsize RL & {$78.56 \pm 0.12$} & {$63.34 \pm 0.04$} & {$80.78 \pm 0.04$} & {$55.57 \pm 0.05$} \\[-1pt]
 & \scriptsize RH & {$86.50 \pm 0.10$} & {$68.57 \pm 0.12$} & {$83.13 \pm 0.02$} & {$59.14 \pm 0.06$} \\[2pt]
\bottomrule
\end{tabular*}
\end{table*}

Table~\ref{tab:more-datasets-nc} contains additional results on more widely used homophilic and heterophilic datasets.
L represents 10/10/80 split. The specific mask sare generated according to the protocol and differ across runs. 
H represents the 50/25/25 split. The 5 heterophilic graphs use the provided ten masks under the protocol, so the exact masks are reused. The 2 homophlic graphs generate 10 random splits according to the protocol. Datasets are ordered by decreasing adjusted edge homophily, computed on unique undirected edges after removing self-loops. Low-label scores come from \citet{eremeev2026graphpfn}, which uses error-correcting output codes for Roman-empire. High-label scores come from \citet{platonov2023a}.

\begin{table*}
\centering
\caption{Additional node classification results on real-world datasets.
The first two datasets are homophilic and the next five are heterophilic. $^{\ddagger}$ marks our run following the evaluation protocol, and other results are obtained from the referenced sources. amazon-r is amazon ratings dataset.}
\label{tab:more-datasets-nc}
\footnotesize
\setlength{\tabcolsep}{0.9pt}
\renewcommand{\arraystretch}{1.12}
\newcommand{\ncscore}[2]{#1{\fontsize{6}{7}\selectfont\(\pm\)#2}}
\newcommand{\ncouterrule}{\noalign{\hrule height 0.85pt}}
\newcommand{\ncgrouprule}{\noalign{\vskip 1pt\hrule height 0.5pt\vskip 1pt}}
\begin{tabular*}{\textwidth}{@{}l@{\hspace{3pt}}c@{\hspace{3pt}\extracolsep{\fill}}rr@{\hspace{4.55pt}}rrrrr@{}}
\ncouterrule
\noalign{\vskip 2pt}
 &  & PubMed & \multicolumn{1}{r@{\hspace{2pt}\rule[-0.25ex]{0.55pt}{1.6ex}\hspace{2pt}}}{Wiki-CS} & amazon-r. & tolokers & questions & minesweeper & roman-emp. \\
Model & Split & Acc. & \multicolumn{1}{r@{\hspace{2pt}\rule[-0.25ex]{0.55pt}{1.6ex}\hspace{2pt}}}{Acc.} & Acc. & AUC & AUC & AUC & Acc. \\
\ncgrouprule
GCN & L & \ncscore{85.46}{0.19} & \ncscore{81.74}{0.21} & \ncscore{41.43}{0.49} & \ncscore{82.27}{0.50}$^{\ddagger}$ & \ncscore{71.66}{0.79}$^{\ddagger}$ & \ncscore{89.47}{0.61}$^{\ddagger}$ & \ncscore{68.47}{0.60} \\
 & H & \ncscore{88.46}{0.46}$^{\ddagger}$ & \ncscore{84.21}{0.75}$^{\ddagger}$ & \ncscore{48.70}{0.63} & \ncscore{83.64}{0.67} & \ncscore{76.09}{1.27} & \ncscore{89.75}{0.52} & \ncscore{73.69}{0.74} \\[1pt]
GraphSAGE & L & \ncscore{86.04}{0.27} & \ncscore{81.50}{0.27} & \ncscore{40.07}{0.53} & \ncscore{78.18}{1.30}$^{\ddagger}$ & \ncscore{70.48}{1.06}$^{\ddagger}$ & \ncscore{89.43}{0.51}$^{\ddagger}$ & \ncscore{73.85}{0.46} \\
 & H & \ncscore{88.97}{0.47}$^{\ddagger}$ & \ncscore{85.06}{0.51}$^{\ddagger}$ & \ncscore{53.63}{0.39} & \ncscore{82.43}{0.44} & \ncscore{76.44}{0.62} & \ncscore{93.51}{0.57} & \ncscore{85.74}{0.67} \\[1pt]
GAT & L & \ncscore{84.81}{0.24} & \ncscore{82.25}{0.27} & \ncscore{40.67}{0.55} & \ncscore{81.63}{0.45}$^{\ddagger}$ & \ncscore{72.27}{1.35}$^{\ddagger}$ & \ncscore{89.75}{0.41}$^{\ddagger}$ & \ncscore{69.58}{0.64} \\
 & H & \ncscore{88.07}{0.62}$^{\ddagger}$ & \ncscore{84.31}{0.53}$^{\ddagger}$ & \ncscore{49.09}{0.63} & \ncscore{83.70}{0.47} & \ncscore{77.43}{1.20} & \ncscore{92.01}{0.68} & \ncscore{80.87}{0.30} \\[1pt]
GT & L & \ncscore{84.95}{0.19} & \ncscore{82.54}{0.21} & \ncscore{41.56}{0.40} & \ncscore{81.61}{0.55}$^{\ddagger}$ & \ncscore{70.31}{0.76}$^{\ddagger}$ & \ncscore{89.12}{0.38}$^{\ddagger}$ & \ncscore{71.49}{0.80} \\
 & H & \ncscore{87.79}{0.42}$^{\ddagger}$ & \ncscore{85.13}{0.95}$^{\ddagger}$ & \ncscore{51.17}{0.66} & \ncscore{83.23}{0.64} & \ncscore{77.95}{0.68} & \ncscore{91.85}{0.76} & \ncscore{86.51}{0.73} \\[1pt]
\ncgrouprule
GAT-sep & L & \ncscore{86.00}{0.47}$^{\ddagger}$ & \ncscore{81.36}{0.60}$^{\ddagger}$ & \ncscore{40.76}{0.50}$^{\ddagger}$ & \ncscore{80.51}{0.96}$^{\ddagger}$ & \ncscore{72.13}{0.70}$^{\ddagger}$ & \ncscore{90.22}{0.40}$^{\ddagger}$ & \ncscore{76.00}{0.42}$^{\ddagger}$ \\
 & H & \ncscore{89.13}{0.40}$^{\ddagger}$ & \ncscore{85.25}{0.37}$^{\ddagger}$ & \ncscore{52.70}{0.62} & \ncscore{83.78}{0.43} & \ncscore{76.79}{0.71} & \ncscore{93.91}{0.35} & \ncscore{88.75}{0.41} \\[1pt]
FSGNN & L & \ncscore{86.73}{0.35}$^{\ddagger}$ & \ncscore{80.93}{0.56}$^{\ddagger}$ & \ncscore{41.88}{0.49}$^{\ddagger}$ & \ncscore{79.07}{0.69}$^{\ddagger}$ & \ncscore{75.33}{0.53}$^{\ddagger}$ & \ncscore{88.46}{0.52}$^{\ddagger}$ & \ncscore{72.73}{0.34}$^{\ddagger}$ \\
 & H & \ncscore{89.77}{0.35}$^{\ddagger}$ & \ncscore{84.61}{0.57}$^{\ddagger}$ & \ncscore{52.74}{0.83} & \ncscore{82.76}{0.61} & \ncscore{78.86}{0.92} & \ncscore{90.08}{0.70} & \ncscore{79.92}{0.56} \\[1pt]
\ncgrouprule
OpenGraph & L & \ncscore{70.30}{2.67} & \ncscore{75.66}{0.39} & \ncscore{29.36}{1.24} & \ncscore{70.32}{1.05}$^{\ddagger}$ & \ncscore{52.68}{6.44}$^{\ddagger}$ & \ncscore{50.57}{0.48}$^{\ddagger}$ & \ncscore{5.29}{0.17}$^{\ddagger}$ \\
 & H & \ncscore{75.73}{1.71}$^{\ddagger}$ & \ncscore{78.85}{1.03}$^{\ddagger}$ & \ncscore{34.90}{1.50}$^{\ddagger}$ & \ncscore{71.67}{1.16}$^{\ddagger}$ & \ncscore{61.55}{3.42}$^{\ddagger}$ & \ncscore{51.03}{1.14}$^{\ddagger}$ & \ncscore{5.40}{0.41}$^{\ddagger}$ \\[1pt]
AnyGraph & L & \ncscore{65.31}{6.26} & \ncscore{65.17}{2.51} & \ncscore{33.49}{3.44} & \ncscore{66.98}{2.23}$^{\ddagger}$ & \ncscore{54.49}{4.27}$^{\ddagger}$ & \ncscore{55.51}{2.65}$^{\ddagger}$ & \ncscore{13.19}{0.65}$^{\ddagger}$ \\
 & H & \ncscore{65.72}{4.95}$^{\ddagger}$ & \ncscore{69.23}{2.50}$^{\ddagger}$ & \ncscore{34.33}{5.07}$^{\ddagger}$ & \ncscore{67.32}{1.83}$^{\ddagger}$ & \ncscore{61.31}{2.63}$^{\ddagger}$ & \ncscore{58.87}{2.80}$^{\ddagger}$ & \ncscore{13.42}{0.56}$^{\ddagger}$ \\[1pt]
TS-GNN & L & \ncscore{64.41}{5.11} & \ncscore{46.25}{9.77} & \ncscore{43.00}{0.13} & \ncscore{72.66}{0.66}$^{\ddagger}$ & \ncscore{57.66}{1.33}$^{\ddagger}$ & \ncscore{50.51}{0.52}$^{\ddagger}$ & \ncscore{15.19}{0.21}$^{\ddagger}$ \\
 & H & \ncscore{58.14}{1.07}$^{\ddagger}$ & \ncscore{32.10}{1.38}$^{\ddagger}$ & \ncscore{45.97}{0.48}$^{\ddagger}$ & \ncscore{66.02}{1.27}$^{\ddagger}$ & \ncscore{53.83}{1.69}$^{\ddagger}$ & \ncscore{49.22}{1.15}$^{\ddagger}$ & \ncscore{16.79}{0.36}$^{\ddagger}$ \\[1pt]
GraphPFN & L & \ncscore{90.50}{0.15} & \ncscore{82.01}{0.19} & \ncscore{44.94}{0.15} & \ncscore{84.80}{0.38}$^{\ddagger}$ & \ncscore{75.49}{0.82}$^{\ddagger}$ & \ncscore{75.05}{1.99}$^{\ddagger}$ & \ncscore{64.47}{0.29} \\
 & H & \ncscore{91.92}{0.20}$^{\ddagger}$ & \ncscore{85.21}{0.52}$^{\ddagger}$ & \ncscore{48.42}{0.46}$^{\ddagger}$ & \ncscore{86.71}{0.64}$^{\ddagger}$ & \ncscore{78.48}{0.97}$^{\ddagger}$ & \ncscore{87.70}{0.76}$^{\ddagger}$ & \ncscore{69.29}{0.76}$^{\ddagger}$ \\[1pt]
\ncgrouprule
NeoGFM & L & \ncscore{90.87}{0.21} & \ncscore{84.44}{0.41} & \ncscore{45.08}{0.51} & \ncscore{85.54}{0.22} & \ncscore{77.05}{1.07} & \ncscore{87.41}{1.76} & \ncscore{73.83}{0.58} \\
 & H & \ncscore{92.08}{0.25} & \ncscore{87.66}{0.50} & \ncscore{57.51}{0.41} & \ncscore{87.31}{0.55} & \ncscore{80.03}{1.00} & \ncscore{91.91}{0.48} & \ncscore{79.06}{0.59} \\[1pt]
\bottomrule
\end{tabular*}
\end{table*}

\subsection{Node Regression} \label{ap:result-node-regression}
Table~\ref{tab:graphland-nr} contains detailed results on GraphLand regression datasets.

\begin{table*}
\centering\small\setlength{\tabcolsep}{3pt}
\caption{GraphLand node regression. $\ddagger$ marks our run of the baselines under the evaluation protocol. MLE represents memory limited exceed.}
\label{tab:graphland-nr}
\begin{tabular*}{\textwidth}{@{\extracolsep{\fill}}llrrrrrr@{}}\toprule
Model & Split & \shortstack{hm-prices\\$R^2$} & \shortstack{avazu-ctr\\$R^2$} & \shortstack{city-roads-M\\$R^2$} & \shortstack{city-roads-L\\$R^2$} & \shortstack{twitch-views\\$R^2$} & \shortstack{artnet-views\\$R^2$} \\
\midrule
ResMLP & \scriptsize RL & $62.66\pm0.37$ & $24.54\pm0.36$ & $54.77\pm0.15$ & $46.47\pm0.29$ & $13.35\pm0.02$ & $29.71\pm0.60$ \\[-1pt]
 & \scriptsize RH & $70.11\pm0.48$ & $28.03\pm0.22$ & $62.43\pm0.32$ & $53.09\pm0.17$ & $13.36\pm0.01$ & $36.10\pm0.17$ \\[2pt]
XGBoost & \scriptsize RL & $65.68\pm0.16$ & $26.72\pm0.02$ & $59.14\pm0.11$ & $53.75\pm0.07$ & $13.39\pm0.00$ & $32.74\pm0.04$ \\[-1pt]
 & \scriptsize RH & $74.49\pm0.14$ & $29.70\pm0.05$ & $70.93\pm0.05$ & $64.62\pm0.07$ & $13.34\pm0.02$ & $36.83\pm0.06$ \\[2pt]
LightGBM & \scriptsize RL & $65.44\pm0.09$ & $25.83\pm0.04$ & $57.76\pm0.10$ & $52.65\pm0.08$ & $13.38\pm0.01$ & $32.47\pm0.04$ \\[-1pt]
 & \scriptsize RH & $73.99\pm0.11$ & $29.60\pm0.02$ & $70.01\pm0.19$ & $63.66\pm0.09$ & $13.37\pm0.00$ & $36.38\pm0.08$ \\[2pt]
CatBoost & \scriptsize RL & $66.85\pm0.28$ & $26.10\pm0.04$ & $57.53\pm0.18$ & $51.43\pm0.17$ & $13.20\pm0.03$ & $32.89\pm0.05$ \\[-1pt]
 & \scriptsize RH & $74.92\pm0.14$ & $29.68\pm0.10$ & $69.32\pm0.17$ & $61.24\pm0.11$ & $13.25\pm0.03$ & $37.47\pm0.05$ \\[2pt]
ResMLP-NFA & \scriptsize RL & $67.19\pm0.30$ & $31.11\pm0.30$ & $57.82\pm0.14$ & $50.85\pm0.18$ & $51.43\pm0.60$ & $51.03\pm0.41$ \\[-1pt]
 & \scriptsize RH & $74.99\pm0.50$ & $34.93\pm0.21$ & $65.87\pm0.31$ & $57.96\pm0.15$ & $56.97\pm0.28$ & $54.95\pm0.55$ \\[2pt]
LightGBM-NFA & \scriptsize RL & $70.46\pm0.09$ & $31.72\pm0.06$ & $61.00\pm0.05$ & $55.26\pm0.04$ & $60.20\pm0.01$ & $56.55\pm0.04$ \\[-1pt]
 & \scriptsize RH & $79.78\pm0.09$ & $35.35\pm0.04$ & $72.09\pm0.07$ & $66.24\pm0.08$ & $62.14\pm0.01$ & $60.30\pm0.07$ \\[1pt]
\midrule
GCN & \scriptsize RL & $69.76\pm0.38$ & $30.47\pm0.27$ & $59.05\pm0.16$ & $53.26\pm0.14$ & $75.55\pm0.05$ & $55.99\pm0.26$ \\[-1pt]
 & \scriptsize RH & $79.76\pm0.76$ & $34.96\pm0.11$ & $69.95\pm0.11$ & $64.65\pm0.27$ & $77.12\pm0.11$ & $61.02\pm0.13$ \\[2pt]
GraphSAGE & \scriptsize RL & $70.54\pm0.21$ & $31.84\pm0.24$ & $57.51\pm0.53$ & $52.43\pm0.25$ & $66.87\pm0.11$ & $49.79\pm0.51$ \\[-1pt]
 & \scriptsize RH & $79.89\pm0.46$ & $35.20\pm0.20$ & $70.20\pm0.59$ & $65.77\pm0.43$ & $72.02\pm0.16$ & $56.65\pm0.50$ \\[2pt]
GAT & \scriptsize RL & $73.17\pm0.50$ & $33.20\pm0.20$ & $59.11\pm0.20$ & $53.43\pm0.20$ & $72.93\pm0.17$ & $53.36\pm0.78$ \\[-1pt]
 & \scriptsize RH & $81.68\pm0.41$ & $35.74\pm0.19$ & $70.53\pm0.40$ & $66.03\pm0.24$ & $76.06\pm0.30$ & $59.01\pm0.52$ \\[2pt]
GT & \scriptsize RL & $71.87\pm0.65$ & $30.87\pm0.47$ & $58.05\pm0.58$ & $53.38\pm0.12$ & $72.19\pm0.14$ & $54.23\pm0.22$ \\[-1pt]
 & \scriptsize RH & $80.90\pm0.42$ & $34.38\pm0.31$ & $67.45\pm0.82$ & $64.02\pm0.59$ & $75.57\pm0.15$ & $58.97\pm0.25$ \\[2pt]
GraphPFN  & \scriptsize RL & $77.88 \pm 0.09$ & $31.63 \pm 0.06$ & $64.85 \pm 0.13$ & $58.52 \pm 0.12$ & $73.20 \pm 0.08$ & $62.79 \pm 0.08$ \\[-1pt]
 & \scriptsize RH & {$84.63 \pm 0.11$$^{\ddagger}$} & MLE & {$76.72 \pm 0.08$$^{\ddagger}$} & {$74.52 \pm 0.09$$^{\ddagger}$} & {$77.49 \pm 0.03$$^{\ddagger}$} & {$63.36 \pm 0.15$$^{\ddagger}$} \\[1pt]
\midrule
NeoGFM & {\scriptsize RL} & {$77.30 \pm 0.06$} & {$30.44 \pm 0.22$} & {$65.30 \pm 0.07$} & {$60.38 \pm 0.09$} & {$76.23 \pm 0.03$} & {$64.37 \pm 0.06$} \\[-1pt]
 & {\scriptsize RH} & {$82.44 \pm 0.04$} & {$29.07 \pm 0.49$} & {$79.06 \pm 0.04$} & {$78.19 \pm 0.03$} & {$78.32 \pm 0.02$} & {$67.06 \pm 0.05$} \\[2pt]
\bottomrule
\end{tabular*}
\end{table*}

We also compile 9 additional real-world node regression datasets and report them in Table~\ref{tab:additional-node-regression}.
The Income, Education and Election datasets share the same underlying graph (County, with US counties connected by borders), predicting different demographic regression targets. Anaheim and Chicago are two US city road graphs where the regression task is to predict road-segment flow. Twitch-PT predicts
$\log(1+\mathrm{views})$. The graphs are taken from \cite{Jia_2020}, together with any reported baseline results. Some of these datasets have targets that are missing, and since the classical methods all require 100\% available targets, imputation is used. 
We fill missing training targets with the mean of the observed training targets. 
For test nodes that have missing targets, the average value among the entire dataset is used.
House, Unemployment and VK are used in \cite{ivanov2021boost}. The House dataset contain houses connected according to their proximity and the regression target is housing price. Unemployment uses the same County dataset~\cite{Jia_2020} of a more recent year, predicting the unemployment rate. The VK dataset is an online social network where the prediction target is the age of the user.

We use a 60/20/20 split for all datasets following \cite{Jia_2020, ivanov2021boost}.
We thought about aligning to the same protocol as Table~\ref{tab:graphland-nr} for clarity. However, we kept the original reference setup for these datasets for historical consistency and the added variety this introduces.

\begin{table*}
\centering
\caption{
Additional node regression benchmarks. $\ddagger$ marks our run of relevant models under the evaluation protocol. $\uparrow$ indicates higher is better and $\downarrow$ indicates lower is better for a metric.}
\label{tab:additional-node-regression}
\footnotesize
\setlength{\tabcolsep}{1pt}
\renewcommand{\arraystretch}{1.12}
\newcommand{\nrval}[2]{#1{\fontsize{6}{7}\selectfont\(\pm\)#2}}
\newcommand{\nrna}{\ensuremath{\cdot}}
\begin{tabular*}{\textwidth}{@{\extracolsep{\fill}}lrrrrrrrrr@{}}
\noalign{\hrule height 0.85pt}
 & Income & Education & Election & Anaheim & Chicago & Twitch-PT & House & Unemp. & VK \\
Model & $R^2\,\uparrow$ & $R^2\,\uparrow$ & $R^2\,\uparrow$ & $R^2\,\uparrow$ & $R^2\,\uparrow$ & $R^2\,\uparrow$ & RMSE$\downarrow$ & RMSE$\downarrow$ & RMSE$\downarrow$ \\
\hline
MLP & \nrval{.64}{.03} & \nrval{.67}{.03} & \nrval{.37}{.02} & \nrval{.75}{.02} & \nrval{.60}{.05} & \nrval{.61}{.03} & \nrval{.68}{.02} & \nrval{1.48}{.07} & \nrval{7.29}{.21} \\[2pt]
CatBoost & \nrval{.62}{.04}$^{\ddagger}$ & \nrval{.66}{.04}$^{\ddagger}$ & \nrval{.39}{.03}$^{\ddagger}$ & \nrval{.77}{.03}$^{\ddagger}$ & \nrval{.64}{.05}$^{\ddagger}$ & \nrval{.61}{.02}$^{\ddagger}$ & \nrval{.63}{.01} & \nrval{1.39}{.07} & \nrval{7.16}{.20} \\[2pt]
\hline
GCN & \nrval{.60}{.04} & \nrval{.45}{.04} & \nrval{.45}{.03} & \nrval{.69}{.05} & \nrval{.58}{.05} & \nrval{.54}{.02} & \nrval{.63}{.01} & \nrval{1.48}{.08} & \nrval{7.25}{.19} \\[2pt]
GraphSAGE & \nrval{.75}{.03} & \nrval{.70}{.02} & \nrval{.51}{.04} & \nrval{.76}{.03} & \nrval{.68}{.04} & \nrval{.69}{.03} & \nrval{.58}{.03}$^{\ddagger}$ & \nrval{1.46}{.06}$^{\ddagger}$ & \nrval{7.35}{.20}$^{\ddagger}$ \\[2pt]
GAT & \nrval{.58}{.05}$^{\ddagger}$ & \nrval{.49}{.05}$^{\ddagger}$ & \nrval{.47}{.04}$^{\ddagger}$ & \nrval{.73}{.04}$^{\ddagger}$ & \nrval{.62}{.02}$^{\ddagger}$ & \nrval{.61}{.03}$^{\ddagger}$ & \nrval{.54}{.01} & \nrval{1.45}{.06} & \nrval{7.22}{.19} \\[2pt]
GT & \nrval{.73}{.03}$^{\ddagger}$ & \nrval{.62}{.04}$^{\ddagger}$ & \nrval{.52}{.05}$^{\ddagger}$ & \nrval{.75}{.06}$^{\ddagger}$ & \nrval{.67}{.05}$^{\ddagger}$ & \nrval{.60}{.03}$^{\ddagger}$ & \nrval{.55}{.01}$^{\ddagger}$ & \nrval{1.46}{.09}$^{\ddagger}$ & \nrval{7.36}{.18}$^{\ddagger}$ \\[2pt]
C-GNN & \nrval{.81}{.02} & \nrval{.72}{.03} & \nrval{.69}{.03} & \nrval{.82}{.03} & \nrval{.71}{.04} & \nrval{.74}{.03} & \nrval{.45}{.01}$^{\ddagger}$ & \nrval{1.12}{.06}$^{\ddagger}$ & \nrval{7.11}{.21}$^{\ddagger}$ \\[2pt]
BGNN & \nrval{.56}{.04}$^{\ddagger}$ & \nrval{.64}{.04}$^{\ddagger}$ & \nrval{.58}{.03}$^{\ddagger}$ & \nrval{.76}{.03}$^{\ddagger}$ & \nrval{.61}{.05}$^{\ddagger}$ & \nrval{.63}{.05}$^{\ddagger}$ & \nrval{.50}{.01} & \nrval{1.26}{.08} & \nrval{6.95}{.21} \\[2pt]
GraphPFN & \nrval{.82}{.02}$^{\ddagger}$ & \nrval{.74}{.04}$^{\ddagger}$ & \nrval{.73}{.02}$^{\ddagger}$ & \nrval{.82}{.03}$^{\ddagger}$ & \nrval{.75}{.03}$^{\ddagger}$ & \nrval{.76}{.02}$^{\ddagger}$ & \nrval{.41}{.01}$^{\ddagger}$ & \nrval{1.09}{.09}$^{\ddagger}$ & \nrval{6.66}{.22}$^{\ddagger}$ \\[2pt]
\hline
NeoGFM & \nrval{.81}{.02} & \nrval{.72}{.03} & \nrval{.74}{.02} & \nrval{.85}{.03} & \nrval{.74}{.02} & \nrval{.77}{.02} & \nrval{.39}{.01} & \nrval{1.13}{.11} & \nrval{6.56}{.22} \\[2pt]
\noalign{\hrule height 0.85pt}
\end{tabular*}
\end{table*}

\subsection{Link Prediction} \label{ap:result-link-prediction}

Table~\ref{tab:link-prediction-results-full} gives the full link prediction results on the 9 attributed graphs. For GCN, GraphSAGE and GAT, we train for at most 1000 full-batch epochs, with MRR computed every 5 epochs on at most 4096 context edges, and early stopping after 50 epochs of saturation. A grid of 12 configurations (learning rate in $\{0.01, 0.001\}$, dropout in $\{0.1, 0.3, 0.5\}$ and number of layers in $\{2,3\}$ are searched and chosen on the best validation split. This follows the evaluation protocal defined in ~\citet{li2023evaluating}. For SEAL, a wall-clock budget of 150 seconds of training per split (and 1500 seconds on ogbl-collab). Each epoch draws 5000 training edges and equal number of negative edges. For NBFNet we apply the same wall-clock budget.

\begin{table*}
\centering\scriptsize\setlength{\tabcolsep}{2pt}
\caption{Link prediction on the nine attributed graphs. mean $\pm$ std over ten splits or seeds. GS is GraphSAGE. Hits is Hits\@10 and Recall is Recall@20.
$^{*}$ marks a published reference with the same split rule, negatives and metric; all other entries are our runs following the same evaluation protocol.}
\label{tab:link-prediction-results-full}
\begin{tabular*}{\textwidth}{@{\extracolsep{\fill}}llrrrrrrrrr@{}}\toprule
Model & Metric & Cora & CiteSeer & PubMed & \shortstack{Amazon\\Photo} & \shortstack{Coauthor\\CS} & Wiki-CS & Facebook & City-roads-M & ogbl-collab \\
\midrule
PPR & \scriptsize AUC & $84.5$$^{*}$ & $76.2$$^{*}$ & $76.3$$^{*}$ & $98.75 \pm 0.05$ & $95.78 \pm 0.25$ & $98.48 \pm 0.05$ & $97.03 \pm 0.13$ & $95.82 \pm 0.21$ & $95.97$ \\[-1pt]
 & \scriptsize MRR & $31.35 \pm 1.20$ & $28.02 \pm 1.26$ & $25.78 \pm 1.15$ & $40.28 \pm 0.94$ & $59.81 \pm 1.17$ & $60.15 \pm 0.73$ & $59.67 \pm 0.99$ & $83.75 \pm 1.02$ & $53.04$ \\[-1pt]
 & \scriptsize Hits & $51.51 \pm 1.51$ & $45.34 \pm 1.79$ & $50.37 \pm 1.36$ & $69.87 \pm 0.35$ & $82.34 \pm 1.17$ & $77.18 \pm 0.76$ & $83.26 \pm 0.95$ & $91.16 \pm 0.85$ & $66.06$ \\[-1pt]
 & \scriptsize Recall & $59.67 \pm 2.02$ & $48.11 \pm 1.50$ & $58.25 \pm 1.96$ & $84.87 \pm 0.57$ & $86.26 \pm 1.24$ & $85.03 \pm 0.56$ & $88.86 \pm 0.66$ & $91.59 \pm 0.73$ & $73.93$ \\[2pt]
CN & \scriptsize AUC & $70.85$$^{*}$ & $67.49$$^{*}$ & $63.9$$^{*}$ & $96.73\pm0.00$$^{*}$ & $89.85 \pm 0.21$ & $96.84 \pm 0.08$ & $92.93 \pm 0.11$ & $50.52 \pm 0.04$ & $77.26$ \\[-1pt]
 & \scriptsize MRR & $21.47 \pm 1.00$ & $18.55 \pm 1.03$ & $15.30 \pm 0.95$ & $36.74 \pm 0.95$ & $55.73 \pm 1.51$ & $61.03 \pm 0.95$ & $56.34 \pm 0.99$ & $1.21 \pm 0.30$ & $45.65$ \\[-1pt]
 & \scriptsize Hits & $36.31 \pm 1.53$ & $29.41 \pm 1.47$ & $26.52 \pm 1.37$ & $63.32 \pm 1.21$ & $76.88 \pm 1.43$ & $75.64 \pm 0.99$ & $78.14 \pm 1.04$ & $1.05 \pm 0.31$ & $52.10$ \\[-1pt]
 & \scriptsize Recall & $39.95 \pm 1.67$ & $29.58 \pm 1.63$ & $26.81 \pm 1.16$ & $77.34 \pm 1.40$ & $78.95 \pm 1.35$ & $82.41 \pm 0.87$ & $82.33 \pm 1.12$ & $1.06 \pm 0.32$ & $52.45$ \\[2pt]
RA & \scriptsize AUC & $70.96$$^{*}$ & $67.48$$^{*}$ & $63.9$$^{*}$ & $97.20\pm0.00$$^{*}$ & $89.87 \pm 0.21$ & $97.22 \pm 0.08$ & $92.97 \pm 0.11$ & $50.52 \pm 0.04$ & $77.26$ \\[-1pt]
 & \scriptsize MRR & $24.47 \pm 1.37$ & $20.24 \pm 1.22$ & $16.12 \pm 0.79$ & $39.24 \pm 0.93$ & $60.90 \pm 1.41$ & $63.21 \pm 0.94$ & $59.44 \pm 1.06$ & $1.21 \pm 0.29$ & $47.29$ \\[-1pt]
 & \scriptsize Hits & $38.06 \pm 1.59$ & $29.97 \pm 1.31$ & $26.65 \pm 1.24$ & $66.07 \pm 0.72$ & $77.88 \pm 1.41$ & $78.75 \pm 0.82$ & $80.13 \pm 0.99$ & $1.05 \pm 0.31$ & $51.90$ \\[-1pt]
 & \scriptsize Recall & $40.82 \pm 1.56$ & $29.78 \pm 1.54$ & $26.71 \pm 1.15$ & $80.54 \pm 1.25$ & $78.95 \pm 1.36$ & $85.08 \pm 0.82$ & $83.15 \pm 1.13$ & $1.06 \pm 0.32$ & $52.43$ \\[2pt]
\midrule
GCN & \scriptsize AUC & $93.8\pm0.8$$^{*}$ & $89.2\pm2.0$$^{*}$ & $97.7\pm0.2$$^{*}$ & $99.1\pm0.0$$^{*}$ & $97.6\pm0.2$$^{*}$ & $99.1\pm0.0$$^{*}$ & $98.57 \pm 0.08$ & $99.50 \pm 0.04$ & $93.60$ \\[-1pt]
 & \scriptsize MRR & $32.16 \pm 1.51$ & $35.76 \pm 1.65$ & $36.27 \pm 0.85$ & $30.81 \pm 3.64$ & $58.96 \pm 1.52$ & $55.72 \pm 8.40$ & $59.98 \pm 0.68$ & $57.43 \pm 1.87$ & $32.24$ \\[-1pt]
 & \scriptsize Hits & $54.09 \pm 1.71$ & $56.51 \pm 2.18$ & $62.14 \pm 1.09$ & $57.20 \pm 5.71$ & $81.11 \pm 0.93$ & $73.77 \pm 6.66$ & $84.10 \pm 0.59$ & $90.64 \pm 1.05$ & $55.18$ \\[-1pt]
 & \scriptsize Recall & $64.11 \pm 2.29$ & $63.19 \pm 1.86$ & $72.66 \pm 0.99$ & $74.37 \pm 4.41$ & $86.51 \pm 0.54$ & $82.91 \pm 5.29$ & $89.97 \pm 0.51$ & $96.08 \pm 0.71$ & $65.57$ \\[2pt]
GS & \scriptsize AUC & $89.8\pm2.1$$^{*}$ & $89.6\pm0.8$$^{*}$ & $92.8\pm0.3$$^{*}$ & $99.1\pm0.1$$^{*}$ & $97.6\pm0.2$$^{*}$ & $99.0\pm0.1$$^{*}$ & $98.38 \pm 0.13$ & $99.45 \pm 0.03$ & $96.54$ \\[-1pt]
 & \scriptsize MRR & $30.29 \pm 1.30$ & $33.89 \pm 1.30$ & $35.05 \pm 0.97$ & $38.07 \pm 2.16$ & $58.85 \pm 0.95$ & $62.86 \pm 1.04$ & $58.05 \pm 1.44$ & $61.06 \pm 1.19$ & $36.59$ \\[-1pt]
 & \scriptsize Hits & $50.82 \pm 1.75$ & $53.76 \pm 1.69$ & $55.85 \pm 1.74$ & $66.98 \pm 2.56$ & $79.18 \pm 1.01$ & $80.18 \pm 0.90$ & $82.39 \pm 0.99$ & $88.97 \pm 1.21$ & $57.08$ \\[-1pt]
 & \scriptsize Recall & $62.31 \pm 2.55$ & $60.71 \pm 1.26$ & $62.66 \pm 2.21$ & $81.68 \pm 1.89$ & $84.94 \pm 0.99$ & $87.95 \pm 0.58$ & $88.46 \pm 1.15$ & $94.66 \pm 0.91$ & $66.94$ \\[2pt]
GAT & \scriptsize AUC & $91.1\pm1.7$$^{*}$ & $90.2\pm1.8$$^{*}$ & $95.5\pm0.2$$^{*}$ & $98.6\pm0.1$$^{*}$ & $96.8\pm0.2$$^{*}$ & $99.13 \pm 0.03$ & $98.82 \pm 0.11$ & $99.61 \pm 0.02$ & $96.21$ \\[-1pt]
 & \scriptsize MRR & $30.56 \pm 1.08$ & $33.58 \pm 1.57$ & $34.99 \pm 1.31$ & $31.90 \pm 9.04$ & $54.73 \pm 1.44$ & $58.34 \pm 1.12$ & $55.90 \pm 1.93$ & $67.27 \pm 2.13$ & $36.60$ \\[-1pt]
 & \scriptsize Hits & $52.21 \pm 1.15$ & $57.19 \pm 1.45$ & $60.59 \pm 1.65$ & $60.72 \pm 17.02$ & $76.72 \pm 1.52$ & $77.70 \pm 0.88$ & $83.34 \pm 1.22$ & $92.58 \pm 1.03$ & $56.10$ \\[-1pt]
 & \scriptsize Recall & $62.72 \pm 1.75$ & $64.41 \pm 1.03$ & $70.33 \pm 1.47$ & $75.12 \pm 19.61$ & $83.06 \pm 1.11$ & $86.26 \pm 0.82$ & $90.06 \pm 0.56$ & $96.59 \pm 0.73$ & $66.89$ \\[2pt]
SEAL & \scriptsize AUC & $93.3$$^{*}$ & $90.5$$^{*}$ & $97.8$$^{*}$ & $98.85\pm0.04$$^{*}$ & $96.92 \pm 0.35$ & $97.94 \pm 0.25$ & $98.45 \pm 0.08$ & $99.74 \pm 0.08$ & $93.22$ \\[-1pt]
 & \scriptsize MRR & $21.31 \pm 2.57$ & $20.64 \pm 2.45$ & $30.79 \pm 2.80$ & $35.48 \pm 2.74$ & $50.04 \pm 4.69$ & $57.56 \pm 3.81$ & $56.14 \pm 4.12$ & $83.39 \pm 2.20$ & $45.15$ \\[-1pt]
 & \scriptsize Hits & $38.95 \pm 3.72$ & $36.72 \pm 3.14$ & $50.62 \pm 3.59$ & $64.80 \pm 4.10$ & $72.81 \pm 5.32$ & $72.81 \pm 2.49$ & $80.70 \pm 3.30$ & $90.86 \pm 2.64$ & $57.42$ \\[-1pt]
 & \scriptsize Recall & $48.63 \pm 3.58$ & $44.11 \pm 2.82$ & $60.33 \pm 3.72$ & $78.22 \pm 2.27$ & $79.22 \pm 4.60$ & $79.56 \pm 2.17$ & $86.89 \pm 2.57$ & $94.23 \pm 2.23$ & $61.26$ \\[2pt]
NBFNet & \scriptsize AUC & $95.6$$^{*}$ & $92.3$$^{*}$ & $98.3$$^{*}$ & $98.29\pm0.35$$^{*}$ & $97.19 \pm 0.45$ & $98.74 \pm 0.09$ & $98.63 \pm 0.17$ & $99.32 \pm 0.14$ & $92.77$ \\[-1pt]
 & \scriptsize MRR & $29.80 \pm 1.26$ & $27.74 \pm 1.75$ & $29.28 \pm 3.94$ & $49.04 \pm 1.58$ & $58.84 \pm 2.00$ & $62.96 \pm 1.21$ & $57.34 \pm 1.48$ & $83.55 \pm 2.38$ & $50.26$ \\[-1pt]
 & \scriptsize Hits & $50.36 \pm 2.00$ & $45.27 \pm 1.50$ & $52.16 \pm 3.18$ & $76.51 \pm 0.81$ & $81.16 \pm 1.10$ & $78.56 \pm 0.46$ & $82.27 \pm 1.21$ & $88.62 \pm 2.21$ & $59.38$ \\[-1pt]
 & \scriptsize Recall & $60.33 \pm 2.00$ & $48.27 \pm 1.42$ & $61.44 \pm 1.84$ & $87.96 \pm 0.89$ & $85.89 \pm 1.13$ & $85.88 \pm 0.68$ & $88.44 \pm 0.93$ & $89.95 \pm 2.13$ & $63.37$ \\[2pt]
\midrule
AnyGraph & \scriptsize AUC & $89.75 \pm 0.74$ & $86.48 \pm 5.70$ & $82.59 \pm 3.91$ & $97.55 \pm 0.14$ & $91.51 \pm 0.36$ & $96.53 \pm 0.33$ & $95.86 \pm 0.58$ & $94.40 \pm 0.31$ & $89.61$ \\[-1pt]
 & \scriptsize MRR & $28.02 \pm 1.51$ & $28.18 \pm 1.50$ & $29.45 \pm 1.40$ & $40.68 \pm 0.69$ & $53.59 \pm 1.34$ & $56.76 \pm 0.79$ & $57.34 \pm 0.93$ & $81.38 \pm 0.94$ & $44.80$ \\[-1pt]
 & \scriptsize Hits & $48.90 \pm 1.59$ & $46.89 \pm 1.59$ & $49.74 \pm 1.39$ & $68.19 \pm 0.97$ & $71.38 \pm 1.41$ & $71.79 \pm 0.97$ & $78.38 \pm 0.97$ & $87.31 \pm 0.94$ & $58.15$ \\[-1pt]
 & \scriptsize Recall & $59.68 \pm 2.16$ & $50.99 \pm 1.93$ & $56.27 \pm 1.88$ & $80.58 \pm 0.71$ & $76.94 \pm 1.18$ & $79.91 \pm 0.76$ & $84.11 \pm 0.69$ & $88.11 \pm 1.03$ & $65.72$ \\[2pt]
OpenGraph & \scriptsize AUC & $87.02 \pm 0.90$ & $81.45 \pm 2.79$ & $78.77 \pm 1.43$ & $97.92 \pm 0.07$ & $96.37 \pm 0.17$ & $95.36 \pm 0.29$ & $96.67 \pm 0.20$ & $94.82 \pm 0.29$ & $85.87$ \\[-1pt]
 & \scriptsize MRR & $27.26 \pm 1.21$ & $24.26 \pm 1.16$ & $21.12 \pm 1.76$ & $34.41 \pm 0.53$ & $50.38 \pm 1.11$ & $46.90 \pm 0.75$ & $48.59 \pm 1.24$ & $83.55 \pm 0.95$ & $47.17$ \\[-1pt]
 & \scriptsize Hits & $47.11 \pm 1.04$ & $39.41 \pm 1.73$ & $38.40 \pm 3.29$ & $61.61 \pm 0.84$ & $70.97 \pm 0.97$ & $65.09 \pm 0.96$ & $73.82 \pm 1.49$ & $88.53 \pm 0.81$ & $55.13$ \\[-1pt]
 & \scriptsize Recall & $56.90 \pm 1.68$ & $43.44 \pm 1.42$ & $44.80 \pm 3.63$ & $75.81 \pm 0.66$ & $77.97 \pm 0.96$ & $74.21 \pm 0.82$ & $81.32 \pm 0.98$ & $88.76 \pm 0.79$ & $59.47$ \\[2pt]
\midrule
NeoGFM & \scriptsize AUC & $97.08 \pm 0.38$ & $96.92 \pm 0.23$ & $99.17 \pm 0.10$ & $99.38 \pm 0.04$ & $99.17 \pm 0.05$ & $99.47 \pm 0.02$ & $99.30 \pm 0.03$ & $99.99 \pm 0.01$ & $96.66 \pm 0.06$ \\[-1pt]
 & \scriptsize MRR & $37.21 \pm 1.07$ & $40.15 \pm 1.49$ & $48.62 \pm 0.72$ & $48.50 \pm 0.66$ & $66.70 \pm 1.32$ & $67.52 \pm 0.70$ & $64.69 \pm 0.98$ & $95.09 \pm 0.53$ & $55.45 \pm 0.17$ \\[-1pt]
 & \scriptsize Hits & $59.94 \pm 1.51$ & $63.67 \pm 1.40$ & $75.02 \pm 0.71$ & $76.81 \pm 0.88$ & $85.18 \pm 1.01$ & $82.46 \pm 0.56$ & $86.59 \pm 0.60$ & $99.99 \pm 0.02$ & $68.37 \pm 0.33$ \\[-1pt]
 & \scriptsize Recall & $70.45 \pm 1.61$ & $71.84 \pm 1.34$ & $84.18 \pm 0.95$ & $88.26 \pm 0.75$ & $90.22 \pm 0.72$ & $89.22 \pm 0.66$ & $91.18 \pm 0.49$ & $100.00 \pm 0.02$ & $74.48 \pm 0.42$ \\[2pt]
\bottomrule
\end{tabular*}
\end{table*}

Table~\ref{tab:link-structural} contains the full results on the 4 structural graphs without node features.

\begin{table*}
\centering\scriptsize\setlength{\tabcolsep}{2pt}
\caption{Link prediction on the 4 structural graphs, on our random splits. $^{*}$ marks a published reference. All other entries are our runs following the evaluation protocol. For the starred AUC results, Zhang and Chen (2018) use
90\% of the edges as observed edges. Our runs use 85\%.}
\label{tab:link-structural}
\begin{tabular*}{\textwidth}{@{\extracolsep{\fill}}llrrrr@{}}\toprule
Model & Metric & C.ele & USAir & PB & NS \\
\midrule
PPR & \scriptsize AUC & $90.32\pm1.49$$^{*}$ & $94.67\pm1.08$$^{*}$ & $93.54\pm0.41$$^{*}$ & $94.89\pm1.08$$^{*}$ \\[-1pt]
 & \scriptsize MRR & $16.50 \pm 1.36$ & $36.63 \pm 2.19$ & $11.47 \pm 0.39$ & $78.89 \pm 1.84$ \\[-1pt]
 & \scriptsize Hits@10 & $34.67 \pm 2.38$ & $67.44 \pm 3.04$ & $23.54 \pm 1.22$ & $86.33 \pm 1.64$ \\[-1pt]
 & \scriptsize Recall@20 & $53.29 \pm 2.06$ & $74.70 \pm 3.41$ & $36.08 \pm 1.01$ & $85.37 \pm 1.40$ \\[2pt]
CN & \scriptsize AUC & $85.13\pm1.61$$^{*}$ & $93.80\pm1.22$$^{*}$ & $92.04\pm0.35$$^{*}$ & $94.42\pm0.95$$^{*}$ \\[-1pt]
 & \scriptsize MRR & $13.32 \pm 1.35$ & $40.16 \pm 3.07$ & $11.33 \pm 0.65$ & $75.08 \pm 1.97$ \\[-1pt]
 & \scriptsize Hits@10 & $28.19 \pm 1.76$ & $61.03 \pm 2.18$ & $21.96 \pm 0.99$ & $84.18 \pm 1.62$ \\[-1pt]
 & \scriptsize Recall@20 & $43.42 \pm 1.56$ & $65.83 \pm 4.00$ & $28.87 \pm 1.07$ & $83.84 \pm 1.70$ \\[2pt]
RA & \scriptsize AUC & $87.49\pm1.41$$^{*}$ & $95.77\pm0.92$$^{*}$ & $92.46\pm0.37$$^{*}$ & $94.45\pm0.93$$^{*}$ \\[-1pt]
 & \scriptsize MRR & $15.05 \pm 1.40$ & $44.51 \pm 2.93$ & $11.17 \pm 0.78$ & $78.03 \pm 2.03$ \\[-1pt]
 & \scriptsize Hits@10 & $30.65 \pm 2.30$ & $69.37 \pm 2.96$ & $22.38 \pm 1.21$ & $84.87 \pm 2.02$ \\[-1pt]
 & \scriptsize Recall@20 & $49.15 \pm 2.21$ & $72.52 \pm 4.55$ & $30.56 \pm 1.36$ & $83.93 \pm 1.63$ \\[2pt]
\midrule
GCN & \scriptsize AUC & $88.85 \pm 1.91$ & $93.38 \pm 1.83$ & $93.57 \pm 0.98$ & $89.35 \pm 1.53$ \\[-1pt]
 & \scriptsize MRR & $19.43 \pm 1.56$ & $47.29 \pm 3.31$ & $15.46 \pm 1.19$ & $75.11 \pm 2.35$ \\[-1pt]
 & \scriptsize Hits@10 & $39.79 \pm 2.28$ & $72.18 \pm 3.26$ & $29.91 \pm 1.96$ & $85.00 \pm 1.93$ \\[-1pt]
 & \scriptsize Recall@20 & $58.00 \pm 2.56$ & $77.53 \pm 3.95$ & $39.98 \pm 3.00$ & $84.83 \pm 1.66$ \\[2pt]
GraphSAGE & \scriptsize AUC & $87.86 \pm 2.56$ & $93.83 \pm 1.51$ & $94.93 \pm 0.34$ & $97.10 \pm 0.75$ \\[-1pt]
 & \scriptsize MRR & $14.66 \pm 2.39$ & $39.69 \pm 2.14$ & $14.07 \pm 0.60$ & $75.32 \pm 2.70$ \\[-1pt]
 & \scriptsize Hits@10 & $28.91 \pm 5.70$ & $64.86 \pm 2.73$ & $26.92 \pm 1.21$ & $84.96 \pm 2.46$ \\[-1pt]
 & \scriptsize Recall@20 & $46.03 \pm 7.38$ & $69.29 \pm 4.23$ & $37.97 \pm 1.41$ & $85.44 \pm 1.65$ \\[2pt]
GAT & \scriptsize AUC & $89.82 \pm 2.45$ & $95.52 \pm 1.47$ & $94.09 \pm 0.41$ & $92.25 \pm 1.25$ \\[-1pt]
 & \scriptsize MRR & $15.12 \pm 3.62$ & $44.91 \pm 4.35$ & $10.78 \pm 0.74$ & $74.75 \pm 1.77$ \\[-1pt]
 & \scriptsize Hits@10 & $30.65 \pm 7.53$ & $72.16 \pm 3.37$ & $22.89 \pm 1.70$ & $85.44 \pm 1.65$ \\[-1pt]
 & \scriptsize Recall@20 & $49.72 \pm 8.47$ & $80.91 \pm 3.11$ & $34.81 \pm 1.39$ & $85.10 \pm 1.63$ \\[2pt]
SEAL & \scriptsize AUC & $90.30\pm1.35$$^{*}$ & $96.62\pm0.72$$^{*}$ & $94.72\pm0.46$$^{*}$ & $98.85\pm0.47$$^{*}$ \\[-1pt]
 & \scriptsize MRR & $15.11 \pm 2.41$ & $41.23 \pm 4.83$ & $10.37 \pm 1.66$ & $73.68 \pm 6.21$ \\[-1pt]
 & \scriptsize Hits@10 & $30.27 \pm 4.30$ & $64.69 \pm 4.77$ & $21.37 \pm 2.86$ & $84.84 \pm 5.44$ \\[-1pt]
 & \scriptsize Recall@20 & $46.16 \pm 4.37$ & $74.71 \pm 3.53$ & $31.51 \pm 2.80$ & $87.64 \pm 4.23$ \\[2pt]
NBFNet & \scriptsize AUC & $92.35 \pm 1.33$ & $97.67 \pm 0.72$ & $96.05 \pm 0.20$ & $98.76 \pm 0.36$ \\[-1pt]
 & \scriptsize MRR & $22.64 \pm 2.34$ & $49.88 \pm 3.44$ & $18.15 \pm 0.95$ & $76.17 \pm 2.61$ \\[-1pt]
 & \scriptsize Hits@10 & $45.65 \pm 2.11$ & $74.88 \pm 3.07$ & $34.00 \pm 1.46$ & $85.16 \pm 1.85$ \\[-1pt]
 & \scriptsize Recall@20 & $63.23 \pm 2.41$ & $83.88 \pm 4.52$ & $46.50 \pm 1.48$ & $84.99 \pm 1.43$ \\[2pt]
\midrule
AnyGraph & \scriptsize AUC & $85.05 \pm 3.01$ & $89.54 \pm 1.57$ & $89.71 \pm 2.21$ & $92.63 \pm 2.32$ \\[-1pt]
 & \scriptsize MRR & $15.07 \pm 1.59$ & $32.05 \pm 3.85$ & $9.32 \pm 1.03$ & $74.53 \pm 1.69$ \\[-1pt]
 & \scriptsize Hits@10 & $33.07 \pm 2.00$ & $55.26 \pm 4.05$ & $19.17 \pm 2.33$ & $84.49 \pm 1.61$ \\[-1pt]
 & \scriptsize Recall@20 & $49.91 \pm 3.60$ & $64.92 \pm 5.60$ & $23.99 \pm 3.11$ & $84.52 \pm 1.46$ \\[2pt]
OpenGraph & \scriptsize AUC & $85.75 \pm 2.54$ & $89.60 \pm 1.86$ & $89.72 \pm 0.97$ & $94.10 \pm 1.95$ \\[-1pt]
 & \scriptsize MRR & $15.37 \pm 1.52$ & $29.83 \pm 2.20$ & $10.11 \pm 0.54$ & $74.92 \pm 1.55$ \\[-1pt]
 & \scriptsize Hits@10 & $35.33 \pm 1.63$ & $51.97 \pm 3.12$ & $20.61 \pm 1.31$ & $85.29 \pm 1.50$ \\[-1pt]
 & \scriptsize Recall@20 & $52.78 \pm 2.41$ & $62.28 \pm 4.43$ & $24.66 \pm 1.44$ & $85.14 \pm 1.41$ \\[2pt]
\midrule
NeoGFM & \scriptsize AUC & $92.38 \pm 1.27$ & $97.86 \pm 0.79$ & $95.79 \pm 0.24$ & $98.83 \pm 0.40$ \\[-1pt]
 & \scriptsize MRR & $19.37 \pm 1.64$ & $51.10 \pm 2.64$ & $15.93 \pm 0.74$ & $81.22 \pm 1.77$ \\[-1pt]
 & \scriptsize Hits@10 & $41.77 \pm 3.41$ & $76.13 \pm 1.85$ & $30.83 \pm 1.33$ & $88.19 \pm 2.06$ \\[-1pt]
 & \scriptsize Recall@20 & $61.97 \pm 2.57$ & $85.11 \pm 2.47$ & $43.34 \pm 1.22$ & $88.13 \pm 1.93$ \\[2pt]
\bottomrule
\end{tabular*}
\end{table*}

\section{Embeddings}
For applications other than node classification, node regression, and link prediction, node embeddings can be used. We extract the embeddings from NeoGFM by taking the output of the node encoder, followed by the two neighbour attention layers, without the ICL. For labeled nodes, we apply an leave-one-fold-out trick from \cite{ye2025closerlooktabpfnv2}, where the labeled context data is split into k folds. The nodes in each fold are then encoded separately with only the out-of-fold nodes as context. The embedding does therefore not encode the target through leakage, but only the relevant attributes in the graph, based on the out-of-fold context data. This ensures that embeddings for train and test data lie in the same distribution, which would not have been obtained if the train data had seen its own labels. We also compare this to an unsupervised encoding where no context data is used and find that this limits the models ability to encode relevant attributes of the graph for the downstream task, see table \ref{tab:embedding-node-cls}. 

A task where embeddings are useful is candidate sampling for link prediction where comparing all possible pairs becomes prohibitively expensive for large graphs, since it scales quadratically with the number of nodes. Using approximate techniques for k nearest neighbours, this can be done in subquadratic time for embeddings whose similarity implies a link. Table \ref{tab:embedding-lp-cosine} shows that while immediate embeddings perform poorly, normalization and trained weighting of embedding entries can significantly improve performance.

\begin{figure}
    \centering
    \includegraphics[width=\textwidth]{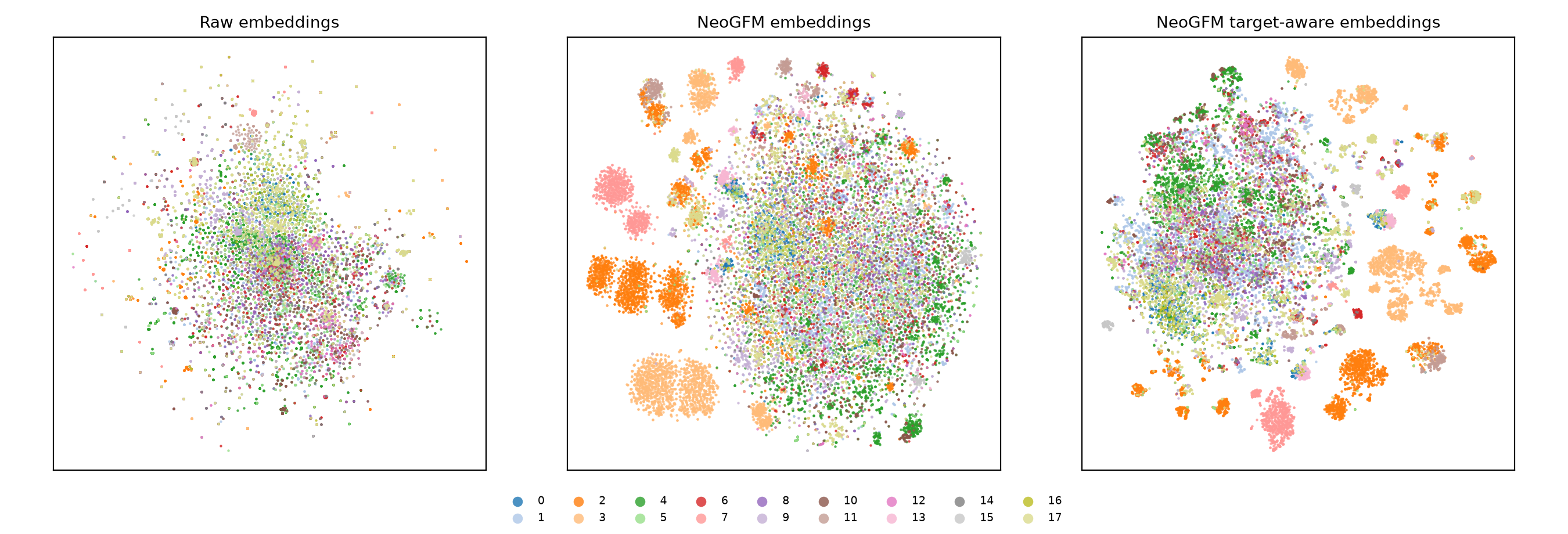}
    \caption{t-SNE visualization of node embeddings for the heterophilic roman-empire dataset. Our downstream independent embeddings and target-aware embeddings both produce high-quality separable clusters.}
    \label{fig:tsne_roman_empire_embeddings}
\end{figure}

Qualitatively, our models produce separable node embedding. Figure~\ref{fig:tsne_roman_empire_embeddings} shows that projected raw features of the highly heterophilic roman-empire dataset in the first panel. The second and third panel are our embeddings, extract without any label information (and therefore can be used by arbitrary downstream tasks), and extract with target information.

\input{tables/embeddings_nc}
\input{tables/embeddings_lp2}

%% file: tables/embeddings_nc.tex
\begin{table*}
\centering\scriptsize\setlength{\tabcolsep}{2pt}
\caption{Node classification on the L split (10/10/80, 10 generated masks): accuracy for the multiclass and ROC-AUC for the binary datasets. NeoGFM and GraphSAGE run on the same splits for reference. We train a downstream gradient boosting tree on the generated node embeddings, without targets and with 5-fold hold-out train targets.}
\label{tab:embedding-node-cls}
\begin{tabular*}{\textwidth}{@{\extracolsep{\fill}}lrrrrr@{}}\toprule
Model & Cora (Acc) & Pubmed (Acc) & Minesweeper (AUC) & Tolokers (AUC) & Roman-empire (Acc) \\
\midrule
NeoGFM (ICL) & $83.00 \pm 0.94$ & $88.10 \pm 0.27$ & $86.85 \pm 1.95$ & $85.42 \pm 0.21$ & $72.98 \pm 0.60$ \\[2pt]
GraphSAGE (supervised) & $79.75 \pm 1.10$ & $85.38 \pm 0.39$ & $88.77 \pm 0.72$ & $75.81 \pm 5.28$ & $70.58 \pm 0.37$ \\[2pt]
\midrule
NeoGFM Embeddings (unsupervised) & $73.24 \pm 1.18$ & $84.49 \pm 0.38$ & $81.48 \pm 1.15$ & $84.03 \pm 0.27$ & $63.13 \pm 0.26$ \\[2pt]
NeoGFM Embeddings (5-fold hold-out) & $76.94 \pm 1.13$ & $85.98 \pm 0.33$ & $81.06 \pm 1.85$ & $83.80 \pm 0.32$ & $69.04 \pm 0.66$ \\
\bottomrule
\end{tabular*}
\end{table*}

%% file: tables/embeddings_lp2.tex
\begin{table*}
\centering\scriptsize\setlength{\tabcolsep}{2pt}
\caption{Single-vector cosine retrieval on NeoGFM node embeddings: Recall@20 over all non-train-edge nodes, mean of 10 edge splits. Cosine on the raw embeddings, after mean centering, and with fitted non-negative diagonal weights.}
\label{tab:embedding-lp-cosine}
\begin{tabular*}{\textwidth}{@{\extracolsep{\fill}}lrrr@{}}\toprule
Model & Cora (Recall@20) & Citeseer (Recall@20) & Pubmed (Recall@20) \\
\midrule
Cosine & $34.23 \pm 1.37$ & $35.59 \pm 1.43$ & $8.08 \pm 0.37$ \\[2pt]
Centered cosine & $34.83 \pm 1.36$ & $36.55 \pm 1.55$ & $8.79 \pm 0.37$ \\[2pt]
Weighted cosine & $42.37 \pm 1.70$ & $41.70 \pm 1.70$ & $13.37 \pm 0.82$ \\
\bottomrule
\end{tabular*}
\end{table*}

%% file: neogfm.bib
@inproceedings{
qu2025tabicl,
title={Tab{ICL}: A Tabular Foundation Model for In-Context Learning on Large Data},
author={Jingang QU and David Holzm{\"u}ller and Ga{\"e}l Varoquaux and Marine Le Morvan},
booktitle={Forty-second International Conference on Machine Learning},
year={2025},
url={https://openreview.net/forum?id=0VvD1PmNzM}
}

@inproceedings{
qu2026tabiclv,
title={Tab{ICL}v2: A Better, Faster, Scalable, and Open Tabular Foundation Model},
author={Jingang QU and David Holzm{\"u}ller and Ga{\"e}l Varoquaux and Marine Le Morvan},
booktitle={Forty-third International Conference on Machine Learning},
year={2026},
url={https://openreview.net/forum?id=SxsyLjIfWB}
}

@article{tabpfnv2,
	author = {Hollmann, Noah and M{\"u}ller, Samuel and Purucker, Lennart and Krishnakumar, Arjun and K{\"o}rfer, Max and Hoo, Shi Bin and Schirrmeister, Robin Tibor and Hutter, Frank},
	date = {2025/01/01},
	doi = {10.1038/s41586-024-08328-6},
	id = {Hollmann2025},
	isbn = {1476-4687},
	journal = {Nature},
	number = {8045},
	pages = {319--326},
	title = {Accurate predictions on small data with a tabular foundation model},
	url = {https://doi.org/10.1038/s41586-024-08328-6},
	volume = {637},
	year = {2025}}

@article{grinsztajn2026tabpfn,
  title={Tabpfn-3: Technical report},
  author={Grinsztajn, L{\'e}o and Fl{\"o}ge, Klemens and Key, Oscar and Birkel, Felix and Jund, Philipp and Roof, Brendan and Manium, Mihir and Hoo, Shi Bin and B{\"u}hler, Magnus and Garg, Anurag and others},
  journal={arXiv preprint arXiv:2605.13986},
  year={2026}
}

@misc{hudovernik2026kumorfm2scalingfoundationmodels,
      title={KumoRFM-2: Scaling Foundation Models for Relational Learning}, 
      author={Valter Hudovernik and Federico López and Vid Kocijan and Akihiro Nitta and Jan Eric Lenssen and Jure Leskovec and Matthias Fey},
      year={2026},
      eprint={2604.12596},
      archivePrefix={arXiv},
      primaryClass={cs.LG},
      url={https://arxiv.org/abs/2604.12596}, 
}

@misc{limix,
      title={LimiX: Unleashing Structured-Data Modeling Capability for Generalist Intelligence}, 
      author={Xingxuan Zhang and Gang Ren and Han Yu and Hao Yuan and Hui Wang and Jiansheng Li and Jiayun Wu and Lang Mo and Li Mao and Mingchao Hao and Ningbo Dai and Renzhe Xu and Shuyang Li and Tianyang Zhang and Yue He and Yuanrui Wang and Yunjia Zhang and Zijing Xu and Dongzhe Li and Fang Gao and Hao Zou and Jiandong Liu and Jiashuo Liu and Jiawei Xu and Kaijie Cheng and Kehan Li and Linjun Zhou and Qing Li and Shaohua Fan and Xiaoyu Lin and Xinyan Han and Xuanyue Li and Yan Lu and Yuan Xue and Yuanyuan Jiang and Zimu Wang and Zhenlei Wang and Peng Cui},
      year={2025},
      eprint={2509.03505},
      archivePrefix={arXiv},
      primaryClass={cs.LG},
      url={https://arxiv.org/abs/2509.03505}, 
}

@misc{limixv2,
      title={LimiX-2: A Contextual Mechanism Network Towards General Structured-Data Intelligence}, 
      author={Xingxuan Zhang and Gang Ren and Hao Yuan and Hao Zou and Hongze Tan and Hui Wang and Jianhao Song and Jiansheng Li and Jiayao Zhang and Jinghan Zhang and Kaifang Li and Lang Mo and Li Mao and Mingchao Hao and Nuo Xu and Rui Ding and Ruiji Zhang and Shuyang Li and Siyu Mei and Tianyang Zhang and Weiyang Mu and Yancheng Dong and Yongxian Wei and Yuan Xue and Yuanrui Wang and Yue He and Zijia Yang and Ziyun Li and Dongzhe Li and Fuqiang Wang and Jiandong Liu and Jiawei Chen and Jiaxin Du and Kaijie Cheng and Kehan Li and Lei Sun and Linjun Zhou and Ningbo Dai and Qi Wang and Renzhe Xu and Shaoxing Du and Shumeng Yang and Wang Lu and Wenjing Chu and Xiannan Huang and Xiaoyu Lin and Xing Ai and Xinyan Han and Xuanyue Li and Xuanyue Su and Xukun Zhang and Yan Lu and Yaxin Zhang and Yi Qin and Yifei Huang and Yihan Xu and Yongle Lv and Yuanyuan Jiang and Yushan Han and Peng Cui},
      year={2026},
      eprint={2609.17488},
      archivePrefix={arXiv},
      primaryClass={cs.AI},
      url={https://arxiv.org/abs/2609.17488}, 
}

@inproceedings{
    eremeev2026graphpfn,
    title={Graph{PFN}: A Prior-Data Fitted Graph Foundation Model},
    author={Dmitry Eremeev and Oleg Platonov and Gleb Bazhenov and Artem Babenko and Liudmila Prokhorenkova},
    booktitle={Forty-third International Conference on Machine Learning},
    year={2026},
    url={https://openreview.net/forum?id=340Ep8sfJ3}
}

@inproceedings{
    bazhenov2026graphland,
    title={GraphLand: Evaluating Graph Machine Learning Models on Diverse Industrial Data},
    author={Gleb Bazhenov and Oleg Platonov and Liudmila Prokhorenkova},
    booktitle={The Thirty-ninth Annual Conference on Neural Information Processing Systems Datasets and Benchmarks Track},
    year={2026},
    url={https://openreview.net/forum?id=Gyq8lMgdk5}
}

@misc{eremeev2026turningtabularfoundationmodels,
      title={Turning Tabular Foundation Models into Graph Foundation Models}, 
      author={Dmitry Eremeev and Gleb Bazhenov and Oleg Platonov and Artem Babenko and Liudmila Prokhorenkova},
      year={2026},
      eprint={2508.20906},
      archivePrefix={arXiv},
      primaryClass={cs.LG},
      url={https://arxiv.org/abs/2508.20906}, 
}

@misc{choi2025tabpfncompetegnnsnode,
      title={Can TabPFN Compete with GNNs for Node Classification via Graph Tabularization?}, 
      author={Jeongwhan Choi and Woosung Kang and Minseo Kim and Jongwoo Kim and Noseong Park},
      year={2025},
      eprint={2512.08798},
      archivePrefix={arXiv},
      primaryClass={cs.LG},
      url={https://arxiv.org/abs/2512.08798}, 
}

@inproceedings{
choi2026learning,
title={Learning Posterior Predictive Distributions for Node Classification from Synthetic Graph Priors},
author={Jeongwhan Choi and Jongwoo Kim and Woosung Kang and Noseong Park},
booktitle={The Fourteenth International Conference on Learning Representations},
year={2026},
url={https://openreview.net/forum?id=FmxRzlu0rT}
}

@misc{tabpfnv1,
      title={TabPFN: A Transformer That Solves Small Tabular Classification Problems in a Second}, 
      author={Noah Hollmann and Samuel Müller and Katharina Eggensperger and Frank Hutter},
      year={2023},
      eprint={2207.01848},
      archivePrefix={arXiv},
      primaryClass={cs.LG},
      url={https://arxiv.org/abs/2207.01848}, 
}

@article{Holme_2002,
   title={Growing scale-free networks with tunable clustering},
   volume={65},
   ISSN={1095-3787},
   url={http://dx.doi.org/10.1103/PhysRevE.65.026107},
   DOI={10.1103/physreve.65.026107},
   number={2},
   journal={Physical Review E},
   publisher={American Physical Society (APS)},
   author={Holme, Petter and Kim, Beom Jun},
   year={2002},
   month=Jan }

@inproceedings{
platonov2023a,
title={A critical look at the evaluation of {GNN}s under heterophily: Are we really making progress?},
author={Oleg Platonov and Denis Kuznedelev and Michael Diskin and Artem Babenko and Liudmila Prokhorenkova},
booktitle={The Eleventh International Conference on Learning Representations },
year={2023},
url={https://openreview.net/forum?id=tJbbQfw-5wv}
}

@inproceedings{Jia_2020, series={KDD ’20},
   title={Residual Correlation in Graph Neural Network Regression},
   url={http://dx.doi.org/10.1145/3394486.3403101},
   DOI={10.1145/3394486.3403101},
   booktitle={Proceedings of the 26th ACM SIGKDD International Conference on Knowledge Discovery \& Data Mining},
   publisher={ACM},
   author={Jia, Junteng and Benson, Austion R.},
   year={2020},
   month=Aug, pages={588–598},
   collection={KDD ’20} }

@inproceedings{
ivanov2021boost,
title={Boost then Convolve: Gradient Boosting Meets Graph Neural Networks},
author={Sergei Ivanov and Liudmila Prokhorenkova},
booktitle={International Conference on Learning Representations},
year={2021},
url={https://openreview.net/forum?id=ebS5NUfoMKL}
}

@inproceedings{NIPS2017_6449f44a,
	author = {Ke, Guolin and Meng, Qi and Finley, Thomas and Wang, Taifeng and Chen, Wei and Ma, Weidong and Ye, Qiwei and Liu, Tie-Yan},
	booktitle = {Advances in Neural Information Processing Systems},
	editor = {I. Guyon and U. Von Luxburg and S. Bengio and H. Wallach and R. Fergus and S. Vishwanathan and R. Garnett},
	publisher = {Curran Associates, Inc.},
	title = {LightGBM: A Highly Efficient Gradient Boosting Decision Tree},
	url = {https://proceedings.neurips.cc/paper_files/paper/2017/file/6449f44a102fde848669bdd9eb6b76fa-Paper.pdf},
	volume = {30},
	year = {2017}}

@inproceedings{
kipf2017semisupervised,
title={Semi-Supervised Classification with Graph Convolutional Networks},
author={Thomas N. Kipf and Max Welling},
booktitle={International Conference on Learning Representations},
year={2017},
url={https://openreview.net/forum?id=SJU4ayYgl}
}

@article{hamilton2017inductive,
  title={Inductive representation learning on large graphs},
  author={Hamilton, Will and Ying, Zhitao and Leskovec, Jure},
  journal={Advances in neural information processing systems},
  volume={30},
  year={2017}
}

@inproceedings{
veličković2018graph,
title={Graph Attention Networks},
author={Petar Veličković and Guillem Cucurull and Arantxa Casanova and Adriana Romero and Pietro Liò and Yoshua Bengio},
booktitle={International Conference on Learning Representations},
year={2018},
url={https://openreview.net/forum?id=rJXMpikCZ},
}

@inproceedings{ijcai2021p214,
  title     = {Masked Label Prediction: Unified Message Passing Model for Semi-Supervised Classification},
  author    = {Shi, Yunsheng and Huang, Zhengjie and Feng, Shikun and Zhong, Hui and Wang, Wenjing and Sun, Yu},
  booktitle = {Proceedings of the Thirtieth International Joint Conference on
               Artificial Intelligence, {IJCAI-21}},
  publisher = {International Joint Conferences on Artificial Intelligence Organization},
  editor    = {Zhi-Hua Zhou},
  pages     = {1548--1554},
  year      = {2021},
  month     = {8},
  note      = {Main Track},
  doi       = {10.24963/ijcai.2021/214},
  url       = {https://doi.org/10.24963/ijcai.2021/214},
}

@misc{xia2024opengraphopengraphfoundation,
      title={OpenGraph: Towards Open Graph Foundation Models}, 
      author={Lianghao Xia and Ben Kao and Chao Huang},
      year={2024},
      eprint={2403.01121},
      archivePrefix={arXiv},
      primaryClass={cs.LG},
      url={https://arxiv.org/abs/2403.01121}, 
}

@misc{xia2024anygraphgraphfoundationmodel,
      title={AnyGraph: Graph Foundation Model in the Wild}, 
      author={Lianghao Xia and Chao Huang},
      year={2024},
      eprint={2408.10700},
      archivePrefix={arXiv},
      primaryClass={cs.LG},
      url={https://arxiv.org/abs/2408.10700}, 
}

@article{finkelshtein2026equivariance,
  title={Equivariance everywhere all at once: A recipe for graph foundation models},
  author={Finkelshtein, Ben and Ceylan, Ismail Ilkan and Bronstein, Michael and Levie, Ron},
  journal={Advances in Neural Information Processing Systems},
  volume={38},
  pages={30377--30434},
  year={2026}
}

@inproceedings{Zhao_2024, series={KDD ’24},
   title={All in One and One for All: A Simple yet Effective Method towards Cross-domain Graph Pretraining},
   url={http://dx.doi.org/10.1145/3637528.3671913},
   DOI={10.1145/3637528.3671913},
   booktitle={Proceedings of the 30th ACM SIGKDD Conference on Knowledge Discovery and Data Mining},
   publisher={ACM},
   author={Zhao, Haihong and Chen, Aochuan and Sun, Xiangguo and Cheng, Hong and Li, Jia},
   year={2024},
   month=Aug, pages={4443–4454},
   collection={KDD ’24} }

@article{zhu2020beyond,
  title={Beyond homophily in graph neural networks: Current limitations and effective designs},
  author={Zhu, Jiong and Yan, Yujun and Zhao, Lingxiao and Heimann, Mark and Akoglu, Leman and Koutra, Danai},
  journal={Advances in neural information processing systems},
  volume={33},
  pages={7793--7804},
  year={2020}
}

@misc{maurya2021simplifyingapproachnodeclassification,
      title={Simplifying approach to Node Classification in Graph Neural Networks}, 
      author={Sunil Kumar Maurya and Xin Liu and Tsuyoshi Murata},
      year={2021},
      eprint={2111.06748},
      archivePrefix={arXiv},
      primaryClass={stat.ML},
      url={https://arxiv.org/abs/2111.06748}, 
}

@inproceedings{yang2016revisiting,
  title={Revisiting semi-supervised learning with graph embeddings},
  author={Yang, Zhilin and Cohen, William and Salakhudinov, Ruslan},
  booktitle={International conference on machine learning},
  pages={40--48},
  year={2016},
  organization={PMLR}
}

@article{shchur2018pitfalls,
  title={Pitfalls of graph neural network evaluation},
  author={Shchur, Oleksandr and Mumme, Maximilian and Bojchevski, Aleksandar and G{\"u}nnemann, Stephan},
  journal={arXiv preprint arXiv:1811.05868},
  year={2018}
}

@article{mernyei2020wiki,
  title={Wiki-CS: A Wikipedia-Based Benchmark for Graph Neural Networks},
  author={Mernyei, P{\'e}ter and Cangea, C{\u{a}}t{\u{a}}lina},
  journal={arXiv preprint arXiv:2007.02901},
  year={2020}
}

@article{rozemberczki2021multi,
  title={Multi-scale attributed node embedding},
  author={Rozemberczki, Benedek and Allen, Carl and Sarkar, Rik},
  journal={Journal of Complex Networks},
  volume={9},
  number={2},
  pages={cnab014},
  year={2021},
  publisher={Oxford University Press}
}

@article{hu2020open,
  title={Open graph benchmark: Datasets for machine learning on graphs},
  author={Hu, Weihua and Fey, Matthias and Zitnik, Marinka and Dong, Yuxiao and Ren, Hongyu and Liu, Bowen and Catasta, Michele and Leskovec, Jure},
  journal={Advances in neural information processing systems},
  volume={33},
  pages={22118--22133},
  year={2020}
}

@article{Zhou_2009,
   title={Predicting missing links via local information},
   volume={71},
   ISSN={1434-6036},
   url={http://dx.doi.org/10.1140/EPJB/E2009-00335-8},
   DOI={10.1140/epjb/e2009-00335-8},
   number={4},
   journal={The European Physical Journal B},
   publisher={Springer Science and Business Media LLC},
   author={Zhou, Tao and Lü, Linyuan and Zhang, Yi-Cheng},
   year={2009},
   month=Oct, pages={623–630} }

@article{zhang2018link,
  title={Link prediction based on graph neural networks},
  author={Zhang, Muhan and Chen, Yixin},
  journal={Advances in neural information processing systems},
  volume={31},
  year={2018}
}

@article{zhu2021neural,
  title={Neural bellman-ford networks: A general graph neural network framework for link prediction},
  author={Zhu, Zhaocheng and Zhang, Zuobai and Xhonneux, Louis-Pascal and Tang, Jian},
  journal={Advances in neural information processing systems},
  volume={34},
  pages={29476--29490},
  year={2021}
}

@article{li2023evaluating,
  title={Evaluating graph neural networks for link prediction: Current pitfalls and new benchmarking},
  author={Li, Juanhui and Shomer, Harry and Mao, Haitao and Zeng, Shenglai and Ma, Yao and Shah, Neil and Tang, Jiliang and Yin, Dawei},
  journal={Advances in neural information processing systems},
  volume={36},
  pages={3853--3866},
  year={2023}
}

@article{wattsstrogatz,
	author = {Watts, Duncan J. and Strogatz, Steven H.},
	date = {1998/06/01},
	doi = {10.1038/30918},
	id = {Watts1998},
	isbn = {1476-4687},
	journal = {Nature},
	number = {6684},
	pages = {440--442},
	title = {Collective dynamics of `small-world'networks},
	url = {https://doi.org/10.1038/30918},
	volume = {393},
	year = {1998}}

@article{Newman_2006,
   title={Finding community structure in networks using the eigenvectors of matrices},
   volume={74},
   ISSN={1550-2376},
   url={http://dx.doi.org/10.1103/PhysRevE.74.036104},
   DOI={10.1103/physreve.74.036104},
   number={3},
   journal={Physical Review E},
   publisher={American Physical Society (APS)},
   author={Newman, M. E. J.},
   year={2006},
   month=Sept }

@inproceedings{Ackland2005MappingTU,
  title={Mapping the U.S. Political Blogosphere: Are Conservative Bloggers More Prominent?},
  author={Robert Ackland},
  year={2005},
  url={https://api.semanticscholar.org/CorpusID:45317412}
}

@misc{vaswani2023attentionneed,
      title={Attention Is All You Need}, 
      author={Ashish Vaswani and Noam Shazeer and Niki Parmar and Jakob Uszkoreit and Llion Jones and Aidan N. Gomez and Lukasz Kaiser and Illia Polosukhin},
      year={2023},
      eprint={1706.03762},
      archivePrefix={arXiv},
      primaryClass={cs.CL},
      url={https://arxiv.org/abs/1706.03762} 
}

@misc{qu2026nvidiakumotabularpushing,
      title={NVIDIA Kumo Tabular: Pushing the Accuracy-Efficiency Frontier for Tabular Prediction}, 
      author={Jingang Qu and Valter Hudovernik and Martin Jurkovič and Cedric Lorenz and David Holzmüller and Federico Lopez and Dmitry Gordeev and Akihiro Nitta and Ramona Bendias and Ardrian Wong and Vedaant Jain and Vignesh Kothapalli and Gilberto Titericz Junior and Jure Leskovec and Matthias Fey},
      year={2026},
      eprint={2611.23001},
      archivePrefix={arXiv},
      primaryClass={cs.LG},
      url={https://arxiv.org/abs/2611.23001}, 
}

@article{su2024roformer,
  title={Roformer: Enhanced transformer with rotary position embedding},
  author={Su, Jianlin and Ahmed, Murtadha and Lu, Yu and Pan, Shengfeng and Bo, Wen and Liu, Yunfeng},
  journal={Neurocomputing},
  volume={568},
  pages={127063},
  year={2024},
  publisher={Elsevier}
}

@misc{kong2026tabfmzeroshotfoundationmodel,
      title={TabFM: A Zero-Shot Foundation Model for Tabular Data}, 
      author={Weihao Kong and Erez Louidor Ilan and Shuxin Nie and Taman Narayan and Rajat Sen and Yichen Zhou and Deqing Fu and Samet Oymak and Abhimanyu Das},
      year={2026},
      eprint={2609.37959},
      archivePrefix={arXiv},
      primaryClass={cs.LG},
      url={https://arxiv.org/abs/2609.37959}, 
}

@misc{ma2026tabdptscalingtabularfoundation,
      title={TabDPT: Scaling Tabular Foundation Models on Real Data}, 
      author={Junwei Ma and Valentin Thomas and Rasa Hosseinzadeh and Alex Labach and Hamidreza Kamkari and Jesse C. Cresswell and Keyvan Golestan and Guangwei Yu and Anthony L. Caterini and Maksims Volkovs},
      year={2026},
      eprint={2410.18164},
      archivePrefix={arXiv},
      primaryClass={cs.LG},
      url={https://arxiv.org/abs/2410.18164}, 
}

@misc{cho2026causilotechnicalreport,
      title={Causilo Technical Report}, 
      author={Minyong Cho and Minho Jeong and Dooho Lee and Jinmo Lee and Jaemin Yoo},
      year={2026},
      eprint={2609.22866},
      archivePrefix={arXiv},
      primaryClass={cs.LG},
      url={https://arxiv.org/abs/2609.22866}, 
}

@inproceedings{galkin2024towards,
  title={Towards foundation models for knowledge graph reasoning},
  author={Galkin, Mikhail and Yuan, Xinyu and Mostafa, Hesham and Tang, Jian and Zhu, Zhaocheng},
  booktitle={International Conference on Learning Representations},
  volume={2024},
  pages={31598--31619},
  year={2024}
}

@book{Pearl_2009, place={Cambridge}, edition={2}, title={Causality}, publisher={Cambridge University Press}, author={Pearl, Judea}, year={2009}}

@inproceedings{lee2019set,
  title={Set transformer: A framework for attention-based permutation-invariant neural networks},
  author={Lee, Juho and Lee, Yoonho and Kim, Jungtaek and Kosiorek, Adam and Choi, Seungjin and Teh, Yee Whye},
  booktitle={International conference on machine learning},
  pages={3744--3753},
  year={2019},
  organization={PMLR}
}

@misc{ye2025closerlooktabpfnv2,
      title={A Closer Look at TabPFN v2: Understanding Its Strengths and Extending Its Capabilities}, 
      author={Han-Jia Ye and Si-Yang Liu and Wei-Lun Chao},
      year={2025},
      eprint={2502.17361},
      archivePrefix={arXiv},
      primaryClass={cs.LG},
      url={https://arxiv.org/abs/2502.17361}, 
}
